\documentclass{article}

\usepackage{microtype}
\usepackage{graphicx}
\usepackage{subcaption}
\usepackage{booktabs,multirow,makecell,array,longtable}
\usepackage{pifont}
\usepackage[nointegrals]{wasysym}
\usepackage[table]{xcolor}
\usepackage{float}          % [H] for appendix tables
\usepackage{algorithm,algorithmic}
\usepackage{placeins}       % \FloatBarrier before the bibliography
\usepackage{needspace}
\usepackage{enumitem}

\usepackage{hyperref}
\usepackage{xurl}           % after hyperref: long URLs break
\let\keepaddcontentsline\addcontentsline  % icml2026 empties it; restored below for \tableofcontents
\usepackage[preprint]{icml2026}
\let\addcontentsline\keepaddcontentsline

\usepackage{amsmath,amssymb,mathtools,amsthm}
\usepackage{thm-restate}
\usepackage[capitalize,noabbrev]{cleveref}
\usepackage[most]{tcolorbox}
\usepackage{tikz}\usetikzlibrary{arrows.meta,positioning}

\definecolor{oursbg}{HTML}{E8F0FA}   % our method: row shading
\definecolor{oursfg}{HTML}{2B6CB0}   % our method: text / lines (same blue as the figures)
\definecolor{hdrbg}{HTML}{E1E7F0}    % table header rows
\definecolor{negfg}{HTML}{B5473A}    % negative effects
\definecolor{qcframe}{HTML}{C9D3DE}\definecolor{qcwrongbg}{HTML}{FDF1E4}  % cards (qualitative, prompts)
\definecolor{qcwrongfg}{HTML}{C0712B}\definecolor{qcquotebg}{HTML}{F6F8FB}
\newcommand{\sig}[1]{\textcolor{oursfg}{\bfseries\boldmath #1}}     % 95% interval above zero, or best entry
\newcommand{\signeg}[1]{\textcolor{negfg}{\bfseries\boldmath #1}}   % 95% interval below zero
\providecommand{\ci}[2]{{\scriptsize[#1, #2]}}
\newcolumntype{I}{>{\hspace{-1.5\tabcolsep}}l}  % interval column: close to its estimate, and its colour panel does not cover the estimate                       % interval column after an r estimate
\newcommand{\grouprow}[3]{\multicolumn{#1}{c}{\rule{0pt}{3.4ex}\textbf{\textcolor{oursfg}{#2}}\ifx\relax#3\relax\else\ {\footnotesize(#3)}\fi}\\*[4pt]}
\newcommand{\fitwidth}[1]{\resizebox{\ifdim\width>\linewidth\linewidth\else\width\fi}{!}{#1}}  % appendix tables only
\definecolor{basefg}{HTML}{B06A1F}   % strongest baseline (orange)
\definecolor{naivefg}{HTML}{6B7280}  % naive baseline (gray)
\definecolor{keybg}{HTML}{E4E8EE}
\newcommand{\hib}{{\scriptsize$\uparrow$}}          % metric header: higher is better
\newcommand{\lob}{{\scriptsize$\downarrow$}}        % metric header: lower is better
\newcommand{\shadedword}[1]{\colorbox{oursbg}{#1}}
\newcommand{\inours}[1]{\textcolor{oursfg}{\textbf{#1}}}

\newtcolorbox{resbox}{enhanced, breakable=false, colback=oursbg!45, colframe=oursfg!45, boxrule=0.5pt, arc=2pt,
  left=6pt, right=6pt, top=3pt, bottom=3pt, before skip=8pt, after skip=4pt}
\newtcolorbox{checkbox}{enhanced, breakable=false, colback=keybg!60, colframe=keybg, boxrule=0.4pt, arc=2pt,
  left=6pt, right=6pt, top=2pt, bottom=2pt, before skip=6pt, after skip=10pt, fontupper=\small}
\newtcolorbox{shortbox}{enhanced, colback=oursbg!45, colframe=oursfg!45, boxrule=0.5pt, arc=2pt,
  left=5pt, right=5pt, top=3pt, bottom=3pt, before skip=6pt, after skip=6pt, fontupper=\small}
\newcommand{\yes}{\textcolor{oursfg}{\ding{51}}}
\newcommand{\no}{\textcolor{naivefg}{\ding{55}}}
\newcommand{\partialicon}{\textcolor{basefg}{\LEFTcircle}}
\newcommand{\vh}[1]{\rotatebox{90}{\parbox{1.25cm}{\raggedright #1}}}  % vertical column header
\newcommand{\why}[1]{&&\text{\footnotesize\textcolor{naivefg}{[#1]}}}  % reason column in a calculational proof
\newtcolorbox{examplebox}[1]{enhanced, breakable, colback=oursbg!45, colframe=oursfg!70, boxrule=0.5pt,
  arc=2pt, left=5pt, right=5pt, top=4pt, bottom=4pt, fonttitle=\bfseries\small, coltitle=oursfg,
  colbacktitle=oursbg, title={#1}}
\theoremstyle{plain}
\newtheorem{theorem}{Theorem}[section]
\newtheorem{proposition}[theorem]{Proposition}
\newtheorem{lemma}[theorem]{Lemma}
\newtheorem{corollary}[theorem]{Corollary}
\theoremstyle{definition}

\theoremstyle{remark}

\newcommand{\E}{\mathbb{E}}
\renewcommand{\Pr}{\mathbb{P}}
\newcommand{\R}{\mathbb{R}}
\newcommand{\KL}{\mathrm{KL}}
\newcommand{\Ber}{\mathrm{Ber}}
\newcommand{\asinh}{\operatorname{asinh}}

\newcommand{\prior}{\Pi}
\newcommand{\res}{\mathcal{K}}
\newcommand{\methodname}[1]{#1}
\newcommand{\ours}{\methodname{ICAD}}                 % mean of four models, frozen pipeline
\newcommand{\oursone}{\methodname{ICAD-1}}            % one model, frozen pipeline
\newcommand{\oursJ}{\methodname{ICAD-J}}              % mean of four models, join-aware pipeline
\newcommand{\oursJone}{\methodname{ICAD-J (one model)}} % one model, join-aware pipeline
\newcommand{\oursD}{\methodname{ICAD-D}}              % four models distilled into one
\newcommand{\Split}{\methodname{Split}}
\newcommand{\Align}{\methodname{Align}}

\icmltitlerunning{Normal Is Relative: Time-Series Anomaly Detection as In-Context Comparison}

\newcommand{\linkicon}[1]{\raisebox{-0.15em}{\includegraphics[height=1.05em]{figures/#1}}}

\begin{document}

\twocolumn[
  \icmltitle{Normal Is Relative: Time-Series Anomaly Detection as In-Context Comparison}
  \icmlsetsymbol{equal}{*}
  \begin{icmlauthorlist}
    \icmlauthor{Quy-Anh Dang}{knovel}
    \icmlauthor{Chris Ngo}{knovel}
  \end{icmlauthorlist}
  \icmlaffiliation{knovel}{Knovel Engineering Lab, Singapore}
  \icmlcorrespondingauthor{Quy-Anh Dang}{quyanh.dang@knoveleng.com}
  \icmlcorrespondingauthor{Chris Ngo}{chris.ngo@knoveleng.com}
  \icmlkeywords{time series, anomaly detection, foundation models, prior-data fitted networks, in-context learning}
  % code and project-page links, hidden with the authors in the blind version (icons are vector PDFs in figures/)
  \ificmlshowauthors
  \begin{center}\vskip -0.05in
  \href{https://github.com/knoveleng/icad}{\linkicon{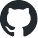}\,\texttt{github.com/knoveleng/icad}}
  \hspace{2.5em}
  \href{https://knoveleng.github.io/icad/}{\linkicon{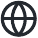}\,\texttt{knoveleng.github.io/icad}}
  \end{center}
  \fi
  \vskip 0.3in
]
\raggedbottom
\begin{NoHyper}
\printAffiliationsAndNotice{}  % required, even if empty
\end{NoHyper}

\begin{abstract}
Whether a stretch of a time series is anomalous depends on what is normal for the system that produced it.
Detectors either fit to a system's normal data, which must be repeated for every system, or are pretrained
and score a series with nothing marked as normal. We pose detection as a comparison instead. \ours{}
(\emph{In-Context Anomaly Detector}) is a 2.7M-parameter transformer that reads a window next to a reference
window of normal data from the same series and returns, for each point, the probability that it would be
labelled anomalous. It is trained once, in 0.37 GPU-hours, on synthetic series from a prior that models both anomalies and
how benchmarks label them. With one configuration frozen before evaluation, \ours{} has the highest mean
VUS-PR on four of five tracks of three public benchmarks (0.718 against 0.571 on TAB-U, 0.508 against 0.423 on
mTSBench). On the fifth, where the normal data come from a separate recording and the tests are short,
detectors trained per series are ahead. We trace this to the pipeline's assumption that the normal data and the test are one
continuous recording, and derive two rules that need no retraining; on PATH, a dataset we had
not used, they remove the same drop (0.463 to 0.632).

\end{abstract}

% main/introduction.tex
\section{Introduction}\label{sec:intro}

Whether a stretch of a time series is anomalous depends on what is normal for the system that produced it. A
vibration that is routine for one pump signals a failing bearing in another. Detectors use a system's normal data in one of two ways, or not at all. Classical and deep detectors are fitted to each series or dataset
\citep{shyu2003pca,su2019omnianomaly}, which requires training wherever they are deployed. Recent foundation
models are pretrained once, on large collections of real series
\citep{goswami2024moment,ekambaram2025tspulse} or on synthetic ones \citep{timercd2025}, and applied without
fitting: they score a series from its own content, and nothing tells them which part is normal. The real collections also contain benchmark
series, and on current leaderboards these models remain behind the best per-series
methods \citep{liu2024tsbad}.

\begin{figure}[t]
\centering
\includegraphics[width=\linewidth]{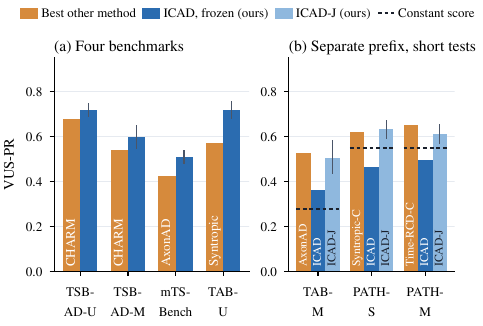}
\caption{\textbf{A 2.7M-parameter model trained on synthetic series only leads four benchmark tracks, and
the limit of its pipeline is predictable and repairable.} Mean VUS-PR. (a)~The frozen \ours{} against the best other method of each track. (b)~Tracks whose normal data are a separate recording and whose tests are short: the frozen pipeline falls to or below a constant score (dashed), and two added rules (\oursJ{}) recover it. PATH was first used after \oursJ{} was finalized, and run once. Bars of ours carry 95\% intervals.}
\label{fig:teaser}
\end{figure}

% the method overview is placed here so that it floats to the top of page 2
\begin{figure*}[t]
\centering
\includegraphics[width=\linewidth]{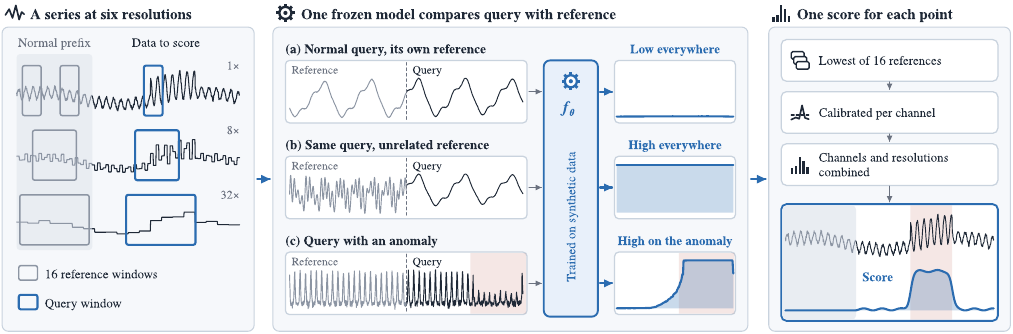}
\caption{\textbf{What is normal is set by the reference, not by the weights.} Left: a series comes with a
normal prefix; at each of six resolutions, a query window is paired with 16 reference windows from the prefix.
Middle: one model, trained on synthetic data only, outputs an anomaly probability (\inours{blue}) for each query
point, shown on samples of its prior. (a)~A query that continues its reference is left alone. (b)~The same query
next to a reference of another process is flagged everywhere. (c)~A change of amplitude is localised; the
shaded span is the label. Right: fixed rules turn the probabilities into one score for each point
(\cref{alg:pipeline}). Over 48 normal queries the mean probability is 0.03 with the own reference and 0.93
with an unrelated one (\cref{app:impl}).}
\label{fig:method}
\end{figure*}

Benchmarks already hand every detector a stretch of data declared normal. We ask how far one can get by
\emph{reading} it instead of training on it. Our detector, \ours{} (\emph{In-Context Anomaly Detector}), is a small transformer that receives a
query window next to a reference window of normal data and outputs, for every query point, the probability that
it is anomalous \emph{relative to that reference} (\cref{fig:method}). It is trained once, on synthetic pairs
only, in the manner of prior-data fitted networks \citep{muller2022pfn,hollmann2023tabpfn}: a random process
generates the reference and the query, random interventions create the anomalies, and the network learns to
find them. What it learns is then no longer a model of any dataset but a procedure for comparing, and by a
standard argument its output approximates the posterior probability of a label under the synthetic prior. This makes every design decision a statement about the prior. In particular, it tells us that the prior must model not only
anomalies but also \emph{how benchmarks label them}, with ranges wider than the event, and it lets us tie
each rule of the inference pipeline to a stated property of the comparison.

Stated assumptions also say where a method stops working. After freezing the configuration we ran it once on
each benchmark. It led four tracks; on the fifth, where the normal data are a separate recording and the tests
are short, it was behind detectors trained per series (\cref{fig:teaser}). We report this result unchanged and
explain it: the place where two recordings are joined looks, under the prior, like an anomaly that never ends,
and a count of windows shows that in a short test none avoids it. The analysis predicts where the score drops and yields two rules that need no retraining. We test both the prediction and the rules once, on three
datasets we had not used before.

Our contributions are the following.
\begin{itemize}[leftmargin=*,itemsep=1pt,topsep=2pt]
\item \textbf{Detection as in-context comparison, trained on a synthetic prior that includes an annotation
model} (\cref{sec:method}). The model has 2.7M parameters and trains in \sig{0.37} GPU-hours; removing the
annotation model from the prior costs \sig{0.030} to \sig{0.037} VUS-PR at equal training steps (\cref{sec:rq2}).
\item \textbf{An inference pipeline in which each rule is tied to a stated property}
(\cref{sec:pipeline}). The statements are short and formalised in Lean~4 (\cref{app:theory}).
\item \textbf{The highest mean VUS-PR on four of five tracks with one frozen configuration} (\cref{sec:rq1}):
\sig{0.718} against 0.571 on TAB-U and \sig{0.508} against 0.423 on mTSBench, on neither of which anything was developed,
and \sig{0.718} against 0.678 and \sig{0.598} against 0.539 for the best published entries on TSB-AD. On TSB-AD,
one model without the declared prefix is still ahead of every pretrained model (\cref{sec:rq2}).
\item \textbf{A limit of the comparison, predicted and repaired} (\cref{sec:rq3,sec:rq4}): a count of the
windows that cross the join between two recordings explains the one track we do not lead, and gives two rules
that need no retraining. Tested once on three new datasets, the predicted drop appears and the rules remove
it (PATH: 0.463 to \sig{0.632}), and the method is among the best three on PATH and CARE.
\end{itemize}

% main/related_work.tex
\section{Related Work}\label{sec:related}

\textbf{Detectors fitted to each series.} Classical detectors \citep{shyu2003pca,liu2008iforest} and deep
ones based on forecasting or reconstruction
\citep{malhotra2015lstmad,munir2019deepant,su2019omnianomaly,ozer2026axonad} learn what is normal from the
series itself. This definition of normal is the right one, and such methods lead the multivariate
leaderboards \citep{liu2024tsbad}. Its price is a fit, with its hyperparameters, for every new series.

\textbf{Foundation models scored by their errors.} Models pretrained on large collections of mostly real series
\citep{das2024timesfm,ansari2024chronos,goswami2024moment,ekambaram2025tspulse} are applied without
fitting, and an anomaly is whatever they forecast or reconstruct badly. Nothing in their input is marked as normal, and simple baselines match these models on current benchmarks \citep{zhu2026oneliners}.

\textbf{Pretraining for anomaly detection.} DADA \citep{shentu2025dada} and TimeRadar \citep{he2026timeradar}
are pretrained on real series with injected anomalies; AnomalyBERT \citep{jeong2023anomalybert} injects them
per dataset. Time-RCD \citep{timercd2025} is the nearest to our work: a 35.5M-parameter encoder pretrained on
synthetic series with labelled injected anomalies, which scores each window against its surrounding context.
That context is the unlabelled series around the window, anomalies included: no data declared normal enters
the model, so the model must itself decide which part of its context is normal.

\textbf{Normal data as context.} Closest to our work are methods that consult normal data of the target
series at inference. NCAD \citep{carmona2022ncad} contrasts a context window with a suspect window, trained per
dataset. Retrieval-based methods pass retrieved normal segments to a foundation model or compare with their
embeddings \citep{maru2025ratfm,han2025timerep}, as memory banks and in-context residuals do for images
\citep{roth2022patchcore,zhu2024inctrl}. Anlu \citep{lan2026anlu} conditions a pretrained anomaly detector on a
reference through adapters. All of them adapt or query a large pretrained backbone, and none states what the
conditioned model computes.

\textbf{Prior-data fitted networks.} A network trained on tasks drawn from a prior approximates Bayesian
prediction under it \citep{muller2022pfn}, with strong results on tables \citep{hollmann2025tabpfn} and
forecasting \citep{dooley2023forecastpfn,hoo2025tabpfnts}, and recently on tabular outlier detection
\citep{shen2025fomo0d}. In all of these the context is a labelled table, a forecasting history or a set of
independent rows, where ours is a window of a temporal process.

\textbf{Evaluation.} Benchmark labels and scoring protocols have known flaws \citep{wu2021flawed,kim2022rigorous}. We
therefore use the threshold-free VUS-PR \citep{paparrizos2022vus}, three benchmarks with a frozen
configuration, and three new datasets that we run once.

% tables/main/positioning.tex: hand-written positioning table (no numbers)
\begin{table}[t]
\centering\footnotesize
\setlength{\tabcolsep}{3pt}
\caption{\textbf{Positioning.} \yes: yes; \partialicon: partly; \no: no. Synthetic only: no real series in
training. Reads normal data: data declared normal in the target series define what is normal. No fit: no parameter is
fitted per series. Stated target: the quantity the model estimates is specified.}
\label{tab:positioning}
\begin{tabular}{l c c c c}
\toprule
\rowcolor{hdrbg}Family & \vh{Synthetic only} & \vh{Reads normal data} & \vh{No fit} & \vh{Stated target} \\
\midrule
Fitted per series & \no & \yes & \no & \partialicon \\
Forecasting foundation models & \no & \no & \yes & \no \\
Anomaly-specific pretraining & \partialicon & \no & \yes & \no \\
Retrieval and reference conditioning & \no & \yes & \yes & \no \\
Prior-data fitted networks (tables) & \yes & \partialicon & \yes & \yes \\
\midrule
\rowcolor{oursbg}Our work & \yes & \yes & \yes & \yes \\
\bottomrule
\end{tabular}
\end{table}

\textbf{Our approach in context.} \ours{} combines two ideas that were separate (\cref{tab:positioning}).
Like per-series and reference-conditioned detectors, it takes its notion of normal from the series; like a
prior-data fitted network, it is trained once on synthetic data and has a stated target, the posterior of a
label given reference and query. Reference conditioning and synthetic anomalies each exist separately; the
combination is new. Three things separate it from Time-RCD. Its context is a reference declared
normal, so one query receives opposite verdicts next to two references (\cref{fig:method}). Its prior models
how anomalies are labelled, not only where they are. And it is 13 times smaller. It scores higher on four of
five tracks (\cref{tab:main}), and on both TSB-AD tracks it still does when, like Time-RCD, it is given no declared prefix
(\cref{sec:rq2}). The remaining new parts are an inference pipeline tied to properties of the comparison
and an analysis of where the comparison reaches its limit.

% main/method.tex
\section{Method}\label{sec:method}

\ours{} has two parts. A small network learns to compare one query window with one reference window
(\cref{sec:task,sec:prior,sec:model}). A fixed inference pipeline, built around what that comparison can and
cannot see, applies it to a whole series (\cref{sec:pipeline}, \cref{fig:method}).

\subsection{Detection as a Comparison}\label{sec:task}

\textbf{Setting.} A series $x_{1:T}\in\R^{T\times C}$ has $T$ points and $C$ channels. As in current benchmarks,
its first $n_0$ points, the \emph{prefix}, are declared free of anomalies; in some benchmarks the prefix is the
start of the series, in others a separate training recording placed before the test data. A detector returns
a score $s_t$ for every point, and quality is measured without choosing a threshold. We call a detector
\emph{zero-shot} if none of its parameters is fitted to the series. \ours{} is zero-shot in this sense: it
reads the prefix as context at inference time, the same data that detectors trained per series fit their
weights on. Pretrained models that score a series from its own content do not use this
declaration; \cref{sec:rq2} measures what it is worth to \ours{}.

\textbf{The comparison task.} Fix one channel. A \emph{reference} $r\in\R^{R}$ is a window of normal data and a
\emph{query} $q\in\R^{L}$ is the window to judge, with $R=L=512$. The prefix is the data a benchmark provides;
a reference is one window cut from it. The task is to output, for each query point
$t$, the probability that it is labelled anomalous given both windows. \Cref{fig:method} shows why the
reference matters: the same query is normal next to its own past and anomalous next to another process (symbols:
\cref{tab:notation}).

\subsection{The Synthetic Prior}\label{sec:prior}

The network never sees a real series. It is trained on triples $(r,q,y)$ drawn from a distribution $\prior$
that we call the \emph{prior}, with $y\in\{0,1\}^L$ the labels of the query. A triple is built in four steps;
every probability and range is listed in \cref{tab:impl}.

\textbf{(i) A generating process.} A random process is the sum of an optional linear trend, zero to three
seasonal components with periods between 4 and 256 points and random waveforms, and noise that may be
autocorrelated or contain a random walk.

\textbf{(ii) Reference and query.} The reference is one window of the process. The query is a later window,
adjacent to the reference half of the time and otherwise after a gap of up to 5{,}000 points. Both are mapped
by one random affine map with gain between $0.01$ and $100$ and a random sign.

\textbf{(iii) Anomalies as interventions.} A query receives zero, one or two interventions on a segment of 4
to 256 points: a spike, a level shift, a drift, a burst of noise, a flat stretch, or a change of the amplitude,
frequency, waveform or phase of one seasonal component. With probability $0.07$ the whole query comes from a
different process with the same mean and a similar spread, and all of it is labelled. Nothing inside such a query marks it as anomalous,
so it can only be solved by reading the reference.

\textbf{(iv) An annotation model.} Benchmark labels are ranges drawn by people or scripts around events. They
extend beyond the physical event, and they mark frequent outliers one by one. The prior therefore generates
labels the way benchmarks do. The labels of an intervention extend a random margin of 1 to 128 points on both
sides. With probability $0.15$ the series has point outliers at a rate of $0.5$ to $10\%$; they are labelled
in the query and also appear, unlabelled, in the reference, because a reference is unlabelled data and not
clean data.

\subsection{The Model Is a Posterior under the Prior}\label{sec:model}

\textbf{Architecture.} Both windows are normalised by the reference alone,
\begin{equation}\label{eq:norm}
\phi_r(x)=\asinh\!\Big(\frac{x-\mu_r}{\sigma_r+\varepsilon}\Big),
\end{equation}
with $\mu_r,\sigma_r$ the mean and standard deviation of $r$ and $\varepsilon=10^{-5}$. The query is thus
expressed in the reference's units, so a change of its level or spread \emph{relative to normal} survives
normalisation. Each window is cut into patches of 8 points; a token embeds the 8 normalised values and their
first differences, plus position and segment (reference or query) embeddings. A 6-layer transformer encoder of width 192 reads
the $64+64$ tokens jointly, and a linear head maps each query token to 8 logits, one per point. The model
$f_\theta$ has 2.69M parameters.

\textbf{Training.} $f_\theta$ minimises the binary cross-entropy between its per-point probabilities and the
labels, averaged over the query, on 16.4M triples that are generated on the fly and never repeated. One run
takes 0.37 hours on one GPU.

Cross-entropy is a \emph{proper} loss: reporting the true conditional probability minimises its expectation
\citep{gneiting2007proper}. Applied to our setting as in prior-data fitted networks \citep{muller2022pfn}, this
standard fact says what the network computes.

\begin{restatable}[The minimiser is the posterior]{proposition}{propposterior}\label{prop:posterior}
Let $\pi_t(r,q)=\prior(y_t=1\mid r,q)$ and let $\mathcal{L}(f)$ be the expected cross-entropy of $f$ under
$\prior$. For every measurable $f$ with values in $(0,1)^L$ and finite loss,
\begin{multline*}
\mathcal{L}(f)-\mathcal{L}(\pi)\\
=\E_{(r,q)}\Big[\tfrac1L\textstyle\sum_{t=1}^{L}\KL\big(\Ber(\pi_t)\,\|\,\Ber(f_t)\big)\Big]\ \ge 0,
\end{multline*}
with equality if and only if $f=\pi$ almost surely.
\end{restatable}

The proof is in \cref{app:proof-posterior}; what we use is the reading. At inference the network
answers one question: \emph{under the prior, how probable is it that an annotator would label this point, given
this reference?} Nothing in it is fitted to real data, so every design decision is a statement about $\prior$
that can be read and ablated. In particular, step (iv) is not optional: if $\prior$ labelled only the
intervened points, the posterior would be sharp at the event and zero next to it, while benchmark labels are
wider. By convexity, the average of several such models has no higher loss under the prior than their mean
(\cref{cor:average}); our headline entry averages four.

\textbf{What the comparison is invariant to.} By \cref{eq:norm}, mapping reference and query by the same
positive affine map leaves the output unchanged (\cref{prop:units}); the random sign in the prior teaches
invariance to a flip. The output is, by design, \emph{not} invariant to moving the query alone, since a level shift against
the reference is an anomaly to detect. This has a cost: a query that sits $\delta$ reference standard
deviations away has its internal structure compressed by a factor of about $1/|\delta|$ by the $\asinh$
(\cref{lem:squash}), which matters in \cref{sec:rq3}.

\subsection{From a Window to a Series}\label{sec:pipeline}

One comparison sees 512 points of one channel against one stretch of normal data. A series has several normal
behaviours, anomalies longer than a window, and channels with different noise. Each rule of the pipeline
supplies one thing a single window lacks (\cref{fig:method}), and each is tied to a short property stated
and proved in \cref{app:theory}; \cref{tab:rules} lists them and \cref{alg:pipeline} gives the steps.

% tables/main/rules.tex: the inference rules and the property behind each (no numbers; effects are in fig:ablation)
\begin{table}[t]
\centering\footnotesize
\setlength{\tabcolsep}{3pt}
\caption{\textbf{Each inference rule supplies what one window lacks.} Result: the statement in
\cref{app:theory} tied to the rule. The measured effect of removing each rule is in \cref{fig:ablation}.}
\label{tab:rules}
\begin{tabular}{l l l}
\toprule
\rowcolor{hdrbg}Rule & One window lacks & Result \\
\midrule
Several references & Other normal states & Prop.~\ref{prop:min} \\
Calibration & Comparable channels & Prop.~\ref{prop:calib} \\
Channel root mean square & Sparse anomalies & Prop.~\ref{prop:rms} \\
Several resolutions & Long anomalies & Prop.~\ref{prop:coverage} \\
Trusted prefix & Benchmark guarantee & Prop.~\ref{prop:trust} \\
\bottomrule
\end{tabular}
\end{table}

\begin{algorithm}[t]
\caption{\ours{} inference for one series}\label{alg:pipeline}
\begin{algorithmic}[1]
\small
\REQUIRE series $x_{1:T}$, prefix length $n_0$, model $f_\theta$
\STATE drop channels with fewer than 3 distinct values
\FOR{each resolution $k\in\res=\{1,2,4,8,16,32\}$ with $\lfloor T/k\rfloor\ge L$}
  \STATE downsample by $k$: block means, and block extremes
  \FOR{each channel $c$}
    \STATE cut into query windows (length $L$, stride $L/2$)
    \FOR{$j=1,\dots,16$}
      \STATE draw a reference window in the prefix per query
      \STATE $\bar f_{j}\gets$ mean of $f_\theta(r,q)$ over overlapping windows
    \ENDFOR
    \STATE $m\gets\min_j \bar f_{j}$ \hfill\COMMENT{several references}
    \STATE $p^{(k)}_{c}\gets\max(0,\,m-\hat\kappa_c)$ \hfill\COMMENT{calibration}
  \ENDFOR
  \STATE $s^{(k)}\gets$ root mean square of $p^{(k)}_{c}$ over $c$, upsampled
\ENDFOR
\STATE $s\gets$ mean of $s^{(k)}$ over the resolutions used
\STATE $s_t\gets\min_u s_u$ for $t\le n_0$ \hfill\COMMENT{trusted prefix}
\end{algorithmic}
\end{algorithm}

\textbf{Several references.} One reference shows one stretch of normal behaviour, and a machine has several
states. The rule is that \emph{a point is normal if any reference explains it}: each query is scored against
16 reference windows drawn at random from the prefix and keeps its lowest score. The probability of a false alarm caused by an
unrepresentative reference then decays geometrically in the number of draws, while that of a miss grows
at most linearly (\cref{prop:min}).

\textbf{Calibration.} Channels differ in how often the model raises its probability on normal data. Windows
inside the prefix are scored against prefix windows far from them, and each channel's 95th-percentile score
there, $\hat\kappa_c$, is subtracted. Under exchangeability a normal point then exceeds zero with probability
at most 5\% in every channel (\cref{prop:calib}), so channels are comparable before they are combined by a root
mean square, which dilutes an anomaly present in few channels less than a mean does (\cref{prop:rms}).

\textbf{Several resolutions.} The series is also scored after downsampling by $k\in\res$, once on block means
and once on block extremes so that a one-point spike survives, and the scores are averaged. The prior's
anomalies last 4 to 256 points; with six resolutions every length from 4 to 8{,}192 points falls in that range
at some resolution (\cref{prop:coverage}).

\textbf{Trusted prefix.} The prefix is declared normal, so its points receive the lowest score of the series,
which cannot lower point-wise precision at any recall (\cref{prop:trust}). Where the prefix is shorter than two
windows, references are drawn from the whole series instead and combined by a 25th percentile.

\textbf{The assumption.} Every rule above treats the prefix and the data after it as one recording of one
process. Some benchmarks provide the prefix as a separate recording. \Cref{sec:rq3} shows what this does to
the scores and adds two rules for that case.

% main/experiments.tex
\section{Experiments}\label{sec:experiments}

We ask four questions.
\textbf{RQ1:} does one frozen configuration of \ours{}, trained on synthetic data only, compete with pretrained models and
with detectors trained on each series?
\textbf{RQ2:} which parts of the prior and of the pipeline carry the result?
\textbf{RQ3:} where does the frozen configuration stop working, and why?
\textbf{RQ4:} do the explanation and the repair hold on data that neither we nor the method had seen?

\subsection{Setup}\label{sec:setup}

\textbf{Benchmarks.} We use five tracks from three public benchmarks. \emph{TSB-AD-U} (350 univariate series)
and \emph{TSB-AD-M} (180 multivariate series) are the evaluation lists of TSB-AD \citep{liu2024tsbad}; the
prefix is the start of each series. \emph{mTSBench} \citep{mtsbench2025} has 344 multivariate series from 19
datasets. \emph{TAB-U} (184 series) and \emph{TAB-M} (47 series) are the series of TAB \citep{qiu2025tab} that
occur in neither of the other two. On mTSBench and TAB the prefix is the benchmark's training split (on TAB-U, 43 of the 184 prefixes hold labelled anomalies).
\Cref{app:datasets} describes every track.

\textbf{Protocol.} All choices were made on the TSB-AD tuning lists (48 and 20 series) and on 472 curated
univariate series that are in no TSB-AD list. The configuration was then frozen and run \emph{once} on the two
TSB-AD evaluation lists, once on mTSBench and once on the TAB tracks. Anything developed afterwards is labelled
\emph{post-hoc} wherever it appears, and is reported next to the frozen entry, never in its place.

\textbf{Methods.} \oursone{} is one model with the pipeline of \cref{sec:pipeline}. \ours{}, our headline entry,
averages the scores of four models: three training seeds, and one model whose prior also contains series that
are active only intermittently. The four were fixed before the evaluation run; the three
seeds alone reach 0.705 and 0.587 on TSB-AD (\cref{tab:abl-ensemble}). We compare with zero-shot pretrained models: TimesFM
\citep{das2024timesfm}, Chronos \citep{ansari2024chronos}, MOMENT \citep{goswami2024moment}, TSPulse
\citep{ekambaram2025tspulse} and Time-RCD \citep{timercd2025}, the last pretrained on synthetic series; and with detectors fitted or trained on each
series, among them PCA \citep{shyu2003pca}, CNN \citep{munir2019deepant}, OmniAnomaly \citep{su2019omnianomaly},
AxonAD \citep{ozer2026axonad}, and two entries of the TSB-AD leaderboard, Syntropic and CHARM \citep{dutta2025charm,dutta2026charm}. On TSB-AD and mTSBench
we use the per-series results their authors published; on the other tracks we run the public implementations
with published settings (\cref{app:baselines}). Syntropic has no publication and is run from its public code; CHARM is a hosted service and appears only
where its authors published results.

\textbf{Metric and statistics.} The headline metric is VUS-PR \citep{paparrizos2022vus}, the volume under the
precision-recall surface: the area under the precision-recall curve, averaged over the length of a tolerance
buffer around each labelled range. It needs no threshold. We report means over series with 95\% bootstrap intervals, and compare two methods by
their paired per-series differences with a Wilcoxon signed-rank test. A difference is called significant when its interval excludes zero. The two criteria can disagree; where they do, we give both. We apply no correction for multiple comparisons: each claim rests on one comparison,
against the best other entry of the track. Five further metrics are in \cref{app:metrics}.

\begin{shortbox}
\textbf{In short.} \ours{} is first on four of five benchmark tracks with one frozen configuration
(\cref{sec:rq1}); the annotation model and the resolutions carry most of it (\cref{sec:rq2}); the fifth track
has a separate prefix recording and short tests, so every window crosses the join between the two
(\cref{sec:rq3}); on new data the drop this predicts appears, and two added rules remove it
(\cref{sec:rq4}).
\end{shortbox}

% Generated by `python -m tsad.paper.tables` from results/analysis/*.json; do not edit.
\begin{table}[t]
\centering\footnotesize
\setlength{\tabcolsep}{4pt}
\caption{\textbf{With one frozen configuration, \ours{} is first on four of five tracks.} Mean VUS-PR\,\hib{} over series (count in parentheses). \ours: mean of four models; \oursone: one model. On TSB-AD and mTSBench, baseline values are the authors' published per-series results where they exist; all others are our runs, with univariate methods applied per channel on multivariate tracks. --: not run (\cref{app:baselines}). PCA is Sub-PCA on univariate tracks. \sig{Blue bold}: best frozen entry of the column. $^\dagger$ (grey): post-hoc, with the two rules of \cref{sec:rq3}; outside the comparison. \shadedword{Shaded} rows: ours. \hib: higher is better. Intervals and paired tests: \cref{app:results}.}
\label{tab:main}
\begin{tabular}{l r r r r r}
\toprule
\rowcolor{hdrbg}Method & \makecell{TSB-AD\\U\\{\scriptsize(350)}} & \makecell{TSB-AD\\M\\{\scriptsize(180)}} & \makecell{mTS-\\Bench\\{\scriptsize(344)}} & \makecell{TAB\\U\\{\scriptsize(184)}} & \makecell{TAB\\M\\{\scriptsize(47)}} \\
\midrule
\grouprow{6}{Pretrained, zero-shot}{}
TimesFM & 0.300 & 0.223 & 0.194 & 0.492 & 0.309 \\
Chronos & 0.272 & -- & -- & 0.215 & 0.304 \\
MOMENT & 0.379 & 0.368 & 0.319 & 0.525 & 0.355 \\
TSPulse & 0.480 & 0.361 & 0.343 & 0.425 & 0.339 \\
Time-RCD & 0.522 & 0.317 & 0.333 & 0.472 & 0.381 \\
\midrule
\grouprow{6}{Fitted or trained on each series}{}
PCA & 0.423 & 0.310 & 0.348 & 0.258 & 0.512 \\
CNN & 0.343 & 0.313 & 0.291 & 0.395 & 0.443 \\
OmniAnomaly & 0.291 & 0.312 & 0.347 & 0.301 & 0.417 \\
AxonAD & 0.434 & 0.495 & 0.423 & 0.282 & \sig{0.526} \\
Syntropic & 0.669 & 0.384 & 0.360 & 0.571 & 0.362 \\
CHARM & 0.678 & 0.539 & -- & -- & -- \\
\midrule
\grouprow{6}{Synthetic data only, zero-shot (ours)}{}
\rowcolor{oursbg}ICAD-1 & 0.694 & 0.582 & 0.490 & 0.707 & 0.377 \\
\rowcolor{oursbg}ICAD & \sig{0.718} & \sig{0.598} & \sig{0.508} & \sig{0.718} & 0.361 \\
\midrule
\rowcolor{oursbg}\textcolor{gray}{ICAD-J$^\dagger$} & \textcolor{gray}{0.722} & \textcolor{gray}{0.602} & \textcolor{gray}{0.522} & \textcolor{gray}{0.719} & \textcolor{gray}{0.506} \\
\bottomrule
\end{tabular}
\end{table}

\subsection{RQ1: A Frozen Synthetic-Prior Detector against the State of the Art}\label{sec:rq1}

\textbf{\ours{} has the highest mean VUS-PR on four of the five tracks (\cref{tab:main}).} On TSB-AD-U it
reaches \sig{0.718} against 0.678 for CHARM, the best published entry, a paired difference of $+0.041$
($p=0.021$). On TSB-AD-M it reaches \sig{0.598} against 0.539 ($+0.058$, $p=0.033$); on the distinct series (the list
repeats some) the difference is $+0.055$ with $p=0.065$
(\cref{tab:paired}). On mTSBench, on which nothing was developed, \ours{} reaches \sig{0.508} against 0.348 for
the best of the benchmark's 24 detectors and 0.423 for AxonAD, the best method we ran ourselves ($+0.085$,
$p<0.0001$); choosing the best of the 24 for every series with hindsight gives 0.524 (\cref{tab:mtsbench}).
On TAB-U it reaches
\sig{0.718} against 0.571 for Syntropic ($+0.148$, $p<0.0001$). The prior was designed on TSB-AD tuning series, and mTSBench shares datasets with TSB-AD; TAB-U shares
none and is the cleanest evidence
that the annotation model is not fitted to one benchmark's labels.

\textbf{One model is enough for most of this.} \oursone{} is first on mTSBench and TAB-U as well, and ahead of
CHARM on both TSB-AD lists by a margin that is not significant ($+0.016$ and $+0.043$). It scores a univariate
TSB-AD series in 0.40 seconds on one GPU (\cref{tab:cost}).

\textbf{Exceptions.} On the 23 series of one industrial-control dataset in TSB-AD-M, \ours{}
scores 0.073 against 0.304 for CHARM, and it does not lead TAB-M. \Cref{app:results} gives every
dataset; \cref{sec:rq3} analyses TAB-M.

\begin{figure}[t]
\centering
\includegraphics[width=\linewidth]{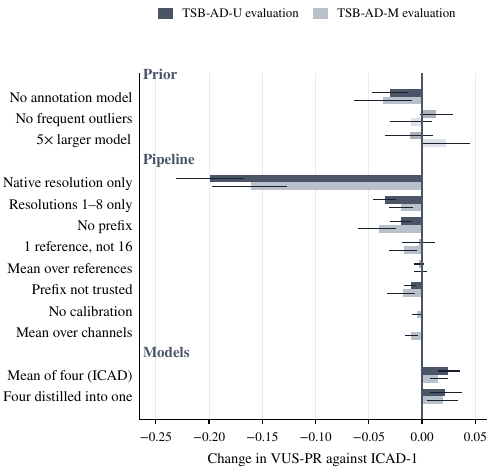}
\caption{\textbf{The annotation model and the resolutions carry the result.} Change in mean VUS-PR when one
element of \oursone{} is changed, with 95\% intervals; pale bars are not significant. Calibration and the channel
rule do not apply to univariate series. Values: \cref{tab:abl-prior,tab:abl-ensemble,tab:abl-inference}.}
\label{fig:ablation}
\end{figure}

\subsection{RQ2: What Carries the Result}\label{sec:rq2}

Each ablation changes one element of \oursone{}; a change of the prior means retraining
(\cref{fig:ablation}).

\textbf{The annotation model matters more than model size.} Training on a prior whose labels cover only the
intervened points, with no frequent outliers, lowers VUS-PR by \signeg{0.030} on TSB-AD-U and \signeg{0.037} on TSB-AD-M (signed-rank $p=0.33$ on the latter). The interventions, the network and the number of training steps are unchanged; only the labels
differ. A model with five times as many parameters changes neither track
significantly.

\textbf{No single resolution is enough.} Scoring only at the native resolution costs \signeg{0.199} and
\signeg{0.161}, the largest effect we measure: benchmark anomalies are often longer than a 512-point window can
hold. Dropping the two coarsest resolutions costs 0.035 and 0.020. The
resolutions are no general gain: with the same resolutions and trusted prefix, Time-RCD gains 0.065 and
Syntropic nothing on TSB-AD-U, and both stay below \oursone{} (\cref{tab:abl-pipeline}).

\textbf{The prefix helps, but the lead does not depend on it.} Drawing references from the series itself
instead of the prefix costs 0.020 and 0.040. \oursone{} then reads only what Time-RCD reads, the series with no
part declared normal, and scores 0.674 and 0.542 against 0.522 and 0.317 (\cref{tab:abl-inference}). Not
trusting the prefix costs 0.011 and 0.018; without this rule \oursone{}
is still above CHARM (0.683 and 0.565). One reference instead of 16 costs 0.017 on the multivariate track and nothing significant on the univariate one.

\textbf{Averaging helps, and can be distilled.} Averaging four models adds \sig{0.025} and \sig{0.015} over one
model. One model distilled from the four on synthetic data keeps this gain at the inference cost of a single model
(0.715 and 0.602; developed after the evaluation run, \cref{tab:abl-ensemble}).

\subsection{RQ3: The Limit of the Frozen Pipeline}\label{sec:rq3}

\textbf{TAB-M is the one track \ours{} does not lead.} It reaches 0.361 against
0.526 for AxonAD, a paired difference of \signeg{$-$0.165} ($p=0.0003$; \cref{tab:tab-paired}). The gap comes from one dataset, SKAB \citep{katser2020skab}, which holds 34 of the 47 series. There \ours{} scores 0.323,
below the 0.359 of a constant score; on the remaining 13 series it leads.

\textbf{The cause is a join between two recordings.}\label{sec:join} The pipeline assumes that the prefix and
the data after it are one recording of one process. In SKAB the prefix is a separate recording, and the place
where the two are joined holds a step in every channel whose level differs. Under the prior, a level change
that lasts to the end of a window is an anomaly, so the model flags what follows the join in every window that
contains it.

Call a window \emph{crossing} if it holds points from both sides of the join, and let the test have $m$ points.
Counting window positions gives three facts (\cref{thm:join}). If $m<L$, every window that contains a test
point is crossing. If $m\ge L$, only the first $L-1$ test points can lie in a crossing window. And of the
windows that contain the $j$-th test point, a fraction $(L-j)/L$ is crossing.

That the model raises its score in a crossing window is measured below. At resolution $k$ the test has $\lfloor m/k\rfloor$ points, so the first fact applies whenever $m<kL$: for a test of 1{,}024 points, at four of the six resolutions (\cref{cor:resolutions}). By the third fact the crossing fraction falls linearly with $j$, so an averaged score ranks test points by \emph{time since
the join} and not by anomaly (\cref{cor:clock}).

\textbf{SKAB has this structure.} Its tests are about 1{,}100 points long, and in 25 of the 34 series the
normal part of the test lies 30 to 60 prefix standard deviations away from the prefix on half of the channels.
On these series the score decays with the time since the test began (rank correlation $-0.98$), as
\cref{cor:clock} describes.

\begin{figure}[t]
\centering
\includegraphics[width=\linewidth]{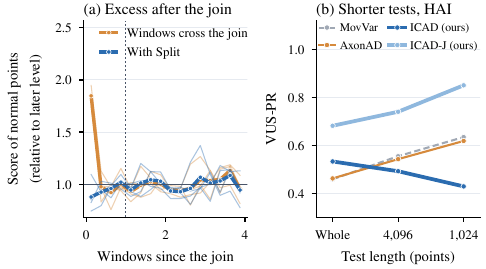}
\caption{\textbf{A join inflates scores for one window, which is everything when the test is short.}
Development data (HAI). (a) Mean score of \emph{normal} points against the time since the join, relative to its
later level; thin lines are single resolutions. (b) Mean VUS-PR when the test is cut into shorter stretches.
Values: \cref{tab:join,tab:hai}.}
\label{fig:join}
\end{figure}

\textbf{The effect can be measured directly.} After all benchmarks had been seen, we built a development track
from HAI \citep{shin2020hai}, an industrial-control testbed whose prefix is also a separate recording. Right
after the join, normal points score nearly twice their later level, and the excess is gone after one window
(\cref{fig:join}a). Cutting the same tests into stretches of 1{,}024 points turns this transient into the
whole test: \ours{} falls from 0.533 to 0.429, while every other method improves (\cref{fig:join}b).

\textbf{Two rules repair it without retraining.} \emph{\Split}: the prefix and the data after it are cut into
windows separately, so no query crosses the join, and a resolution at which the test is shorter than one
window is left out (\cref{prop:split}). \emph{\Align}: a query far from its reference is compressed by the
normalisation (\cref{lem:squash}). \Align{} acts on each channel whose median after the prefix lies more than 3
prefix standard deviations from the prefix median. There the later data are scored a second time, after being
moved onto the prefix's median and median absolute deviation, and each point keeps the lower of its two scores. This undoes an affine
change of operating point exactly (\cref{prop:align}). We write \oursJ{} for \ours{} with both rules, the
\emph{join-aware} pipeline. With \Split{}, the excess after the join does not appear (\cref{fig:join}a), and on
the 1{,}024-point stretches \oursJ{} reaches 0.851. Run post-hoc on the benchmark tracks, \oursJ{} raises TAB-M
from 0.361 to 0.506, no longer significantly below AxonAD ($p=0.45$), and changes the other four tracks by at
most $+0.013$ (\cref{tab:remedy}). Retraining with operating-point changes in the prior did not help
(\cref{app:development}). HAI and TAB-M informed these rules, so none of these numbers is a test of them.

\begin{figure}[t]
\centering
\includegraphics[width=\linewidth]{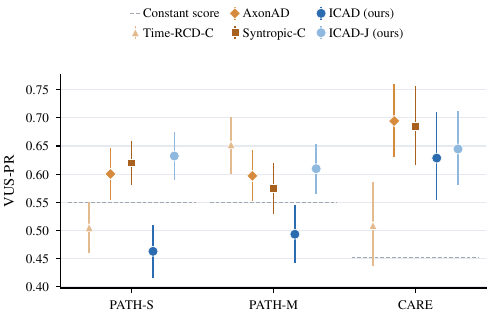}
\caption{\textbf{On data seen for the first time, the predicted drop appears and the join-aware pipeline
removes it.} Mean VUS-PR with 95\% intervals.  All methods and values: \cref{tab:path,tab:care}.}
\label{fig:fresh}
\end{figure}

\subsection{RQ4: The Join-Aware Pipeline on New Data}\label{sec:rq4}

To test \oursJ{}, we fixed the protocol, the entries and the baselines in writing and then ran each once on three datasets outside the benchmarks above that we had not used before. All three have a
separate prefix recording. From \emph{PATH} \citep{correia2025path}, simulated drives of an electric
powertrain, we take the 99 anomalous sequences whose anomaly starts after the first time step, with the prefix
taken from the test's own drive cycle (PATH-S) or from any cycle (PATH-M). \emph{CARE} \citep{gueck2024care}
holds 45 labelled events of real wind turbines, and \emph{MetroPT} \citep{davari2021metropt3,veloso2022metropt}
6 failures of train compressors.

\textbf{The predicted drop appears, and the join-aware pipeline removes it.} PATH has the structure of
\cref{thm:join}, short tests after a separate prefix, and the frozen \ours{} scores 0.463 and 0.493 there, below
a constant score (0.550), as on SKAB. \oursJ{} reaches \sig{0.632} and \sig{0.610} (both gains $p<0.0001$;
\cref{fig:fresh}).

\textbf{\oursJ{} is among the best three on every dataset, without fitting.} No baseline is in the top three
on all of PATH-S, PATH-M and CARE; \oursJ{} is, without a parameter fitted to any of them. On PATH-S, where
five of the nine baselines do not exceed a constant score, it has the highest mean (0.632 against 0.620 for
Syntropic applied per channel, $p=0.33$). On PATH-M it is second, behind Time-RCD applied per channel
($-0.042$, $p=0.039$), and on CARE third, behind AxonAD (0.645 against 0.694, $p=0.030$). On the six MetroPT
failures, too few for a test, it reaches 0.803 next to 0.823 for PCA (\cref{tab:metropt}).

% main/conclusion.tex
\section{Conclusion}\label{sec:conclusion}

Anomaly detection in time series can be posed as a comparison that is learned once, from synthetic data, and
then applied by reading the normal data a benchmark provides. A 2.7M-parameter model trained this way, with a
prior that models annotation as well as anomalies, leads four of five tracks of three benchmarks with a single
frozen configuration. Because the model approximates a posterior under a known prior, the one track it does
not lead could be traced to one assumption, that prefix and test are one recording; the drop this predicts
appeared on new data and was repaired without retraining.

\textbf{Limitations.} \ours{} needs a stretch of data declared normal. Benchmarks provide one, and where none
is declared the references can be drawn from the series itself, at a cost of 0.020 and 0.040 VUS-PR on TSB-AD
(\cref{sec:rq2}). Channels are scored independently and combined afterwards, so an anomaly that exists only in
the relation between channels is not seen; a comparison that reads several channels jointly is the natural
extension.

\section*{Impact Statement}
This work aims to make anomaly detection for monitoring applications cheaper to deploy. A detector that is
believed more than it deserves can cause harm where alarms guide maintenance or safety decisions; we therefore state the conditions under which ours is unreliable, and why. We see no further societal consequences that need to be highlighted here.

\FloatBarrier
\bibliography{main}

\begin{thebibliography}{54}
\providecommand{\natexlab}[1]{#1}
\providecommand{\url}[1]{\texttt{#1}}
\expandafter\ifx\csname urlstyle\endcsname\relax
  \providecommand{\doi}[1]{doi: #1}\else
  \providecommand{\doi}{doi: \begingroup \urlstyle{rm}\Url}\fi

\bibitem[Ansari et~al.(2024)Ansari, Stella, Turkmen, Zhang, Mercado, Shen,
  Shchur, Rangapuram, Pineda~Arango, Kapoor, Zschiegner, Maddix, Wang, Mahoney,
  Torkkola, Wilson, Bohlke-Schneider, and Wang]{ansari2024chronos}
Ansari, A.~F., Stella, L., Turkmen, C., Zhang, X., Mercado, P., Shen, H.,
  Shchur, O., Rangapuram, S.~S., Pineda~Arango, S., Kapoor, S., Zschiegner, J.,
  Maddix, D.~C., Wang, H., Mahoney, M.~W., Torkkola, K., Wilson, A.~G.,
  Bohlke-Schneider, M., and Wang, Y.
\newblock Chronos: Learning the language of time series.
\newblock \emph{Transactions on Machine Learning Research}, 2024.
\newblock URL \url{https://arxiv.org/abs/2403.07815}.

\bibitem[Carmona et~al.(2022)Carmona, Aubet, Flunkert, and
  Gasthaus]{carmona2022ncad}
Carmona, C.~U., Aubet, F.-X., Flunkert, V., and Gasthaus, J.
\newblock Neural contextual anomaly detection for time series.
\newblock In \emph{Proceedings of the Thirty-First International Joint
  Conference on Artificial Intelligence}, pp.\  2843--2851, 2022.
\newblock \doi{10.24963/ijcai.2022/394}.

\bibitem[{CloudWise}(2021)]{cloudwisegaia}
{CloudWise}.
\newblock {GAIA}: Generic {AIOps} atlas dataset.
\newblock GitHub repository CloudWise-OpenSource/GAIA-DataSet, 2021.
\newblock URL \url{https://github.com/CloudWise-OpenSource/GAIA-DataSet}.

\bibitem[Correia et~al.(2025)Correia, Goos, B{\"a}ck, and
  Kononova]{correia2025path}
Correia, L., Goos, J.-C., B{\"a}ck, T., and Kononova, A.~V.
\newblock {PATH}: A discrete-sequence dataset for evaluating online
  unsupervised anomaly detection approaches for multivariate time series.
\newblock \emph{Big Data Research}, 42:\penalty0 100573, 2025.
\newblock \doi{10.1016/j.bdr.2025.100573}.

\bibitem[Das et~al.(2024)Das, Kong, Sen, and Zhou]{das2024timesfm}
Das, A., Kong, W., Sen, R., and Zhou, Y.
\newblock A decoder-only foundation model for time-series forecasting.
\newblock In \emph{Proceedings of the 41st International Conference on Machine
  Learning}, volume 235 of \emph{Proceedings of Machine Learning Research},
  pp.\  10148--10167, 2024.
\newblock URL \url{https://proceedings.mlr.press/v235/das24c.html}.

\bibitem[Davari et~al.(2021)Davari, Veloso, Ribeiro, Pereira, and
  Gama]{davari2021metropt3}
Davari, N., Veloso, B., Ribeiro, R.~P., Pereira, P.~M., and Gama, J.
\newblock Predictive maintenance based on anomaly detection using deep learning
  for air production unit in the railway industry.
\newblock In \emph{2021 IEEE 8th International Conference on Data Science and
  Advanced Analytics (DSAA)}, pp.\  1--10, 2021.
\newblock \doi{10.1109/DSAA53316.2021.9564181}.

\bibitem[Dooley et~al.(2023)Dooley, Khurana, Mohapatra, Naidu, and
  White]{dooley2023forecastpfn}
Dooley, S., Khurana, G.~S., Mohapatra, C., Naidu, S., and White, C.
\newblock {ForecastPFN}: Synthetically-trained zero-shot forecasting.
\newblock In \emph{Advances in Neural Information Processing Systems 36}, 2023.
\newblock URL \url{https://arxiv.org/abs/2311.01933}.

\bibitem[Dutta et~al.(2025)Dutta, Pakazad, and Ohlsson]{dutta2025charm}
Dutta, U., Pakazad, S.~K., and Ohlsson, H.
\newblock Time to embed: Unlocking foundation models for time series with
  channel descriptions.
\newblock \emph{arXiv preprint arXiv:2505.14543}, 2025.
\newblock URL \url{https://arxiv.org/abs/2505.14543}.

\bibitem[Dutta et~al.(2026)Dutta, Pastrana, Pakazad, and
  Ohlsson]{dutta2026charm}
Dutta, U., Pastrana, G., Pakazad, S.~K., and Ohlsson, H.
\newblock Giving sensors a voice: Multimodal {JEPA} for semantic time-series
  embeddings.
\newblock In \emph{Proceedings of the 43rd International Conference on Machine
  Learning}, volume 306 of \emph{Proceedings of Machine Learning Research},
  pp.\  27330--27378, 2026.
\newblock URL \url{https://proceedings.mlr.press/v306/dutta26b.html}.

\bibitem[Ekambaram et~al.(2026)Ekambaram, Kumar, Jati, Mukherjee, Sakai,
  Dayama, Gifford, and Kalagnanam]{ekambaram2025tspulse}
Ekambaram, V., Kumar, S., Jati, A., Mukherjee, S., Sakai, T., Dayama, P.,
  Gifford, W.~M., and Kalagnanam, J.
\newblock {TSPulse}: Tiny pre-trained models with disentangled representations
  for rapid time-series analysis.
\newblock In \emph{International Conference on Learning Representations}, 2026.
\newblock URL \url{https://arxiv.org/abs/2505.13033}.

\bibitem[Faber et~al.(2025)Faber, Pietro{\'n}, {\.Z}urek, and
  Corizzo]{faber2025xlstmad}
Faber, K., Pietro{\'n}, M., {\.Z}urek, D., and Corizzo, R.
\newblock {xLSTMAD}: A powerful {xLSTM}-based method for anomaly detection.
\newblock In \emph{2025 IEEE International Conference on Data Mining (ICDM)},
  pp.\  247--256, 2025.
\newblock \doi{10.1109/ICDM65498.2025.00032}.

\bibitem[Gneiting \& Raftery(2007)Gneiting and Raftery]{gneiting2007proper}
Gneiting, T. and Raftery, A.~E.
\newblock Strictly proper scoring rules, prediction, and estimation.
\newblock \emph{Journal of the American Statistical Association}, 102\penalty0
  (477):\penalty0 359--378, 2007.
\newblock \doi{10.1198/016214506000001437}.

\bibitem[Goswami et~al.(2024)Goswami, Szafer, Choudhry, Cai, Li, and
  Dubrawski]{goswami2024moment}
Goswami, M., Szafer, K., Choudhry, A., Cai, Y., Li, S., and Dubrawski, A.
\newblock {MOMENT}: A family of open time-series foundation models.
\newblock In \emph{Proceedings of the 41st International Conference on Machine
  Learning}, volume 235 of \emph{Proceedings of Machine Learning Research},
  pp.\  16115--16152, 2024.
\newblock URL \url{https://proceedings.mlr.press/v235/goswami24a.html}.

\bibitem[G{\"u}ck et~al.(2024)G{\"u}ck, Roelofs, and Faulstich]{gueck2024care}
G{\"u}ck, C., Roelofs, C. M.~A., and Faulstich, S.
\newblock {CARE} to compare: A real-world benchmark dataset for early fault
  detection in wind turbine data.
\newblock \emph{Data}, 9\penalty0 (12):\penalty0 138, 2024.
\newblock \doi{10.3390/data9120138}.

\bibitem[Han \& Lee(2025)Han and Lee]{han2025timerep}
Han, C.~S. and Lee, K.~M.
\newblock Leveraging intermediate representations of time series foundation
  models for anomaly detection.
\newblock \emph{arXiv preprint arXiv:2509.12650}, 2025.
\newblock URL \url{https://arxiv.org/abs/2509.12650}.

\bibitem[He et~al.(2026)He, Qiao, Chen, Yi, and Pang]{he2026timeradar}
He, H., Qiao, H., Chen, Y., Yi, K., and Pang, G.
\newblock {TimeRadar}: A domain-rotatable foundation model for time series
  anomaly detection.
\newblock In \emph{Proceedings of the 32nd ACM SIGKDD Conference on Knowledge
  Discovery and Data Mining}, pp.\  1602--1613. ACM, 2026.
\newblock \doi{10.1145/3770855.3818062}.

\bibitem[Hinton et~al.(2015)Hinton, Vinyals, and Dean]{hinton2015distilling}
Hinton, G., Vinyals, O., and Dean, J.
\newblock Distilling the knowledge in a neural network.
\newblock \emph{arXiv preprint arXiv:1503.02531}, 2015.
\newblock URL \url{https://arxiv.org/abs/1503.02531}.

\bibitem[Hollmann et~al.(2023)Hollmann, M{\"u}ller, Eggensperger, and
  Hutter]{hollmann2023tabpfn}
Hollmann, N., M{\"u}ller, S., Eggensperger, K., and Hutter, F.
\newblock {TabPFN}: A transformer that solves small tabular classification
  problems in a second.
\newblock In \emph{International Conference on Learning Representations}, 2023.
\newblock URL \url{https://arxiv.org/abs/2207.01848}.

\bibitem[Hollmann et~al.(2025)Hollmann, M{\"u}ller, Purucker, Krishnakumar,
  K{\"o}rfer, Hoo, Schirrmeister, and Hutter]{hollmann2025tabpfn}
Hollmann, N., M{\"u}ller, S., Purucker, L., Krishnakumar, A., K{\"o}rfer, M.,
  Hoo, S.~B., Schirrmeister, R.~T., and Hutter, F.
\newblock Accurate predictions on small data with a tabular foundation model.
\newblock \emph{Nature}, 637\penalty0 (8045):\penalty0 319--326, 2025.
\newblock \doi{10.1038/s41586-024-08328-6}.

\bibitem[Hoo et~al.(2026)Hoo, M{\"u}ller, Salinas, and Hutter]{hoo2025tabpfnts}
Hoo, S.~B., M{\"u}ller, S., Salinas, D., and Hutter, F.
\newblock From tables to time: Extending {TabPFN-v2} to time series
  forecasting.
\newblock \emph{Transactions on Machine Learning Research}, 2026.
\newblock URL \url{https://openreview.net/forum?id=KIkQj8VOUY}.

\bibitem[Jeong et~al.(2023)Jeong, Yang, Ryu, Park, and
  Kang]{jeong2023anomalybert}
Jeong, Y., Yang, E., Ryu, J.~H., Park, I., and Kang, M.
\newblock {AnomalyBERT}: Self-supervised transformer for time series anomaly
  detection using data degradation scheme.
\newblock \emph{arXiv preprint arXiv:2305.04468}, 2023.
\newblock URL \url{https://arxiv.org/abs/2305.04468}.

\bibitem[Katser \& Kozitsin(2020)Katser and Kozitsin]{katser2020skab}
Katser, I.~D. and Kozitsin, V.~O.
\newblock {SKAB} -- {Skoltech} anomaly benchmark.
\newblock Kaggle, 2020.
\newblock URL \url{https://www.kaggle.com/dsv/1693952}.

\bibitem[Kim et~al.(2022)Kim, Choi, Choi, Lee, and Yoon]{kim2022rigorous}
Kim, S., Choi, K., Choi, H.-S., Lee, B., and Yoon, S.
\newblock Towards a rigorous evaluation of time-series anomaly detection.
\newblock In \emph{Proceedings of the AAAI Conference on Artificial
  Intelligence}, volume~36, pp.\  7194--7201, 2022.
\newblock \doi{10.1609/aaai.v36i7.20680}.

\bibitem[Lan et~al.(2026{\natexlab{a}})Lan, Gao, Lu, An, Wang, Pan, He, and
  Zhang]{lan2026anlu}
Lan, T., Gao, Y., Lu, Y., An, X., Wang, M., Pan, Y., He, W., and Zhang, C.
\newblock Anlu: Enabling in-context time series anomaly detection in foundation
  models via counterfactual supervision.
\newblock \emph{arXiv preprint arXiv:2610.06180}, 2026{\natexlab{a}}.
\newblock URL \url{https://arxiv.org/abs/2610.06180}.

\bibitem[Lan et~al.(2026{\natexlab{b}})Lan, Le, Li, He, Wang, Liu, and
  Zhang]{timercd2025}
Lan, T., Le, H.~D., Li, J., He, W., Wang, M., Liu, C., and Zhang, C.
\newblock Towards foundation models for zero-shot time series anomaly
  detection: Leveraging synthetic data and relative context discrepancy.
\newblock In \emph{Proceedings of the 43rd International Conference on Machine
  Learning}, volume 306 of \emph{Proceedings of Machine Learning Research},
  pp.\  62494--62529, 2026{\natexlab{b}}.
\newblock URL \url{https://proceedings.mlr.press/v306/lan26b.html}.

\bibitem[Li et~al.(2021)Li, Zhao, Han, Su, Jiao, Wen, and
  Pei]{li2021interfusion}
Li, Z., Zhao, Y., Han, J., Su, Y., Jiao, R., Wen, X., and Pei, D.
\newblock Multivariate time series anomaly detection and interpretation using
  hierarchical inter-metric and temporal embedding.
\newblock In \emph{Proceedings of the 27th ACM SIGKDD Conference on Knowledge
  Discovery \& Data Mining}, pp.\  3220--3230, 2021.
\newblock \doi{10.1145/3447548.3467075}.

\bibitem[Liu et~al.(2008)Liu, Ting, and Zhou]{liu2008iforest}
Liu, F.~T., Ting, K.~M., and Zhou, Z.-H.
\newblock Isolation forest.
\newblock In \emph{2008 Eighth IEEE International Conference on Data Mining},
  pp.\  413--422, 2008.
\newblock \doi{10.1109/ICDM.2008.17}.

\bibitem[Liu \& Paparrizos(2024)Liu and Paparrizos]{liu2024tsbad}
Liu, Q. and Paparrizos, J.
\newblock The elephant in the room: Towards a reliable time-series anomaly
  detection benchmark.
\newblock In \emph{Advances in Neural Information Processing Systems 37
  (Datasets and Benchmarks Track)}, pp.\  108231--108261, 2024.
\newblock URL \url{https://github.com/TheDatumOrg/TSB-AD}.

\bibitem[Loshchilov \& Hutter(2019)Loshchilov and Hutter]{loshchilov2019adamw}
Loshchilov, I. and Hutter, F.
\newblock Decoupled weight decay regularization.
\newblock In \emph{International Conference on Learning Representations}, 2019.
\newblock URL \url{https://arxiv.org/abs/1711.05101}.

\bibitem[Malhotra et~al.(2015)Malhotra, Vig, Shroff, and
  Agarwal]{malhotra2015lstmad}
Malhotra, P., Vig, L., Shroff, G., and Agarwal, P.
\newblock Long short term memory networks for anomaly detection in time series.
\newblock In \emph{Proceedings of the 23rd European Symposium on Artificial
  Neural Networks, Computational Intelligence and Machine Learning (ESANN)},
  pp.\  89--94, 2015.
\newblock URL
  \url{https://www.esann.org/sites/default/files/proceedings/legacy/es2015-56.pdf}.

\bibitem[Maru \& Sato(2025)Maru and Sato]{maru2025ratfm}
Maru, C. and Sato, S.
\newblock {RATFM}: Retrieval-augmented time series foundation model for anomaly
  detection.
\newblock \emph{arXiv preprint arXiv:2506.02081}, 2025.
\newblock URL \url{https://arxiv.org/abs/2506.02081}.

\bibitem[M{\"u}ller et~al.(2022)M{\"u}ller, Hollmann, Pineda~Arango, Grabocka,
  and Hutter]{muller2022pfn}
M{\"u}ller, S., Hollmann, N., Pineda~Arango, S., Grabocka, J., and Hutter, F.
\newblock Transformers can do {Bayesian} inference.
\newblock In \emph{International Conference on Learning Representations}, 2022.
\newblock URL \url{https://arxiv.org/abs/2112.10510}.

\bibitem[Munir et~al.(2019)Munir, Siddiqui, Dengel, and
  Ahmed]{munir2019deepant}
Munir, M., Siddiqui, S.~A., Dengel, A., and Ahmed, S.
\newblock {DeepAnT}: A deep learning approach for unsupervised anomaly
  detection in time series.
\newblock \emph{IEEE Access}, 7:\penalty0 1991--2005, 2019.
\newblock \doi{10.1109/ACCESS.2018.2886457}.

\bibitem[{\"O}zer et~al.(2026{\natexlab{a}}){\"O}zer, Ebeling, and
  Enzweiler]{ozer2026axonad}
{\"O}zer, K.-K., Ebeling, R., and Enzweiler, M.
\newblock Surprised by attention: Predictable query dynamics for time series
  anomaly detection.
\newblock In \emph{Machine Learning and Knowledge Discovery in Databases.
  Applied Data Science Track, Demo Track and Industrial Track ({ECML PKDD}
  2026)}, volume 16950 of \emph{Lecture Notes in Computer Science}, pp.\
  217--234. Springer, 2026{\natexlab{a}}.
\newblock \doi{10.1007/978-3-032-37685-5_13}.

\bibitem[{\"O}zer et~al.(2026{\natexlab{b}}){\"O}zer, Ebeling, and
  Enzweiler]{ozer2026streamvae}
{\"O}zer, K.-K., Ebeling, R., and Enzweiler, M.
\newblock {STREAM-VAE}: Dual-path routing for slow and fast dynamics in vehicle
  telemetry anomaly detection.
\newblock In \emph{2026 IEEE Intelligent Vehicles Symposium (IV)}, pp.\
  444--451, 2026{\natexlab{b}}.
\newblock \doi{10.1109/IV66570.2026.11623993}.

\bibitem[Paparrizos et~al.(2022)Paparrizos, Boniol, Palpanas, Tsay, Elmore, and
  Franklin]{paparrizos2022vus}
Paparrizos, J., Boniol, P., Palpanas, T., Tsay, R.~S., Elmore, A., and
  Franklin, M.~J.
\newblock Volume under the surface: A new accuracy evaluation measure for
  time-series anomaly detection.
\newblock \emph{Proceedings of the VLDB Endowment}, 15\penalty0 (11):\penalty0
  2774--2787, 2022.
\newblock \doi{10.14778/3551793.3551830}.

\bibitem[Qiu et~al.(2025)Qiu, Li, Qiu, Hu, Zhou, Wu, Li, Guo, Zhou, Sheng, Hu,
  Jensen, and Yang]{qiu2025tab}
Qiu, X., Li, Z., Qiu, W., Hu, S., Zhou, L., Wu, X., Li, Z., Guo, C., Zhou, A.,
  Sheng, Z., Hu, J., Jensen, C.~S., and Yang, B.
\newblock {TAB}: Unified benchmarking of time series anomaly detection methods.
\newblock \emph{Proceedings of the VLDB Endowment}, 18\penalty0 (9):\penalty0
  2775--2789, 2025.
\newblock \doi{10.14778/3746405.3746407}.

\bibitem[Ren et~al.(2019)Ren, Xu, Wang, Yi, Huang, Kou, Xing, Yang, Tong, and
  Zhang]{ren2019sr}
Ren, H., Xu, B., Wang, Y., Yi, C., Huang, C., Kou, X., Xing, T., Yang, M.,
  Tong, J., and Zhang, Q.
\newblock Time-series anomaly detection service at {Microsoft}.
\newblock In \emph{Proceedings of the 25th ACM SIGKDD International Conference
  on Knowledge Discovery \& Data Mining}, pp.\  3009--3017, 2019.
\newblock \doi{10.1145/3292500.3330680}.

\bibitem[Rieth et~al.(2017)Rieth, Amsel, Tran, and Cook]{rieth2017tep}
Rieth, C.~A., Amsel, B.~D., Tran, R., and Cook, M.~B.
\newblock Additional {Tennessee Eastman} process simulation data for anomaly
  detection evaluation, 2017.
\newblock URL \url{https://doi.org/10.7910/DVN/6C3JR1}.

\bibitem[Roth et~al.(2022)Roth, Pemula, Zepeda, Sch{\"o}lkopf, Brox, and
  Gehler]{roth2022patchcore}
Roth, K., Pemula, L., Zepeda, J., Sch{\"o}lkopf, B., Brox, T., and Gehler, P.
\newblock Towards total recall in industrial anomaly detection.
\newblock In \emph{Proceedings of the IEEE/CVF Conference on Computer Vision
  and Pattern Recognition}, pp.\  14298--14308, 2022.
\newblock \doi{10.1109/CVPR52688.2022.01392}.

\bibitem[Shen et~al.(2025)Shen, Wen, and Akoglu]{shen2025fomo0d}
Shen, Y., Wen, H., and Akoglu, L.
\newblock {FoMo-0D}: A foundation model for zero-shot tabular outlier
  detection.
\newblock \emph{Transactions on Machine Learning Research}, 2025.
\newblock URL \url{https://arxiv.org/abs/2409.05672}.

\bibitem[Shentu et~al.(2025)Shentu, Li, Zhao, Shu, Rao, Pan, Yang, and
  Guo]{shentu2025dada}
Shentu, Q., Li, B., Zhao, K., Shu, Y., Rao, Z., Pan, L., Yang, B., and Guo, C.
\newblock Towards a general time series anomaly detector with adaptive
  bottlenecks and dual adversarial decoders.
\newblock In \emph{International Conference on Learning Representations}, 2025.
\newblock URL \url{https://arxiv.org/abs/2405.15273}.

\bibitem[Shin et~al.(2020)Shin, Lee, Yun, and Kim]{shin2020hai}
Shin, H.-K., Lee, W., Yun, J.-H., and Kim, H.
\newblock {HAI} 1.0: {HIL}-based augmented {ICS} security dataset.
\newblock In \emph{13th USENIX Workshop on Cyber Security Experimentation and
  Test (CSET 20)}, 2020.
\newblock URL \url{https://www.usenix.org/conference/cset20/presentation/shin}.

\bibitem[Shyu et~al.(2003)Shyu, Chen, Sarinnapakorn, and Chang]{shyu2003pca}
Shyu, M.-L., Chen, S.-C., Sarinnapakorn, K., and Chang, L.
\newblock A novel anomaly detection scheme based on principal component
  classifier.
\newblock In \emph{Proceedings of the IEEE Foundations and New Directions of
  Data Mining Workshop, in conjunction with the Third IEEE International
  Conference on Data Mining (ICDM'03)}, pp.\  172--179, 2003.

\bibitem[Su et~al.(2019)Su, Zhao, Niu, Liu, Sun, and Pei]{su2019omnianomaly}
Su, Y., Zhao, Y., Niu, C., Liu, R., Sun, W., and Pei, D.
\newblock Robust anomaly detection for multivariate time series through
  stochastic recurrent neural network.
\newblock In \emph{Proceedings of the 25th ACM SIGKDD International Conference
  on Knowledge Discovery \& Data Mining}, pp.\  2828--2837, 2019.
\newblock \doi{10.1145/3292500.3330672}.

\bibitem[Vaswani et~al.(2017)Vaswani, Shazeer, Parmar, Uszkoreit, Jones, Gomez,
  Kaiser, and Polosukhin]{vaswani2017attention}
Vaswani, A., Shazeer, N., Parmar, N., Uszkoreit, J., Jones, L., Gomez, A.~N.,
  Kaiser, {\L}., and Polosukhin, I.
\newblock Attention is all you need.
\newblock In \emph{Advances in Neural Information Processing Systems 30}, 2017.
\newblock URL \url{https://arxiv.org/abs/1706.03762}.

\bibitem[Veloso et~al.(2022)Veloso, Ribeiro, Gama, and
  Pereira]{veloso2022metropt}
Veloso, B., Ribeiro, R.~P., Gama, J., and Pereira, P.~M.
\newblock The {MetroPT} dataset for predictive maintenance.
\newblock \emph{Scientific Data}, 9\penalty0 (1):\penalty0 764, 2022.
\newblock \doi{10.1038/s41597-022-01877-3}.

\bibitem[Vovk et~al.(2005)Vovk, Gammerman, and Shafer]{vovk2005algorithmic}
Vovk, V., Gammerman, A., and Shafer, G.
\newblock \emph{Algorithmic Learning in a Random World}.
\newblock Springer, New York, 2005.
\newblock \doi{10.1007/b106715}.

\bibitem[Wilcoxon(1945)]{wilcoxon1945}
Wilcoxon, F.
\newblock Individual comparisons by ranking methods.
\newblock \emph{Biometrics Bulletin}, 1\penalty0 (6):\penalty0 80--83, 1945.
\newblock \doi{10.2307/3001968}.

\bibitem[Wu \& Keogh(2023)Wu and Keogh]{wu2021flawed}
Wu, R. and Keogh, E.~J.
\newblock Current time series anomaly detection benchmarks are flawed and are
  creating the illusion of progress.
\newblock \emph{IEEE Transactions on Knowledge and Data Engineering},
  35\penalty0 (3):\penalty0 2421--2429, 2023.
\newblock \doi{10.1109/TKDE.2021.3112126}.

\bibitem[Yeh(2026)]{yeh2026mmpad}
Yeh, C.-C.~M.
\newblock Matrix profile for time-series anomaly detection: A reproducible
  open-source benchmark on {TSB-AD}.
\newblock \emph{arXiv preprint arXiv:2604.02445}, 2026.
\newblock URL \url{https://arxiv.org/abs/2604.02445}.

\bibitem[Zhou et~al.(2026)Zhou, Brif, and Lourentzou]{mtsbench2025}
Zhou, X., Brif, C., and Lourentzou, I.
\newblock {mTSBench}: Benchmarking multivariate time series anomaly detection
  and model selection at scale.
\newblock \emph{Transactions on Machine Learning Research}, 2026.
\newblock URL \url{https://arxiv.org/abs/2506.21550}.

\bibitem[Zhu \& Pang(2024)Zhu and Pang]{zhu2024inctrl}
Zhu, J. and Pang, G.
\newblock Toward generalist anomaly detection via in-context residual learning
  with few-shot sample prompts.
\newblock In \emph{Proceedings of the IEEE/CVF Conference on Computer Vision
  and Pattern Recognition}, pp.\  17826--17836, 2024.
\newblock \doi{10.1109/CVPR52733.2024.01688}.

\bibitem[Zhu et~al.(2026)Zhu, Carpentier, and Verbeke]{zhu2026oneliners}
Zhu, X., Carpentier, L., and Verbeke, M.
\newblock When foundation models are one-liners: Limitations and future
  directions for time series anomaly detection.
\newblock In \emph{International Conference on Learning Representations}, 2026.
\newblock URL \url{https://iclr.cc/virtual/2026/poster/10010437}.

\end{thebibliography}
\bibliographystyle{icml2026}

\newpage
\appendix
\onecolumn
\setcounter{tocdepth}{2}
\tableofcontents
\newpage
\renewcommand{\arraystretch}{1.15}
% appendix/glossary.tex
\section{Glossary}\label{app:glossary}

Names used in the text, tables and figures. Symbols are in \cref{tab:notation}.

\begin{table}[H]
\centering\small
\caption{Glossary of method names, tracks and terms.}
\label{tab:glossary}
\fitwidth{%
\begin{tabular}{l p{11.2cm} l}
\toprule
\rowcolor{hdrbg}Name & Meaning & Defined in \\
\midrule
\grouprow{3}{Our entries}{}
\oursone & One model with the frozen inference pipeline & \cref{sec:pipeline} \\
\ours & \emph{In-Context Anomaly Detector}: mean of the scores of four models (three training seeds and one model of the prior with intermittent activity), frozen pipeline; the headline entry & \cref{sec:setup} \\
\oursJ & \ours{} with the join-aware pipeline (\Split{} and \Align); some tables also give it with one model & \cref{sec:join} \\
\oursD & One model distilled from the four models of \ours{} on synthetic data & \cref{app:impl} \\
\Split & Prefix and later data are cut into windows separately; too-coarse resolutions are left out & \cref{sec:join} \\
\Align & Data after the prefix are mapped back onto the prefix's median and spread in channels that moved & \cref{sec:join} \\
\midrule
\grouprow{3}{Terms}{}
Prefix & The leading stretch of a series that the benchmark declares free of anomalies & \cref{sec:task} \\
Reference, query & The window of normal data and the window to be judged & \cref{sec:task} \\
Prior & The distribution of synthetic training triples & \cref{sec:prior} \\
Annotation model & The part of the prior that draws labels: margins and frequent outliers & \cref{sec:prior} \\
Resolution & A downsampling factor at which the series is scored & \cref{sec:pipeline} \\
Join & The place where a separately recorded prefix meets the test data & \cref{sec:join} \\
Crossing window & A window with points on both sides of the join & \cref{thm:join} \\
Frozen & Fixed before the evaluation data were touched, and run once & \cref{sec:setup} \\
Post-hoc & Developed after, and in response to, a run on the data in question & \cref{sec:setup} \\
Zero-shot & No parameter is fitted to the series; the prefix is read as context & \cref{sec:task} \\
VUS-PR & Area under the precision-recall curve, averaged over tolerance buffer lengths; between 0 and 1 & \cref{app:metrics} \\
W/L & Series won and lost by more than 0.01 VUS-PR & \cref{app:metrics} \\
\midrule
\grouprow{3}{Tracks}{}
TSB-AD-U, TSB-AD-M & Evaluation lists of TSB-AD, 350 univariate and 180 multivariate series & \cref{app:datasets} \\
mTSBench & 344 multivariate series from 19 datasets & \cref{app:datasets} \\
TAB-U, TAB-M & Series of TAB in neither benchmark above: 184 univariate, 47 multivariate & \cref{app:datasets} \\
PATH-S, PATH-M & 99 powertrain sequences; prefix from the same drive cycle, or from mixed cycles & \cref{app:datasets} \\
CARE, MetroPT & 45 wind-turbine events; 6 compressor failures & \cref{app:datasets} \\
HAI, TEP & Development tracks with a separate prefix recording & \cref{app:datasets} \\
\midrule
\grouprow{3}{Baseline names}{}
Constant, Random & A constant score; a random score & \cref{app:baselines} \\
MovVar & Variance in a moving window of 96 points & \cref{app:baselines} \\
-C suffix & A univariate method applied to each channel, scores averaged (our adaptation) & \cref{app:baselines} \\
Time-RCD-M & Time-RCD with its multivariate checkpoint & \cref{app:baselines} \\
\bottomrule
\end{tabular}}
\end{table}

% appendix/theory.tex
\section{Theoretical Results and Proofs}\label{app:theory}

This appendix states and proves every result the main text refers to. \Cref{tab:theory-map} lists them with
what each is used for, and \cref{tab:notation} collects the notation. Each result is followed by its proof,
written as numbered steps with one transformation per line and the reason beside it. Which statements were also
checked by machine is listed in \cref{app:formal}.

\begin{table}[H]
\centering\small
\caption{Map of the theoretical results. Kind: \emph{standard} marks a known fact applied to our setting;
\emph{ours} marks a statement specific to this method.}
\label{tab:theory-map}
\fitwidth{%
\begin{tabular}{l l l l}
\toprule
\rowcolor{hdrbg}Result & Statement in one line & Kind & Used for \\
\midrule
\Cref{prop:posterior} & The loss minimiser is the posterior under the prior & standard & Reading of the model (\cref{sec:model}) \\
\Cref{cor:average} & Averaging models does not raise the loss under the prior & standard & The four-model entry \\
\Cref{prop:units} & The output is invariant to a common positive affine map & ours & Normalisation \\
\Cref{lem:squash} & A query far from its reference is compressed & ours & \Align{} (\cref{sec:join}) \\
\Cref{prop:min} & Minimum over references: geometric false alarms, linear misses & ours & 16 references \\
\Cref{prop:calib} & Calibrated scores exceed zero with probability at most $1-\gamma$ & standard & Calibration \\
\Cref{prop:rms} & A root mean square dilutes a sparse anomaly less than a mean & ours & Channel rule \\
\Cref{prop:coverage} & Six resolutions cover anomaly lengths 4 to 8{,}192 & ours & Resolutions \\
\Cref{prop:trust} & Lowering prefix scores cannot lower point-wise precision & ours & Trusted prefix \\
\Cref{thm:join} & A join contaminates every window of a short test & ours & The limit (\cref{sec:rq3}) \\
\Cref{cor:resolutions} & Which resolutions are fully contaminated & ours & The limit \\
\Cref{cor:clock} & The averaged score decreases with time since the join & ours & The limit \\
\Cref{prop:split} & Separate tilings contain no crossing window & ours & \Split{} \\
\Cref{prop:align} & Robust re-mapping undoes an affine change & ours & \Align{} \\
\bottomrule
\end{tabular}}
\end{table}

\subsection{Setting and Notation}\label{app:notation}

\begin{table}[H]
\centering\small
\caption{Notation.}
\label{tab:notation}
\fitwidth{%
\begin{tabular}{l l}
\toprule
\rowcolor{hdrbg}Symbol & Meaning \\
\midrule
\grouprow{2}{Data}{}
$x_{1:T}\in\R^{T\times C}$ & a series of $T$ points and $C$ channels \\
$n_0$ & length of the prefix, the leading part declared free of anomalies \\
$s_t$ & final anomaly score of point $t$ \\
\midrule
\grouprow{2}{The comparison}{}
$r\in\R^{R}$, $q\in\R^{L}$ & reference window and query window of one channel, $R=L=512$ \\
$y\in\{0,1\}^{L}$ & labels of the query points \\
$\prior$ & the synthetic prior, a distribution over triples $(r,q,y)$ \\
$\pi_t(r,q)$ & posterior probability $\prior(y_t=1\mid r,q)$ \\
$f_\theta(r,q)\in(0,1)^{L}$ & the model's probability for each query point \\
$\mathcal{L}(f)$ & expected binary cross-entropy of $f$ under $\prior$ \\
$\mu_r,\sigma_r$ & mean and standard deviation of the reference \\
$\phi_r$ & normalisation by the reference, \cref{eq:norm}; $\varepsilon=10^{-5}$ \\
\midrule
\grouprow{2}{The pipeline}{}
$\res=\{1,2,4,8,16,32\}$ & resolutions (downsampling factors); $k$ denotes one of them \\
$K$ & number of reference draws per query, $K=16$ \\
$\bar f_j$ & model output for reference draw $j$, averaged over overlapping query windows \\
$\hat\kappa_c$ & calibration level of channel $c$: its 95th-percentile score on the prefix \\
$p^{(k)}_c$ & calibrated score of channel $c$ at resolution $k$ \\
$\gamma$ & calibration quantile, $\gamma=0.95$ \\
\midrule
\grouprow{2}{The join}{}
$b$, $m$, $n$ & last position before the join; number of points after it; $n=b+m$ \\
$j$ & offset of a test point after the join ($j=1$ is the first) \\
$w(j)$ & fraction of the windows containing offset $j$ that are crossing \\
$\tilde\mu_0,\tilde\mu_1$; $d_0,d_1$ & medians, and median absolute deviations, before and after the join \\
$\sigma_0$ & standard deviation of the prefix \\
\bottomrule
\end{tabular}}
\end{table}

Throughout, a \emph{window} of length $L$ starting at $u$ is the set of positions $\{u,\dots,u+L-1\}$, and
positions are counted at the resolution under consideration. The loss is
\begin{equation}\label{eq:loss}
\mathcal{L}(f)=\E_{(r,q,y)\sim\prior}\Big[-\tfrac1L\sum_{t=1}^{L}\big(y_t\log f(r,q)_t+(1-y_t)\log(1-f(r,q)_t)\big)\Big].
\end{equation}

% ---------------------------------------------------------------------------------------------------------
\subsection{The Model as a Posterior}\label{app:proof-posterior}

\begin{resbox}
\propposterior*
\end{resbox}

\begin{proof}
Fix $(r,q)$ and $t$, and write $\pi=\pi_t(r,q)$ and $p=f(r,q)_t$.

\emph{Step 1 (condition on the input).} Given $(r,q)$, the label $y_t$ equals 1 with probability $\pi$. The
conditional expectation of the loss of point $t$ is therefore
$h(p)=-\pi\log p-(1-\pi)\log(1-p)$.

\emph{Step 2 (the excess is a divergence).}
\begin{align*}
h(p)-h(\pi)
&=-\pi\log p-(1-\pi)\log(1-p)+\pi\log\pi+(1-\pi)\log(1-\pi) \why{definition of $h$}\\
&=\pi\log\frac{\pi}{p}+(1-\pi)\log\frac{1-\pi}{1-p} \why{collect terms}\\
&=\KL\big(\Ber(\pi)\,\|\,\Ber(p)\big). \why{definition of $\KL$}
\end{align*}

\emph{Step 3 (average).} Taking the expectation over $(r,q)$ and the mean over $t$ of Step 2 gives, by the
tower property, the stated identity.

\emph{Step 4 (sign and equality).} The divergence is non-negative, and zero only if $p=\pi$ (Gibbs'
inequality). Hence the right-hand side is non-negative, and it vanishes only if $f_t=\pi_t$ almost surely for
every $t$.
\end{proof}

\textit{Remark.} The proposition concerns the minimiser over all measurable functions. A trained network
approximates it to the extent that its loss approaches $\mathcal{L}(\pi)$; we do not bound that gap.

\begin{resbox}
\begin{corollary}[Averaging models]\label{cor:average}
Let $f^{(1)},\dots,f^{(M)}$ take values in $(0,1)^L$ and $\bar f=\tfrac1M\sum_{i} f^{(i)}$. Then
$\mathcal{L}(\bar f)\le\tfrac1M\sum_{i}\mathcal{L}(f^{(i)})$.
\end{corollary}
\end{resbox}

\begin{proof}
For a fixed label $y_t\in\{0,1\}$ the map $p\mapsto -y_t\log p-(1-y_t)\log(1-p)$ is convex on $(0,1)$, as
$-\log$ is convex. By Jensen's inequality the loss of $\bar f$ at each point and sample is at most the mean of
the losses of the $f^{(i)}$. Taking the mean over $t$ and the expectation over $\prior$ preserves the
inequality.
\end{proof}

\textit{Remark.} \ours{} averages final scores of four pipelines, not probabilities of one comparison, and one
of the four models has a slightly different prior. The corollary motivates averaging; that it helps on real
series is an empirical result (\cref{tab:abl-ensemble}).

% ---------------------------------------------------------------------------------------------------------
\subsection{Invariance to Units and Its Limit}

\begin{resbox}
\begin{proposition}[Invariance to units]\label{prop:units}
Let $\varepsilon=0$, $\sigma_r>0$, $a\neq0$ and $c\in\R$. For all $x\in\R$,
\[\phi_{ar+c}(ax+c)=\operatorname{sign}(a)\,\phi_r(x).\]
Hence $f_\theta(ar+c,\,aq+c)=f_\theta(r,q)$ for $a>0$.
\end{proposition}
\end{resbox}

\begin{proof}
\emph{Step 1 (moments of the mapped reference).} The mean of $ar+c$ is $a\mu_r+c$ and its standard deviation is
$|a|\sigma_r$.

\emph{Step 2 (normalise).}
\begin{align*}
\phi_{ar+c}(ax+c)
&=\asinh\!\Big(\frac{(ax+c)-(a\mu_r+c)}{|a|\sigma_r}\Big) \why{\cref{eq:norm}, Step 1}\\
&=\asinh\!\Big(\operatorname{sign}(a)\,\frac{x-\mu_r}{\sigma_r}\Big) \why{$a/|a|=\operatorname{sign}(a)$}\\
&=\operatorname{sign}(a)\,\phi_r(x). \why{$\asinh$ is odd}
\end{align*}

\emph{Step 3 (the network).} The network receives only the normalised values of both windows and their first
differences. For $a>0$ these are unchanged by Step 2, so the output is unchanged.
\end{proof}

With $\varepsilon=10^{-5}$ the invariance holds up to a relative error of $\varepsilon/\sigma_r$ in the
argument. For $a<0$ the inputs change sign; invariance to that is learned from the random sign in the prior and
is not guaranteed.

\begin{resbox}
\begin{lemma}[A distant query is compressed]\label{lem:squash}
Let $|u|\le c<|\delta|$. Then
\[\big|\asinh(\delta+u)-\asinh(\delta)\big|\le\frac{c}{\sqrt{1+(|\delta|-c)^2}}.\]
\end{lemma}
\end{resbox}

\begin{proof}
\emph{Step 1.} $\asinh$ is differentiable with $\asinh'(z)=(1+z^2)^{-1/2}$.

\emph{Step 2.} By the mean value theorem there is a $\xi$ between $\delta$ and $\delta+u$ with
$\asinh(\delta+u)-\asinh(\delta)=u\,(1+\xi^2)^{-1/2}$.

\emph{Step 3.} Since $|u|\le c<|\delta|$, every point between $\delta$ and $\delta+u$ has absolute value at
least $|\delta|-c>0$; in particular $|\xi|\ge|\delta|-c$. Hence
$|u|(1+\xi^2)^{-1/2}\le c\,(1+(|\delta|-c)^2)^{-1/2}$.
\end{proof}

\textit{Reading.} Take a query whose normal level lies $\delta$ reference standard deviations from the
reference, and a feature of size $c$ inside it. At $\delta=30$ and $c=5$ the feature changes the network's
input by at most $5/\sqrt{1+25^2}\approx0.20$; at $\delta=60$, by at most $0.09$. For an unshifted query the
same feature changes the input by $\asinh(5)\approx2.3$. Little signal is left for the network to find anomalies \emph{inside} a shifted regime.

% ---------------------------------------------------------------------------------------------------------
\subsection{Properties behind the Inference Rules}

\begin{resbox}
\begin{proposition}[Minimum over references]\label{prop:min}
Fix a point and a threshold $\tau$. Let $p_1,\dots,p_K$ be its scores against $K$ references drawn
independently, and $m=\min_{j}p_j$. Call a reference \emph{matching} if it shows the normal behaviour the
point belongs to, and let each draw match with probability $\rho>0$.
\textup{(a)} If the point is normal and $\Pr(p_j>\tau\mid \text{draw } j \text{ is the first matching one})\le\alpha$ for every $j$, then
$\Pr(m>\tau)\le\alpha+(1-\rho)^K$.
\textup{(b)} If the point is anomalous and $\Pr(p_j\le\tau)\le\beta$ for every $j$, then $\Pr(m\le\tau)\le K\beta$.
\end{proposition}
\end{resbox}

\begin{proof}
\emph{(a), Step 1.} Let $E$ be the event that no draw matches. By independence, $\Pr(E)=(1-\rho)^K$.

\emph{Step 2.} Outside $E$ let $j^\ast$ be the first matching draw. Since $m\le p_{j^\ast}$, the event
$\{m>\tau\}\setminus E$ is contained in $\{p_{j^\ast}>\tau\}\setminus E$.

\emph{Step 3.}
\begin{align*}
\Pr(m>\tau)&\le\Pr(E)+\Pr(\{m>\tau\}\setminus E) \why{union bound}\\
&\le(1-\rho)^K+\textstyle\sum_{j}\Pr(j^\ast=j)\,\Pr(p_j>\tau\mid j^\ast=j) \why{Steps 1, 2; total probability}\\
&\le(1-\rho)^K+\alpha. \why{assumption; $\sum_j\Pr(j^\ast=j)\le1$}
\end{align*}

\emph{(b).} $\{m\le\tau\}=\bigcup_{j}\{p_j\le\tau\}$, and the union bound gives $K\beta$.
\end{proof}

\textit{Reading.} The rule pays off when $\beta$ is small, that is, when an anomaly looks anomalous against
every normal reference. With a mean in place of the minimum, a single unrepresentative reference raises the
score of a normal point.

\begin{resbox}
\begin{proposition}[False-alarm rate after calibration]\label{prop:calib}
Let $S_1,\dots,S_n$ be the scores of one channel on the calibration part of the prefix and $S$ the score of a
normal point after the prefix. Suppose $(S_1,\dots,S_n,S)$ is exchangeable, let $\gamma\in(0,1)$ and
$i=\lceil\gamma(n+1)\rceil\le n$, and let $\hat\kappa=S_{(i)}$ be the $i$-th smallest calibration score. Then
$\Pr(S>\hat\kappa)\le1-\gamma$.
\end{proposition}
\end{resbox}

\begin{proof}
\emph{Step 1.} $S>S_{(i)}$ holds only if at least $i$ of the $S_1,\dots,S_n$ are strictly smaller than $S$,
that is, only if $S$ is among the $n+1-i$ largest of the $n+1$ values.

\emph{Step 2.} By exchangeability each of the $n+1$ values is equally likely to occupy any rank (ties broken
uniformly at random, which can only enlarge the event), so the probability of Step 1 is at most
$(n+1-i)/(n+1)$.

\emph{Step 3.} $i\ge\gamma(n+1)$ gives $(n+1-i)/(n+1)\le1-\gamma$.
\end{proof}

This is the standard argument of conformal prediction \citep{vovk2005algorithmic}. Two idealisations apply to
our use of it. The implementation takes the interpolated empirical quantile, which differs from $S_{(i)}$ by
at most one rank among several thousand; and scores of neighbouring points are dependent, so the statement
bounds the marginal rate and not the length of runs. Exchangeability fails when the data after the prefix are
at another operating point, the case of \cref{sec:join}.

\begin{resbox}
\begin{proposition}[A root mean square dilutes less than a mean]\label{prop:rms}
Let one of $C\ge1$ channels have score $a$ and the others score $e$, with $a\ge e>0$ and $\lambda=a/e$. Define
the \emph{contrast} of an aggregate as its value divided by its value when all channels score $e$. The
contrasts of the root mean square and of the mean are
\[Q=\sqrt{1+\tfrac{\lambda^2-1}{C}}\quad\text{and}\quad A=1+\tfrac{\lambda-1}{C},\qquad
Q^2-A^2=(\lambda-1)^2\,\tfrac{C-1}{C^2}\ \ge0 .\]
\end{proposition}
\end{resbox}

\begin{proof}
\emph{Step 1 (contrasts).} The mean is $(a+(C-1)e)/C$ and equals $e$ when all channels score $e$, so
$A=1+(\lambda-1)/C$. The root mean square is $\sqrt{(a^2+(C-1)e^2)/C}$, so $Q^2=1+(\lambda^2-1)/C$.

\emph{Step 2 (difference of squares).}
\begin{align*}
Q^2-A^2
&=1+\frac{\lambda^2-1}{C}-1-\frac{2(\lambda-1)}{C}-\frac{(\lambda-1)^2}{C^2} \why{expand $A^2$}\\
&=\frac{(\lambda-1)(\lambda+1)-2(\lambda-1)}{C}-\frac{(\lambda-1)^2}{C^2} \why{factor $\lambda^2-1$}\\
&=\frac{(\lambda-1)^2}{C}-\frac{(\lambda-1)^2}{C^2} \why{$(\lambda+1)-2=\lambda-1$}\\
&=(\lambda-1)^2\,\frac{C-1}{C^2}. \why{common denominator}
\end{align*}

\emph{Step 3.} The last expression is non-negative, and $Q,A>0$, so $Q\ge A$, with equality only if
$\lambda=1$ or $C=1$.
\end{proof}

After calibration $e$ is near zero on most points, so $\lambda$ is large, and the root mean square behaves like
$a/\sqrt{C}$ where the mean behaves like $a/C$.

\begin{resbox}
\begin{proposition}[Coverage of anomaly lengths]\label{prop:coverage}
At resolution $k$ an anomaly of $\ell$ original points lasts $\ell/k$ points. There is a
$k\in\{1,2,4,8,16,32\}$ with $4\le\ell/k\le256$ if and only if $4\le\ell\le8192$. With $k=1$ alone the
condition is $4\le\ell\le256$.
\end{proposition}
\end{resbox}

\begin{proof}
\emph{Step 1.} $4\le\ell/k\le256$ is equivalent to $\ell\in I_k=[4k,\,256k]$.

\emph{Step 2.} For consecutive resolutions $k$ and $2k$ the intervals overlap, since $4\cdot2k=8k\le256k$.
Hence $\bigcup_k I_k$ is the interval from the smallest left end, $4$, to the largest right end,
$256\cdot32=8192$.
\end{proof}

Here $256=L/2$ is the longest segment the prior intervenes on. Spikes of one to three points are covered at
$k=1$ by the prior's spike intervention.

\begin{resbox}
\begin{proposition}[Trusting the prefix]\label{prop:trust}
Let no point $t\le n_0$ be labelled, and let $s'_t=\min_u s_u$ for $t\le n_0$ and $s'_t=s_t$ otherwise. For
every threshold $\tau$, flagging the points with score above $\tau$ gives the same true positives under $s'$
as under $s$ and no more false positives. Hence recall is unchanged and precision does not decrease.
\end{proposition}
\end{resbox}

\begin{proof}
\emph{Case $\tau<\min_u s_u$.} Both scores flag every point.

\emph{Case $\tau\ge\min_u s_u$.} No prefix point is flagged by $s'$, and outside the prefix the two scores
agree. So the points flagged by $s'$ are those flagged by $s$ minus the flagged prefix points. These are
unlabelled, so the true positives are the same and the false positives can only decrease.
\end{proof}

The statement is for point-wise precision and recall. VUS-PR adds tolerance buffers around labelled ranges,
which can reach into the prefix when an anomaly starts right after it; for VUS-PR the benefit of the rule is
empirical (\cref{tab:abl-inference}).

% ---------------------------------------------------------------------------------------------------------
\subsection{A Join inside a Query Window}\label{app:proof-join}

\begin{resbox}
\begin{theorem}[Windows that cross a join]\label{thm:join}
At one resolution, let the join follow position $b$, let $m$ be the number of points after it, and call a
window of length $L$ \emph{crossing} if it contains points on both sides.
\textup{(1)} If $m<L$, every window that contains a test point is crossing.
\textup{(2)} If $m\ge L$, only the first $L-1$ test points can lie in a crossing window, a share of at most
$(L-1)/m$.
\textup{(3)} If all window positions are used, $b\ge L$ and $m\ge 2L$, then among the windows containing the
$j$-th test point, $j\le L-1$, a fraction $(L-j)/L$ is crossing.
\end{theorem}
\end{resbox}

Formally: the sequence has positions $1,\dots,n$ with $n=b+m$, $b\ge1$ and $m\ge1$; a window starts at some
$u$ with $1\le u$ and $u+L-1\le n$; it is crossing if $u\le b<u+L-1$.

\begin{proof}
\emph{(1).} Let a window starting at $u$ contain a test point, so that $u+L-1\ge b+1$.
\begin{align*}
u&\le n-L+1 \why{the window ends at or before $n$}\\
&=b+m-L+1 \why{$n=b+m$}\\
&\le b. \why{$m<L$, integers}
\end{align*}
So the window contains the prefix position $u\le b$ and a test point: it is crossing.

\emph{(2).} A crossing window has $u\le b$, so its last position is $u+L-1\le b+L-1$, that is, offset at most
$L-1$. At most $L-1$ of the $m$ test points have such an offset.

\emph{(3).} Let $1\le j\le L-1$. \emph{Step 1.} A window contains position $b+j$ if and only if
$b+j-L+1\le u\le b+j$. \emph{Step 2.} All these $L$ starts are admissible: $u\ge b+j-L+1\ge1$ because $b\ge L$,
and $u+L-1\le b+j+L-1\le b+2L-2\le n$ because $m\ge 2L$. \emph{Step 3.} Among them, the crossing ones are those
with $u\le b$, namely $u\in\{b+j-L+1,\dots,b\}$: $L-j$ windows. The fraction is $(L-j)/L$.
\end{proof}

\begin{resbox}
\begin{corollary}[Resolutions multiply the damage]\label{cor:resolutions}
Let the test have $m$ original points. At resolution $k$ it has $\lfloor m/k\rfloor$ points, and case \textup{(1)}
of \cref{thm:join} applies whenever $m<kL$. With $L=512$ and $k\in\{1,2,4,8,16,32\}$ this holds at four of the
six resolutions for $m=1024$, at two for $m=4096$, and at none for $m\ge16384$.
\end{corollary}
\end{resbox}

\begin{proof}
$\lfloor m/k\rfloor<L$ if and only if $m<kL$. For $m=1024$: $kL>1024$ for $k\in\{4,8,16,32\}$. For $m=4096$:
$kL>4096$ for $k\in\{16,32\}$. For $m\ge16384=32L$: for no $k\le32$.
\end{proof}

At the remaining resolutions case (2) bounds the affected share of the test by $(L-1)k/m$: for $m=1024$, half
of the test at $k=1$ and all of it but one position at $k=2$.

\begin{resbox}
\begin{corollary}[The score becomes a clock]\label{cor:clock}
Assume the model outputs $p_{\mathrm{hi}}$ for a test point in a crossing window and
$p_{\mathrm{lo}}\le p_{\mathrm{hi}}$ in any other window. Under the conditions of \cref{thm:join}\textup{(3)},
the score of the test point at offset $j$, averaged over the windows that contain it, is
\[\bar p(j)=p_{\mathrm{lo}}+(p_{\mathrm{hi}}-p_{\mathrm{lo}})\,\max\!\big(0,\tfrac{L-j}{L}\big),\]
which is non-increasing in $j$. A mean over resolutions of such functions is non-increasing as well.
\end{corollary}
\end{resbox}

\begin{proof}
By \cref{thm:join}(3) a fraction $w(j)=(L-j)/L$ of the windows containing offset $j\le L-1$ is crossing, and by
\cref{thm:join}(2) none is for $j\ge L$. The average is $w(j)\,p_{\mathrm{hi}}+(1-w(j))\,p_{\mathrm{lo}}$, which
is the display. It is non-increasing because $w$ is and $p_{\mathrm{hi}}\ge p_{\mathrm{lo}}$. Sums of
non-increasing functions are non-increasing.
\end{proof}

The assumption on the model is an idealisation of what the prior implies (a level change lasting to the end of
a window is labelled over its whole extent); the measured counterpart is in \cref{tab:join}. A score that only
decreases with $j$ ranks test points by time since the join. With an anomaly in the middle of a short test,
that ranking is worse than a constant score.

\begin{resbox}
\begin{proposition}[\Split: no query crosses the join]\label{prop:split}
Let $b\ge L$, $m\ge L$ and a stride $1\le s\le L$. Take the window starts
$\{1,1+s,1+2s,\dots\}\cap[1,b-L+1]$ together with $b-L+1$, and
$\{b+1,b+1+s,\dots\}\cap[b+1,n-L+1]$ together with $n-L+1$. Then no window is crossing and every position
$1,\dots,n$ lies in some window.
\end{proposition}
\end{resbox}

\begin{proof}
\emph{No crossing.} Windows of the first family start at $u\le b-L+1$ and so end at or before $b$. Windows of
the second family start after $b$.

\emph{Coverage.} Within the prefix, consecutive starts differ by $s\le L$, so consecutive windows leave no gap;
the first starts at 1 and the last ends at $b$. The same argument applies after the join, from $b+1$ to $n$.
\end{proof}

When $m<kL$ at resolution $k$, the second family is empty and that resolution is left out; the finest
resolution is always kept. By \cref{prop:coverage}, leaving out the resolutions with $k>m/L$ limits the longest
visible anomaly to $m/2$ points, half the test.

\begin{resbox}
\begin{proposition}[\Align{} undoes an affine change of operating point]\label{prop:align}
Let $\tilde\mu_0$ and $d_0>0$ be the median and the median absolute deviation of a channel on the prefix.
Suppose that after the prefix $x_t=a\,z_t+c$ with $a>0$, where the values $z_t$ have median $\tilde\mu_0$ and
median absolute deviation $d_0$. Then the median and median absolute deviation after the prefix are
$\tilde\mu_1=a\tilde\mu_0+c$ and $d_1=a\,d_0$, and
\[x'_t=(x_t-\tilde\mu_1)\,\frac{d_0}{d_1}+\tilde\mu_0=z_t\quad\text{for all }t>n_0 .\]
\end{proposition}
\end{resbox}

\begin{proof}
\emph{Step 1.} The median commutes with increasing affine maps, so $\tilde\mu_1=a\tilde\mu_0+c$. The absolute
deviations from it are $|x_t-\tilde\mu_1|=a\,|z_t-\tilde\mu_0|$, whose median is $a\,d_0$.

\emph{Step 2.}
\begin{align*}
x'_t&=(a z_t+c-a\tilde\mu_0-c)\,\frac{d_0}{a\,d_0}+\tilde\mu_0 \why{substitute Step 1}\\
&=(z_t-\tilde\mu_0)+\tilde\mu_0=z_t. \why{cancel $a$ and $d_0$}
\end{align*}
\end{proof}

\textit{Scope.} The proposition is exact when the data after the prefix have the prefix's median and spread up
to the affine map, which presupposes that anomalies do not move these two statistics. Both have breakdown point
$1/2$, so they stay within the range of the normal values as long as fewer than half of the points are
anomalous; the map is then approximately, not exactly, the inverse. A channel whose median after the prefix is
within $3\sigma_0$ of the prefix median is not re-mapped at all, so a series without such a channel receives
exactly the score of the frozen pipeline. Keeping the lower of the two scores applies the rule of \cref{prop:min} to two candidate
explanations of a point, the data as recorded and the re-mapped data. A change that is not affine, such as a channel that drifts through the whole test, is outside the
proposition.

\subsection{What Was Checked by Machine}\label{app:formal}

The statements of this appendix were formalised in Lean~4 (version 4.37.0-rc2) with Mathlib. The development
builds without \texttt{sorry}, and every theorem depends only on the three standard axioms of Lean's classical
logic. \Cref{tab:formal} says what was checked for each result and under which modelling.

\begin{table}[H]
\centering\small
\caption{What the formalisation covers. Full: the statement as printed. Restricted: the part named in the last
column.}
\label{tab:formal}
\fitwidth{%
\begin{tabular}{l l p{11cm}}
\toprule
\rowcolor{hdrbg}Result & Status & Modelling and scope \\
\midrule
\Cref{prop:posterior} & Full & Finite sample space with non-negative weights; the conditional loss of Step 1 is taken as the definition \\
\Cref{cor:average} & Full & Uniform average over a finite set of models; also the strict version \\
\Cref{prop:units} & Full & $\varepsilon=0$, population standard deviation \\
\Cref{lem:squash} & Full & As printed \\
\Cref{prop:min} & Restricted & The two union bounds, with the probabilities of the events taken as hypotheses \\
\Cref{prop:calib} & Full & Exchangeability as invariance of the joint law under permutations \\
\Cref{prop:rms} & Full & Contrasts, identity, inequality and equality case \\
\Cref{prop:coverage} & Full & Lengths $\ell/k$ not rounded \\
\Cref{prop:trust} & Full & True positives, false positives, recall and precision for every threshold \\
\Cref{thm:join} & Full & Positions as natural numbers; all three parts \\
\Cref{cor:resolutions} & Full & Which resolutions are fully contaminated, for the three test lengths \\
\Cref{cor:clock} & Full & Under the corollary's assumption on the model's output \\
\Cref{prop:split} & Full & No crossing window; coverage of every position \\
\Cref{prop:align} & Full & The exact affine case as printed; the remark on anomalous points is not formalised \\
\bottomrule
\end{tabular}}
\end{table}

% appendix/datasets.tex
\section{Datasets and Protocol}\label{app:datasets}

\Cref{tab:tracks} lists every track with its role. Three kinds of data are kept apart throughout the paper.

\textbf{Selection data.} The TSB-AD tuning lists (48 univariate and 20 multivariate series) and 472 curated
univariate series of the TSB-AD collection that are in neither its tuning nor its evaluation list (``spare''
series). All choices of the frozen configuration were made on these.

\textbf{Evaluation data, run once.} The two TSB-AD evaluation lists, mTSBench and the two TAB tracks, in this
order. Nothing was developed on mTSBench or TAB before their run. The evaluation lists of TSB-AD contain some series more than once, with identical values; we report results on all series, as the leaderboard does, and on the distinct series that are
not in the tuning list (334 and 161).

\textbf{Development data for the join-aware pipeline.} \Split{} and \Align{} were developed after the TAB run,
on data outside the benchmarks: HAI and TEP tracks, and tuning series with injected changes of operating point
(\cref{app:development}). The finalized rules were run once, post-hoc, on all benchmark tracks, and once on
PATH, CARE and MetroPT with the protocol written down beforehand.

\begin{table}[H]
\centering\small
\caption{Tracks. Prefix: the data declared normal that a detector may read or train on. Role: what the track
was used for.}
\label{tab:tracks}
\fitwidth{%
\begin{tabular}{l p{4.7cm} r p{4.3cm} p{4.4cm}}
\toprule
\rowcolor{hdrbg}Track & Source & Series & Prefix & Role \\
\midrule
\grouprow{5}{Selection}{}
TSB-AD-U tuning & TSB-AD \citep{liu2024tsbad} & 48 & start of the series & model selection \\
TSB-AD-U spare & TSB-AD series in no list & 472 & start of the series & model selection \\
TSB-AD-M tuning & TSB-AD & 20 & start of the series & model selection \\
\midrule
\grouprow{5}{Evaluation, frozen configuration, run once}{}
TSB-AD-U & TSB-AD evaluation list & 350 & start of the series & headline \\
TSB-AD-M & TSB-AD evaluation list & 180 & start of the series & headline \\
mTSBench & mTSBench \citep{mtsbench2025}, 19 datasets & 344 & train split & second benchmark \\
TAB-U & TAB \citep{qiu2025tab}: GAIA \citep{cloudwisegaia} & 184 & train split & held out \\
TAB-M & TAB: SKAB \citep{katser2020skab} 34, ASD \citep{li2021interfusion} 12, PUMP 1 & 47 & train split & held out \\
\midrule
\grouprow{5}{Development, made after the TAB run}{}
Shift-U, Shift-M & tuning series with the data after the prefix moved & 30, 17 & as the source & robustness to shifts \\
HAI & HAI testbed \citep{shin2020hai}, 4 versions, 59 to 86 channels, 5-second means & 13 & 20{,}000 points of an attack-free recording & separate prefix, short tests \\
TEP & Tennessee Eastman runs \citep{rieth2017tep}, 52 channels & 60 & 5 fault-free runs, 4{,}800 points & second source \\
\midrule
\grouprow{5}{New data, protocol fixed beforehand, run once}{}
PATH-S & PATH \citep{correia2025path}, 16 channels, 2 Hz & 99 & about 20{,}000 points of nominal sequences of the test's drive cycle & test of \oursJ \\
PATH-M & same sequences & 99 & the same amount from any drive cycle & test of \oursJ \\
CARE & CARE to Compare \citep{gueck2024care}, 3 wind farms, 54 to 238 channels & 45 & 20{,}000 normal-status records of the training year & test of \oursJ \\
MetroPT & MetroPT-3 \citep{davari2021metropt3} and MetroPT2 \citep{veloso2022metropt} & 6 & normal operation before the failure & case study \\
\bottomrule
\end{tabular}}
\end{table}

\textbf{Details that affect how results are read.}
On TAB-U, 43 of the 184 prefixes contain labelled anomalies; \cref{tab:tab-u} also reports the 141 series with
a clean prefix. HAI tests are evaluated whole and cut into 44 stretches of 4{,}096 points and 65 stretches of
1{,}024 points, each placed after the same prefix; the series come from four versions of one testbed and are
not independent, so intervals on HAI are too narrow. Each TEP test is one faulty run of 960 points whose fault
starts at point 161 and lasts to the end. PATH uses the 99 anomalous sequences whose anomaly starts after the
first step; tests have 432 to 4{,}948 points, of which 53\% are anomalous on average. A CARE test consists of
2{,}016 normal-status records followed by the records up to the end of the labelled event.

% appendix/baselines.tex
\section{Baselines}\label{app:baselines}

\textbf{Published results.} On TSB-AD-U and TSB-AD-M we compare with every entry of the public leaderboard,
using the per-series results in the benchmark's repository at a fixed revision: 40 methods of the original
study \citep{liu2024tsbad} and later entries, among them CHARM \citep{dutta2025charm,dutta2026charm}, Syntropic, VERITY,
Time-RCD and its fine-tuned variant Time-RCD-MAFT \citep{timercd2025}, TSPulse zero-shot and fine-tuned
(TSPulse-FT) \citep{ekambaram2025tspulse}, AxonAD \citep{ozer2026axonad}, StreamVAE \citep{ozer2026streamvae},
MMPAD \citep{yeh2026mmpad} and xLSTMAD \citep{faber2025xlstmad}. Syntropic, VERITY and Time-RCD-MAFT have no
publication we could find; we cite them by their leaderboard names. On mTSBench we use the per-series matrix
of its 24 detectors \citep{mtsbench2025}.

\textbf{Methods we ran.} On TAB, PATH, CARE, MetroPT and the development tracks no published results exist. We
ran Time-RCD (univariate and multivariate checkpoints), TSPulse (zero-shot), TimesFM, Chronos, MOMENT (zero-shot),
Syntropic, AxonAD, CNN
\citep{munir2019deepant}, LSTMAD \citep{malhotra2015lstmad}, OmniAnomaly \citep{su2019omnianomaly}, PCA
\citep{shyu2003pca} and SR \citep{ren2019sr} with the TSB-AD implementations and the hyperparameters its
authors selected for the univariate or multivariate track. Methods that train do so on the prefix, the same
data \ours{} reads. We also ran combinations for which a benchmark has no published value: Syntropic-C, TimesFM-C
and MOMENT-C on TSB-AD-M, and TSPulse, AxonAD, TimesFM-C and MOMENT-C on mTSBench. TSB-AD gives no multivariate settings for zero-shot TSPulse;
we use its univariate ones. As a check of our protocol on mTSBench, our runs of a constant score and of PCA with default
settings reproduce the published per-series values on the 333 of 344 series that fit in memory.

\textbf{Per-channel adaptations.} Syntropic, the univariate Time-RCD checkpoint, and TimesFM, Chronos and
MOMENT as TSB-AD wraps them accept one channel. On multivariate tracks we apply them to each channel and
average the scores (Syntropic-C, Time-RCD-C, TimesFM-C, Chronos-C, MOMENT-C). These are
our adaptations, not entries of their authors.

\textbf{Naive references.} Constant (the same score everywhere; its VUS-PR depends only on the labels),
Random, and MovVar, the variance in a centred moving window of 96 points, averaged over channels.

\textbf{Coverage.} CHARM is a hosted service and was not run by us, so it is absent outside TSB-AD. Chronos has
no value on TSB-AD-M and mTSBench: its TSB-AD wrapper makes one forecast per point and per channel, and each of
these tracks has about 240 million point-channel pairs. TimesFM-C returns non-finite scores on one mTSBench
series (swan), so its mean covers 343 of 344 series. PCA and
Time-RCD-M ran out of memory on some CARE and MetroPT series; the tables give the number of series behind each
mean.

% appendix/implementation.tex
\section{Implementation Details}\label{app:impl}

\Cref{tab:impl} lists every setting of the frozen models and of the pipeline; the values are those of the
released configuration. \Cref{tab:training} gives the cost of each training run and its validation on
held-out samples of the prior.

\begin{longtable}{p{5.6cm} p{10.6cm}}
\caption{Settings of \ours. Probabilities are per sample of the prior unless stated.}\label{tab:impl}\\
\toprule
\rowcolor{hdrbg}Setting & Value \\
\midrule
\endfirsthead
\toprule
\rowcolor{hdrbg}Setting & Value \\
\midrule
\endhead
\bottomrule
\endfoot
\grouprow{2}{Prior: generating process}{}
Window lengths & reference 512, query 512 \\
Linear trend & probability 0.4 \\
Seasonal components & 0, 1, 2 or 3 with probabilities 0.15, 0.5, 0.25, 0.1; period log-uniform in $[4,256]$ \\
Waveform & up to 5 harmonics with random coefficients and phases; a narrow pulse once per period with probability 0.2; amplitude modulation with probability 0.2 \\
Noise & Gaussian, level log-uniform in $[0.01,0.4]$; autoregressive of order 1 with probability 0.5; random-walk component with probability 0.15 \\
Intermittent activity & fourth model of \ours{} only: probability 0.15, the process alternates between an active and a quiet state with dwell times of 10 to 150 points \\
\midrule
\grouprow{2}{Prior: reference and query}{}
Placement & query adjacent to the reference with probability 0.5, otherwise after a gap of up to 5{,}000 points \\
Units & one affine map for both windows: gain log-uniform in $[0.01,100]$ with a random sign, random offset \\
\midrule
\grouprow{2}{Prior: interventions}{}
Number per query & 0, 1 or 2 with probabilities 0.35, 0.45, 0.2 \\
Segment length & log-uniform between 4 points and half the window (256) \\
Kinds & spike (1 to 3 points, 3 to 10 standard deviations), level shift (1 to 4 standard deviations), drift, noise burst (3 to 8 times the noise level), flat stretch; on seasonal processes also a change of amplitude, frequency, waveform or phase of one component \\
Query from another process & probability 0.07; same mean, similar spread; labelled anomalous everywhere \\
\midrule
\grouprow{2}{Prior: annotation model}{}
Label margin & every intervention; log-uniform, 1 to 128 points on both sides \\
Frequent outliers & probability 0.15; rate log-uniform in $[0.5\%,10\%]$; labelled in the query; present, unlabelled, in the reference with probability 0.8 \\
\midrule
\grouprow{2}{Model}{}
Input & $\asinh$ of values normalised by the reference mean and standard deviation ($\varepsilon=10^{-5}$) \\
Tokens & patches of 8 points; values and first differences, linear map $\R^{16}\to\R^{192}$; learned position and segment embeddings \\
Encoder & 6 transformer layers \citep{vaswani2017attention} with pre-norm, width 192, 6 heads, feed-forward width 768, GELU, no dropout \\
Head & linear, 8 logits per query token \\
Parameters & 2{,}687{,}048 \\
\midrule
\grouprow{2}{Training}{}
Optimiser & AdamW \citep{loshchilov2019adamw}, learning rate $10^{-3}$, 500 warm-up steps, cosine decay, weight decay 0.01, gradient clipping at 1 \\
Budget & 64{,}000 steps of batch 256 (16.4M samples, generated on the fly), mixed precision \\
Seeds & 0, 1, 2 for the three models of the main prior; 0 for the model with intermittent activity \\
Distillation (\oursD) & same budget; target: half the mean probability of the four models, half the labels \citep{hinton2015distilling}; student seeds 3 and 4 \\
Hardware & one RTX 4090; 0.33 to 0.37 GPU-hours and 1.5 GB per run \\
\midrule
\grouprow{2}{Inference pipeline (frozen)}{}
Channels left out & fewer than 3 distinct values \\
Resolutions & 1, 2, 4, 8, 16, 32, each only if the downsampled series holds one window \\
Pooling & block means at every resolution; for $k>1$ also block extremes (the point farthest from the local mean), scores of the two averaged \\
Query windows & length 512, stride 256; overlapping outputs averaged \\
References & 16 windows drawn uniformly from the prefix, combined by the minimum; if the prefix is shorter than two windows, drawn from the whole series and combined by the 25th percentile \\
Calibration & subtract the channel's 95th-percentile score on the prefix, scored against prefix windows a quarter of the prefix away; clip at 0 \\
Channels and resolutions & root mean square over channels; mean over resolutions \\
Trusted prefix & prefix scores set to the series minimum, if the prefix holds two windows \\
Model average (\ours) & mean of the final scores of the four models \\
\midrule
\grouprow{2}{Join-aware pipeline (\oursJ)}{}
\Split & prefix and later data tiled separately; a resolution at which the data after the prefix are shorter than one window is left out \\
\Align & gate: median after the prefix more than 3 prefix standard deviations from the prefix median; map by medians and median absolute deviations; keep the lower score \\
\midrule
\grouprow{2}{Evaluation}{}
Bootstrap & 2{,}000 resamples over series, seed 0, 95\% percentile interval \\
Wins and losses & per-series difference beyond 0.01 \\
\end{longtable}

% Generated by `python -m tsad.paper.tables` from results/analysis/*.json; do not edit.
\begin{table}[H]
\centering\small
\setlength{\tabcolsep}{4pt}
\caption{Training runs: cost on one RTX 4090 and point-level average precision (AP) on 4,096 held-out samples of each run's own prior, with the true reference and with an unrelated reference of the same mean and spread. The run with label margins only stopped on a time budget, hence its step count. AP values of different priors are not comparable.}
\label{tab:training}
\fitwidth{%
\begin{tabular}{l r r r r r r r}
\toprule
\rowcolor{hdrbg}Run & Parameters & Steps & Samples & GPU-hours\,\lob & GPU GB\,\lob & AP, true ref.\,\hib & AP, unrelated ref. \\
\midrule
Main prior, seed 0 (\oursone) & 2,687,048 & 64,000 & 16.4M & 0.37 & 1.5 & 0.898 & 0.242 \\
Main prior, seed 1 & 2,687,048 & 64,000 & 16.4M & 0.34 & 1.5 & 0.911 & 0.280 \\
Main prior, seed 2 & 2,687,048 & 64,000 & 16.4M & 0.33 & 1.5 & 0.908 & 0.253 \\
Prior with intermittent activity & 2,687,048 & 64,000 & 16.4M & 0.33 & 1.5 & 0.900 & 0.265 \\
Distilled (\oursD) & 2,687,048 & 64,000 & 16.4M & 0.65 & 1.7 & 0.897 & 0.273 \\
Distilled, second student seed & 2,687,048 & 64,000 & 16.4M & 0.65 & 1.7 & 0.890 & 0.257 \\
No annotation model & 2,687,048 & 64,000 & 16.4M & 0.33 & 1.5 & 0.969 & 0.191 \\
Label margins, no frequent outliers & 2,687,048 & 64,417 & 16.5M & 0.33 & 1.5 & 0.907 & 0.235 \\
14M-parameter model & 14,231,432 & 64,000 & 16.4M & 1.36 & 3.9 & 0.911 & 0.261 \\
\bottomrule
\end{tabular}}
\end{table}

\textbf{The comparison of \cref{fig:method}.} The figure and \cref{tab:training} use the same check: a query
is scored once with its own reference and once with the reference of another sample, mapped to the same mean
and standard deviation, so that only the content of the reference differs. For the figure we drew 48 queries
with exactly one intervention and 48 without any from the prior of \oursone{}, leaving out samples with frequent outliers or with a query from another process, and show one of each kind, chosen for legibility. Over the 48 normal queries the
mean probability is 0.028 with the own reference and 0.926 with the unrelated one; over the 48 queries with an
intervention, the point-level average precision is 0.844 and 0.245.

% appendix/metrics.tex
\section{Metrics and Statistics}\label{app:metrics}

\textbf{VUS-PR.} For a buffer length $\ell$, each labelled range is extended by a ramp of $\ell/2$ points on
both sides, and the area under the resulting precision-recall curve is computed; VUS-PR is the mean of this
area over buffer lengths from 0 to a maximum \citep{paparrizos2022vus}. We use the reference implementation of
TSB-AD, with the maximum estimated from the dominant period of each series as in that benchmark, and fixed at
100 on mTSBench as in its protocol. A constant score obtains the mean buffered anomaly fraction, which is why
Constant differs between tracks.

\textbf{Other metrics.} AUC-PR, VUS-ROC, AUC-ROC, and the maximum over thresholds of the point-wise F1 and of
an event-based F1 are reported in \cref{tab:metrics}. F1 after point adjustment is known to inflate scores
\citep{kim2022rigorous} and was used for no decision.

\textbf{Statistics.} Means are over series. Intervals are 95\% percentile bootstrap intervals over series
(2{,}000 resamples, fixed seed). Two methods are compared on the series both cover, by the mean of the paired
differences with its bootstrap interval and by a two-sided Wilcoxon signed-rank test
\citep{wilcoxon1945}. Tables mark a difference in \sig{blue} or \signeg{red} when its interval excludes zero;
the two criteria can disagree, and where they do the text quotes both. A win or loss is a per-series difference
beyond 0.01. No correction for multiple comparisons is applied; the comparisons on which claims rest are the
ones against the best other entry of each track, named in the text.

% appendix/results.tex
\section{Complete Results}\label{app:results}

This section holds the numbers behind \cref{tab:main} and \cref{fig:teaser,fig:fresh}. All tables are generated
from the stored per-series results.

\subsection{TSB-AD}
% Generated by `python -m tsad.paper.tables` from results/analysis/*.json; do not edit.
\begin{table}[H]
\centering\small
\setlength{\tabcolsep}{4pt}
\caption{TSB-AD-U evaluation split: the twelve best published methods in increasing order of the mean, then our entries. Mean VUS-PR over the 350 series, with the 95\% bootstrap interval for the entries we ran; Distinct: mean over the 334 series that repeat neither a tuning series nor an earlier evaluation series; Rank: average rank over series among all listed methods of the benchmark\,\lob. $^\ddagger$: developed after the evaluation run; $^\S$: post-hoc (\cref{sec:rq4}). \shadedword{Shaded} rows: ours. \hib\,/\,\lob: higher\,/\,lower is better.}
\label{tab:tsbad-u}
\fitwidth{%
\begin{tabular}{l r I r r}
\toprule
\rowcolor{hdrbg}Method & \multicolumn{2}{c}{VUS-PR\,\hib} & Distinct\,\hib & Rank\,\lob \\
\midrule
KShapeAD & 0.401 &  & 0.402 & 21.15 \\
Sub-PCA & 0.423 &  & 0.400 & 20.19 \\
AxonAD & 0.434 &  & 0.412 & 17.86 \\
MMPAD & 0.440 &  & 0.429 & 18.51 \\
StreamVAE & 0.451 &  & 0.427 & 17.50 \\
TSPulse & 0.480 &  & 0.460 & 16.53 \\
Time-RCD & 0.522 &  & 0.505 & 14.03 \\
TSPulse-FT & 0.552 &  & 0.534 & 12.61 \\
Time-RCD-MAFT & 0.586 &  & 0.567 & 11.31 \\
VERITY & 0.606 &  & 0.589 & 10.23 \\
Syntropic & 0.669 &  & 0.655 & 8.70 \\
CHARM & 0.678 &  & 0.665 & 8.86 \\
\rowcolor{oursbg}ICAD-1 & 0.694 & \ci{0.662}{0.728} & 0.681 & 8.35 \\
\rowcolor{oursbg}ICAD & 0.718 & \ci{0.688}{0.750} & 0.708 & 7.73 \\
\rowcolor{oursbg}ICAD-D$^\ddagger$ & 0.715 & \ci{0.685}{0.747} & 0.705 & 8.12 \\
\rowcolor{oursbg}ICAD-J$^\S$ & 0.722 & \ci{0.692}{0.753} & 0.712 & 7.62 \\
\bottomrule
\end{tabular}}
\end{table}

% Generated by `python -m tsad.paper.tables` from results/analysis/*.json; do not edit.
\begin{table}[H]
\centering\small
\setlength{\tabcolsep}{4pt}
\caption{TSB-AD-M evaluation split: the twelve best published methods in increasing order of the mean, then our entries. Mean VUS-PR over the 180 series, with the 95\% bootstrap interval for the entries we ran; Distinct: mean over the 161 series that repeat neither a tuning series nor an earlier evaluation series; Rank: average rank over series among all listed methods of the benchmark\,\lob. $^\ddagger$: developed after the evaluation run; $^\S$: post-hoc (\cref{sec:rq4}). \shadedword{Shaded} rows: ours. \hib\,/\,\lob: higher\,/\,lower is better.}
\label{tab:tsbad-m}
\fitwidth{%
\begin{tabular}{l r I r r}
\toprule
\rowcolor{hdrbg}Method & \multicolumn{2}{c}{VUS-PR\,\hib} & Distinct\,\hib & Rank\,\lob \\
\midrule
LSTMAD & 0.307 &  & 0.238 & 13.21 \\
PCA & 0.310 &  & 0.238 & 14.32 \\
OmniAnomaly & 0.312 &  & 0.241 & 14.91 \\
CNN & 0.313 &  & 0.260 & 12.06 \\
Time-RCD & 0.317 &  & 0.254 & 12.82 \\
MMPAD & 0.354 &  & 0.298 & 15.06 \\
TSPulse & 0.361 &  & 0.292 & 14.85 \\
TSPulse-FT & 0.387 &  & 0.321 & 13.82 \\
xLSTMAD & 0.392 &  & 0.330 & 10.60 \\
StreamVAE & 0.435 &  & 0.384 & 9.91 \\
AxonAD & 0.495 &  & 0.439 & 6.53 \\
CHARM & 0.539 &  & 0.499 & 7.45 \\
\rowcolor{oursbg}ICAD-1 & 0.582 & \ci{0.531}{0.633} & 0.536 & 4.82 \\
\rowcolor{oursbg}ICAD & 0.598 & \ci{0.546}{0.650} & 0.554 & 4.69 \\
\rowcolor{oursbg}ICAD-D$^\ddagger$ & 0.602 & \ci{0.550}{0.653} & 0.560 & 4.60 \\
\rowcolor{oursbg}ICAD + few-level filter$^\ddagger$ & 0.620 & \ci{0.571}{0.668} & 0.578 & 4.42 \\
\rowcolor{oursbg}ICAD-J$^\S$ & 0.602 & \ci{0.551}{0.653} & 0.558 & 4.72 \\
\bottomrule
\end{tabular}}
\end{table}

% Generated by `python -m tsad.paper.tables` from results/analysis/*.json; do not edit.
\begin{table}[H]
\centering\small
\setlength{\tabcolsep}{4pt}
\caption{Other metrics of the frozen entries on the TSB-AD evaluation splits. F1 is the maximum over thresholds, chosen with hindsight. All columns\,\hib. \hib: higher is better.}
\label{tab:metrics}
\fitwidth{%
\begin{tabular}{l r r r r r}
\toprule
\rowcolor{hdrbg}Entry & VUS-PR & AUC-PR & VUS-ROC & AUC-ROC & Best F1 \\
\midrule
\grouprow{6}{TSB-AD-U evaluation split}{}
\rowcolor{oursbg}ICAD-1 & 0.694 & 0.669 & 0.951 & 0.946 & 0.694 \\
\rowcolor{oursbg}ICAD & 0.718 & 0.696 & 0.955 & 0.950 & 0.717 \\
\midrule
\grouprow{6}{TSB-AD-M evaluation split}{}
\rowcolor{oursbg}ICAD-1 & 0.582 & 0.577 & 0.942 & 0.935 & 0.607 \\
\rowcolor{oursbg}ICAD & 0.598 & 0.594 & 0.945 & 0.940 & 0.626 \\
\bottomrule
\end{tabular}}
\end{table}

% Generated by `python -m tsad.paper.tables` from results/analysis/*.json; do not edit.
\begin{table}[H]
\centering\small
\setlength{\tabcolsep}{4pt}
\caption{Paired differences in VUS-PR between our frozen entries and the five strongest published entries on the TSB-AD evaluation splits (ours minus theirs, per series). $p$: Wilcoxon signed-rank test; W/L: series won and lost by more than 0.01; Distinct: the same on the distinct series. \sig{Blue bold} (\signeg{red bold}): 95\% bootstrap interval above (below) zero.}
\label{tab:paired}
\fitwidth{%
\begin{tabular}{l r I r r r I r}
\toprule
\rowcolor{hdrbg} & \multicolumn{4}{c}{All series} & \multicolumn{3}{c}{Distinct series} \\
\rowcolor{hdrbg}Against & \multicolumn{2}{c}{Difference} & $p$ & W/L & \multicolumn{2}{c}{Difference} & $p$ \\
\midrule
\grouprow{6}{ICAD-1 on TSB-AD-U}{}
CHARM & $+$0.016 & \ci{$-$0.012}{$+$0.045} & 0.38 & 152\,/\,143 & $+$0.016 & \ci{$-$0.011}{$+$0.044} & 0.41 \\
Syntropic & $+$0.025 & \ci{$-$0.005}{$+$0.053} & 0.062 & 169\,/\,135 & $+$0.026 & \ci{$-$0.003}{$+$0.055} & 0.058 \\
VERITY & \sig{$+$0.088} & \ci{$+$0.056}{$+$0.121} & $<$0.0001 & 194\,/\,108 & \sig{$+$0.093} & \ci{$+$0.061}{$+$0.125} & $<$0.0001 \\
Time-RCD-MAFT & \sig{$+$0.108} & \ci{$+$0.075}{$+$0.142} & $<$0.0001 & 199\,/\,102 & \sig{$+$0.114} & \ci{$+$0.081}{$+$0.150} & $<$0.0001 \\
TSPulse-FT & \sig{$+$0.142} & \ci{$+$0.110}{$+$0.173} & $<$0.0001 & 226\,/\,77 & \sig{$+$0.147} & \ci{$+$0.114}{$+$0.179} & $<$0.0001 \\
\midrule
\grouprow{6}{ICAD on TSB-AD-U}{}
CHARM & \sig{$+$0.041} & \ci{$+$0.014}{$+$0.069} & 0.021 & 160\,/\,135 & \sig{$+$0.043} & \ci{$+$0.016}{$+$0.070} & 0.020 \\
Syntropic & \sig{$+$0.049} & \ci{$+$0.021}{$+$0.075} & 0.0006 & 174\,/\,119 & \sig{$+$0.053} & \ci{$+$0.026}{$+$0.080} & 0.0003 \\
VERITY & \sig{$+$0.112} & \ci{$+$0.081}{$+$0.144} & $<$0.0001 & 199\,/\,103 & \sig{$+$0.119} & \ci{$+$0.087}{$+$0.151} & $<$0.0001 \\
Time-RCD-MAFT & \sig{$+$0.133} & \ci{$+$0.101}{$+$0.166} & $<$0.0001 & 207\,/\,95 & \sig{$+$0.140} & \ci{$+$0.109}{$+$0.176} & $<$0.0001 \\
TSPulse-FT & \sig{$+$0.167} & \ci{$+$0.133}{$+$0.199} & $<$0.0001 & 232\,/\,69 & \sig{$+$0.173} & \ci{$+$0.141}{$+$0.207} & $<$0.0001 \\
\midrule
\grouprow{6}{ICAD-1 on TSB-AD-M}{}
CHARM & $+$0.043 & \ci{$-$0.003}{$+$0.090} & 0.093 & 90\,/\,78 & $+$0.038 & \ci{$-$0.012}{$+$0.090} & 0.18 \\
AxonAD & \sig{$+$0.087} & \ci{$+$0.040}{$+$0.138} & 0.0007 & 99\,/\,60 & \sig{$+$0.097} & \ci{$+$0.044}{$+$0.152} & 0.0005 \\
StreamVAE & \sig{$+$0.147} & \ci{$+$0.103}{$+$0.194} & $<$0.0001 & 115\,/\,38 & \sig{$+$0.153} & \ci{$+$0.103}{$+$0.200} & $<$0.0001 \\
xLSTMAD & \sig{$+$0.190} & \ci{$+$0.153}{$+$0.230} & $<$0.0001 & 146\,/\,24 & \sig{$+$0.206} & \ci{$+$0.166}{$+$0.247} & $<$0.0001 \\
TSPulse-FT & \sig{$+$0.196} & \ci{$+$0.154}{$+$0.241} & $<$0.0001 & 142\,/\,27 & \sig{$+$0.215} & \ci{$+$0.169}{$+$0.264} & $<$0.0001 \\
\midrule
\grouprow{6}{ICAD on TSB-AD-M}{}
CHARM & \sig{$+$0.058} & \ci{$+$0.012}{$+$0.105} & 0.033 & 90\,/\,79 & \sig{$+$0.055} & \ci{$+$0.004}{$+$0.109} & 0.065 \\
AxonAD & \sig{$+$0.102} & \ci{$+$0.053}{$+$0.156} & $<$0.0001 & 104\,/\,58 & \sig{$+$0.115} & \ci{$+$0.062}{$+$0.172} & $<$0.0001 \\
StreamVAE & \sig{$+$0.162} & \ci{$+$0.116}{$+$0.212} & $<$0.0001 & 116\,/\,37 & \sig{$+$0.170} & \ci{$+$0.120}{$+$0.219} & $<$0.0001 \\
xLSTMAD & \sig{$+$0.206} & \ci{$+$0.167}{$+$0.247} & $<$0.0001 & 152\,/\,24 & \sig{$+$0.223} & \ci{$+$0.182}{$+$0.265} & $<$0.0001 \\
TSPulse-FT & \sig{$+$0.211} & \ci{$+$0.169}{$+$0.259} & $<$0.0001 & 142\,/\,28 & \sig{$+$0.233} & \ci{$+$0.186}{$+$0.282} & $<$0.0001 \\
\bottomrule
\end{tabular}}
\end{table}

% Generated by `python -m tsad.paper.tables` from results/analysis/*.json; do not edit.
\begin{table}[H]
\centering\small
\setlength{\tabcolsep}{4pt}
\caption{TSB-AD-U evaluation split by dataset: mean VUS-PR\,\hib{} of \ours{} and of CHARM, the best published entry, sorted by the difference. $n$: series.}
\label{tab:datasets-u}
\fitwidth{%
\begin{tabular}{l r r r r}
\toprule
\rowcolor{hdrbg}Dataset & $n$ & CHARM & \ours & Difference \\
\midrule
MGAB & 8 & 0.222 & 0.013 & $-$0.209 \\
Daphnet & 1 & 0.561 & 0.362 & $-$0.198 \\
SWaT & 1 & 0.444 & 0.260 & $-$0.184 \\
NAB & 23 & 0.727 & 0.607 & $-$0.119 \\
SED & 2 & 0.989 & 0.883 & $-$0.107 \\
CATSv2 & 1 & 0.317 & 0.274 & $-$0.043 \\
SVDB & 18 & 0.692 & 0.656 & $-$0.036 \\
WSD & 20 & 0.668 & 0.645 & $-$0.023 \\
LTDB & 8 & 0.623 & 0.603 & $-$0.021 \\
Exathlon & 30 & 0.963 & 0.944 & $-$0.019 \\
Stock & 8 & 0.705 & 0.696 & $-$0.008 \\
TAO & 2 & 0.886 & 0.903 & $+$0.017 \\
SMD & 33 & 0.838 & 0.871 & $+$0.033 \\
SMAP & 17 & 0.866 & 0.899 & $+$0.033 \\
MSL & 7 & 0.580 & 0.614 & $+$0.034 \\
MITDB & 7 & 0.482 & 0.532 & $+$0.049 \\
UCR & 70 & 0.491 & 0.551 & $+$0.060 \\
OPPORTUNITY & 27 & 0.747 & 0.861 & $+$0.115 \\
TODS & 13 & 0.728 & 0.878 & $+$0.150 \\
YAHOO & 30 & 0.736 & 0.892 & $+$0.156 \\
NEK & 8 & 0.659 & 0.826 & $+$0.167 \\
IOPS & 15 & 0.457 & 0.679 & $+$0.223 \\
Power & 1 & 0.275 & 0.688 & $+$0.413 \\
\bottomrule
\end{tabular}}
\end{table}

% Generated by `python -m tsad.paper.tables` from results/analysis/*.json; do not edit.
\begin{table}[H]
\centering\small
\setlength{\tabcolsep}{4pt}
\caption{TSB-AD-M evaluation split by dataset: mean VUS-PR\,\hib{} of \ours{} and of CHARM, the best published entry, sorted by the difference. $n$: series.}
\label{tab:datasets-m}
\fitwidth{%
\begin{tabular}{l r r r r}
\toprule
\rowcolor{hdrbg}Dataset & $n$ & CHARM & \ours & Difference \\
\midrule
GHL & 23 & 0.304 & 0.073 & $-$0.232 \\
SVDB & 28 & 0.613 & 0.541 & $-$0.072 \\
MITDB & 11 & 0.457 & 0.386 & $-$0.071 \\
Daphnet & 1 & 0.388 & 0.340 & $-$0.048 \\
SMAP & 25 & 0.722 & 0.731 & $+$0.009 \\
Genesis & 1 & 0.930 & 0.963 & $+$0.033 \\
CreditCard & 1 & 0.056 & 0.108 & $+$0.052 \\
Exathlon & 25 & 0.931 & 0.994 & $+$0.063 \\
LTDB & 4 & 0.440 & 0.516 & $+$0.076 \\
SWaT & 2 & 0.454 & 0.569 & $+$0.115 \\
PSM & 1 & 0.226 & 0.347 & $+$0.120 \\
SMD & 20 & 0.285 & 0.490 & $+$0.205 \\
TAO & 11 & 0.710 & 0.930 & $+$0.220 \\
MSL & 14 & 0.537 & 0.761 & $+$0.223 \\
GECCO & 1 & 0.068 & 0.462 & $+$0.394 \\
OPPORTUNITY & 7 & 0.086 & 0.568 & $+$0.482 \\
CATSv2 & 5 & 0.119 & 0.663 & $+$0.544 \\
\bottomrule
\end{tabular}}
\end{table}

\textbf{Datasets with a large gap.} \Cref{tab:datasets-u,tab:datasets-m} give every dataset. Two large gaps
have a known cause. On GHL (TSB-AD-M, 23 series) \ours{} scores 0.073 against 0.304 for CHARM: set-point
channels with a handful of levels raise alarms that drown the measured channels. Also leaving out channels with
fewer than 32 distinct values raises TSB-AD-M to 0.620 (\cref{tab:tsbad-m}), but GHL remains low. On MGAB
(TSB-AD-U, 8 series) \ours{} scores 0.013 against 0.222: the series is chaotic, so no reference window explains
or contradicts a query. On NAB, Daphnet and SWaT it is 0.12 to 0.20 below CHARM.

\subsection{mTSBench}
\Cref{tab:mtsbench} also gives the mean over datasets and an oracle that picks the best of the 24 published
detectors for every series with hindsight; the frozen \ours{} is within 0.016 of that oracle.
% Generated by `python -m tsad.paper.tables` from results/analysis/*.json; do not edit.
\begin{table}[H]
\centering\small
\setlength{\tabcolsep}{4pt}
\caption{mTSBench (344 multivariate series, 19 datasets): the eight best of its 24 published detectors, seven baselines the benchmark lacks, and our entries. Datasets: mean of per-dataset means; $n$: series covered. $^\dagger$: run by us (Time-RCD-C, Time-RCD-M, TSPulse, TimesFM-C and MOMENT-C on the test split; Syntropic-C and AxonAD with the train split as prefix). $^\star$: the best of the 24 published detectors chosen per series with hindsight. $^\ddagger$: developed after the TSB-AD evaluation run; $^\S$: post-hoc. \shadedword{Shaded} rows: ours. \hib: higher is better.}
\label{tab:mtsbench}
\fitwidth{%
\begin{tabular}{l r I r r}
\toprule
\rowcolor{hdrbg}Method & \multicolumn{2}{c}{VUS-PR\,\hib} & Datasets\,\hib & $n$ \\
\midrule
KMeansAD & 0.264 &  & 0.299 & 344 \\
LSTMAD & 0.267 &  & 0.315 & 344 \\
ALLM4TS & 0.278 &  & 0.262 & 344 \\
IForest & 0.283 &  & 0.300 & 344 \\
CNN & 0.291 &  & 0.321 & 344 \\
OFA & 0.322 &  & 0.313 & 344 \\
OmniAnomaly & 0.347 &  & 0.328 & 344 \\
PCA & 0.348 &  & 0.329 & 344 \\
Time-RCD-C$^\dagger$ & 0.333 &  & 0.328 & 344 \\
Time-RCD-M$^\dagger$ & 0.320 &  & 0.357 & 267 \\
Syntropic-C$^\dagger$ & 0.360 &  & 0.339 & 344 \\
TSPulse$^\dagger$ & 0.343 &  & 0.333 & 344 \\
AxonAD$^\dagger$ & 0.423 &  & 0.441 & 344 \\
TimesFM-C$^\dagger$ & 0.194 &  & 0.203 & 343 \\
MOMENT-C$^\dagger$ & 0.319 &  & 0.338 & 344 \\
Best published per series$^\star$ & 0.524 &  & 0.549 & 344 \\
\rowcolor{oursbg}ICAD-1 & 0.490 & \ci{0.459}{0.522} & 0.475 & 344 \\
\rowcolor{oursbg}ICAD & 0.508 & \ci{0.478}{0.541} & 0.495 & 344 \\
\rowcolor{oursbg}ICAD-D$^\ddagger$ & 0.502 & \ci{0.472}{0.535} & 0.499 & 344 \\
\rowcolor{oursbg}ICAD-J$^\S$ & 0.522 & \ci{0.489}{0.555} & 0.509 & 344 \\
\bottomrule
\end{tabular}}
\end{table}

% Generated by `python -m tsad.paper.tables` from results/analysis/*.json; do not edit.
\begin{table}[H]
\centering\small
\setlength{\tabcolsep}{4pt}
\caption{mTSBench by dataset: mean VUS-PR\,\hib{} of \ours{} next to the best published detector on that dataset, and the rank of \ours{} among the 25\,\lob. $n$: series. \hib\,/\,\lob: higher\,/\,lower is better.}
\label{tab:mtsbench-datasets}
\fitwidth{%
\begin{tabular}{l r r l r r}
\toprule
\rowcolor{hdrbg}Dataset & $n$ & Best published & (which) & \ours & Rank\,\lob \\
\midrule
cicids & 5 & 0.388 & OCSVM & 0.433 & 1 \\
creditcard & 1 & 0.132 & USAD & 0.199 & 1 \\
Exathlon & 30 & 0.512 & PCA & 0.650 & 1 \\
GECCO & 1 & 0.446 & LSTMAD & 0.481 & 1 \\
Genesis & 1 & 0.737 & KMeansAD & 0.923 & 1 \\
GutenTAG & 30 & 0.470 & OmniAnomaly & 0.676 & 1 \\
MITDB & 47 & 0.288 & CNN & 0.438 & 1 \\
MSL & 26 & 0.431 & IForest & 0.643 & 1 \\
SMAP & 48 & 0.387 & IForest & 0.659 & 1 \\
SMD & 18 & 0.486 & KMeansAD & 0.534 & 1 \\
SVDB & 78 & 0.445 & OFA & 0.471 & 1 \\
OPPORTUNITY & 13 & 0.578 & MCD & 0.315 & 2 \\
PSM & 1 & 0.776 & CNN & 0.716 & 2 \\
GHL & 14 & 0.277 & OCSVM & 0.165 & 3 \\
swan & 1 & 0.897 & OFA & 0.889 & 3 \\
room-occupancy & 2 & 0.815 & OCSVM & 0.668 & 8 \\
metro & 1 & 0.086 & TranAD & 0.053 & 9 \\
CalIt2 & 1 & 0.595 & USAD & 0.242 & 17 \\
Daphnet & 26 & 0.378 & KMeansAD & 0.242 & 20 \\
\bottomrule
\end{tabular}}
\end{table}

On Daphnet and CalIt2, \ours{} ranks 20th and 17th of the 25 entries (\cref{tab:mtsbench-datasets}).

\subsection{TAB}
% Generated by `python -m tsad.paper.tables` from results/analysis/*.json; do not edit.
\begin{table}[H]
\centering\small
\setlength{\tabcolsep}{4pt}
\caption{TAB-U (184 GAIA series, held out): mean VUS-PR with its 95\% bootstrap interval. Clean prefix: mean over the 141 series whose prefix holds no labelled anomaly. Baselines are our runs with the hyperparameters published for TSB-AD-U. \shadedword{Shaded} rows: ours. \hib: higher is better.}
\label{tab:tab-u}
\fitwidth{%
\begin{tabular}{l r I r}
\toprule
\rowcolor{hdrbg}Method & \multicolumn{2}{c}{VUS-PR\,\hib} & Clean prefix\,\hib \\
\midrule
Constant & 0.047 & \ci{0.039}{0.056} & 0.041 \\
Chronos & 0.215 & \ci{0.183}{0.250} & 0.168 \\
Sub-PCA & 0.258 & \ci{0.225}{0.293} & 0.244 \\
AxonAD & 0.282 & \ci{0.244}{0.319} & 0.282 \\
OmniAnomaly & 0.301 & \ci{0.256}{0.348} & 0.274 \\
LSTMAD & 0.378 & \ci{0.330}{0.425} & 0.351 \\
CNN & 0.395 & \ci{0.347}{0.441} & 0.366 \\
TSPulse & 0.425 & \ci{0.386}{0.465} & 0.391 \\
SR & 0.435 & \ci{0.393}{0.480} & 0.394 \\
Time-RCD & 0.472 & \ci{0.427}{0.517} & 0.477 \\
MovVar & 0.475 & \ci{0.428}{0.520} & 0.449 \\
TimesFM & 0.492 & \ci{0.442}{0.541} & 0.461 \\
MOMENT & 0.525 & \ci{0.473}{0.572} & 0.491 \\
Syntropic & 0.571 & \ci{0.527}{0.610} & 0.563 \\
\rowcolor{oursbg}ICAD-1 & 0.707 & \ci{0.664}{0.748} & 0.723 \\
\rowcolor{oursbg}ICAD & 0.718 & \ci{0.679}{0.757} & 0.730 \\
\rowcolor{oursbg}ICAD-D & 0.699 & \ci{0.658}{0.739} & 0.716 \\
\bottomrule
\end{tabular}}
\end{table}

% Generated by `python -m tsad.paper.tables` from results/analysis/*.json; do not edit.
\begin{table}[H]
\centering\small
\setlength{\tabcolsep}{4pt}
\caption{TAB-M (47 series, held out): mean VUS-PR with its 95\% bootstrap interval, and the mean per dataset (SKAB: 34, ASD: 12, PUMP: 1 series). Baselines are our runs with the hyperparameters published for TSB-AD-M; a name ending in -C is a univariate method applied per channel; PCA does not cover PUMP. \shadedword{Shaded} rows: ours. \hib: higher is better.}
\label{tab:tab-m}
\fitwidth{%
\begin{tabular}{l r I r r r}
\toprule
\rowcolor{hdrbg}Method & \multicolumn{2}{c}{VUS-PR\,\hib} & SKAB & ASD & PUMP \\
\midrule
Constant & 0.277 & \ci{0.239}{0.316} & 0.359 & 0.062 & 0.103 \\
Chronos-C & 0.304 & \ci{0.271}{0.335} & 0.361 & 0.154 & 0.136 \\
TimesFM-C & 0.309 & \ci{0.279}{0.340} & 0.361 & 0.178 & 0.135 \\
TSPulse & 0.339 & \ci{0.293}{0.391} & 0.368 & 0.275 & 0.116 \\
MovVar & 0.346 & \ci{0.291}{0.405} & 0.409 & 0.186 & 0.128 \\
MOMENT-C & 0.355 & \ci{0.307}{0.408} & 0.401 & 0.245 & 0.118 \\
Syntropic-C & 0.362 & \ci{0.312}{0.418} & 0.403 & 0.246 & 0.347 \\
Time-RCD-C & 0.381 & \ci{0.321}{0.451} & 0.433 & 0.253 & 0.139 \\
OmniAnomaly & 0.417 & \ci{0.344}{0.500} & 0.518 & 0.145 & 0.267 \\
LSTMAD & 0.433 & \ci{0.361}{0.512} & 0.508 & 0.236 & 0.236 \\
CNN & 0.443 & \ci{0.379}{0.511} & 0.502 & 0.257 & 0.648 \\
PCA & 0.512 & \ci{0.424}{0.603} & 0.632 & 0.170 & -- \\
AxonAD & 0.526 & \ci{0.443}{0.613} & 0.627 & 0.236 & 0.586 \\
\midrule
\grouprow{5}{Ours, frozen before the run}{}
\rowcolor{oursbg}ICAD-1 & 0.377 & \ci{0.312}{0.443} & 0.338 & 0.448 & 0.828 \\
\rowcolor{oursbg}ICAD & 0.361 & \ci{0.302}{0.422} & 0.323 & 0.429 & 0.820 \\
\midrule
\grouprow{5}{Ours, developed after the run (post-hoc)}{}
\rowcolor{oursbg}ICAD + Align only & 0.367 & \ci{0.306}{0.432} & 0.332 & 0.429 & 0.839 \\
\rowcolor{oursbg}ICAD-J (one model) & 0.455 & \ci{0.388}{0.530} & 0.429 & 0.497 & 0.834 \\
\rowcolor{oursbg}ICAD-J & 0.506 & \ci{0.434}{0.584} & 0.500 & 0.494 & 0.825 \\
\bottomrule
\end{tabular}}
\end{table}

% Generated by `python -m tsad.paper.tables` from results/analysis/*.json; do not edit.
\begin{table}[H]
\centering\small
\setlength{\tabcolsep}{4pt}
\caption{Paired differences in VUS-PR on the TAB tracks (ours minus the baseline, per series). $n$: series both cover; $p$: Wilcoxon signed-rank test; W/L: series won and lost by more than 0.01. \sig{Blue bold} (\signeg{red bold}): 95\% bootstrap interval above (below) zero.}
\label{tab:tab-paired}
\fitwidth{%
\begin{tabular}{l r r I r r}
\toprule
\rowcolor{hdrbg}Against & $n$ & \multicolumn{2}{c}{Difference} & $p$ & W/L \\
\midrule
\grouprow{5}{ICAD on TAB-M}{}
AxonAD & 47 & \signeg{$-$0.165} & \ci{$-$0.255}{$-$0.080} & 0.0003 & 10\,/\,37 \\
PCA & 46 & \signeg{$-$0.161} & \ci{$-$0.256}{$-$0.071} & 0.0012 & 10\,/\,34 \\
CNN & 47 & \signeg{$-$0.082} & \ci{$-$0.144}{$-$0.018} & 0.0041 & 11\,/\,36 \\
Constant & 47 & \sig{$+$0.083} & \ci{$+$0.008}{$+$0.161} & 0.44 & 19\,/\,28 \\
\midrule
\grouprow{5}{ICAD-J on TAB-M (post-hoc)}{}
AxonAD & 47 & $-$0.020 & \ci{$-$0.100}{$+$0.053} & 0.45 & 18\,/\,24 \\
PCA & 46 & $-$0.013 & \ci{$-$0.089}{$+$0.066} & 0.43 & 19\,/\,25 \\
CNN & 47 & \sig{$+$0.063} & \ci{$+$0.007}{$+$0.120} & 0.084 & 26\,/\,20 \\
Constant & 47 & \sig{$+$0.228} & \ci{$+$0.151}{$+$0.310} & $<$0.0001 & 33\,/\,10 \\
\midrule
\grouprow{5}{ICAD on TAB-U}{}
Syntropic & 184 & \sig{$+$0.148} & \ci{$+$0.100}{$+$0.200} & $<$0.0001 & 124\,/\,51 \\
\bottomrule
\end{tabular}}
\end{table}

\textbf{SKAB in detail.} SKAB holds 34 of the 47 series of TAB-M. In 25 of the 34 series, the normal part of the test lies 30 to 60 prefix standard
deviations from the shared anomaly-free recording on four of eight channels. On these series the score of
\ours{} has a rank correlation of $-0.98$ with the time since the test began and an area under the ROC curve of
0.23, with the anomaly in the middle of the test. On the other 9 series the area is 0.66 against 0.90 for PCA.
\Align{} alone leaves SKAB almost unchanged (``\ours{} + Align only'' in \cref{tab:tab-m}); the gain comes from \Split, as
\cref{cor:resolutions} suggests for tests of this length. What remains after \oursJ{} includes a channel that
drifts through the whole test, which is not an affine change and is outside \cref{prop:align}.

\subsection{The Join-Aware Pipeline on the Benchmark Tracks (Post-Hoc)}
% Generated by `python -m tsad.paper.tables` from results/analysis/*.json; do not edit.
\begin{table}[H]
\centering\small
\setlength{\tabcolsep}{4pt}
\caption{The join-aware pipeline against the frozen pipeline on the tracks both were run on, paired by series. These runs are post-hoc: every track had been seen before Split and Align were made. Frozen, Join-aware: mean VUS-PR\,\hib; $p$: Wilcoxon signed-rank test; W/L: series won and lost by more than 0.01. \sig{Blue bold} (\signeg{red bold}): 95\% bootstrap interval above (below) zero. \hib: higher is better.}
\label{tab:remedy}
\fitwidth{%
\begin{tabular}{l r r r r I r r}
\toprule
\rowcolor{hdrbg}Track & $n$ & Frozen & Join-aware & \multicolumn{2}{c}{Difference} & $p$ & W/L \\
\midrule
\grouprow{7}{ICAD-J (one model) against ICAD-1}{}
TSB-AD-U & 350 & 0.694 & 0.697 & $+$0.003 & \ci{$-$0.002}{$+$0.009} & 0.34 & 62\,/\,55 \\
TSB-AD-M & 180 & 0.582 & 0.586 & $+$0.003 & \ci{$-$0.001}{$+$0.008} & 0.11 & 37\,/\,29 \\
mTSBench & 344 & 0.490 & 0.499 & \sig{$+$0.009} & \ci{$+$0.002}{$+$0.016} & 0.027 & 86\,/\,71 \\
TAB-U & 184 & 0.707 & 0.707 & $+$0.001 & \ci{$-$0.002}{$+$0.003} & 0.80 & 18\,/\,16 \\
TAB-M & 47 & 0.377 & 0.455 & \sig{$+$0.078} & \ci{$+$0.048}{$+$0.110} & $<$0.0001 & 41\,/\,3 \\
\midrule
\grouprow{7}{ICAD-J against ICAD}{}
TSB-AD-U & 350 & 0.718 & 0.722 & $+$0.004 & \ci{$-$0.002}{$+$0.010} & 0.76 & 53\,/\,53 \\
TSB-AD-M & 180 & 0.598 & 0.602 & $+$0.004 & \ci{$-$0.001}{$+$0.009} & 0.19 & 33\,/\,29 \\
mTSBench & 344 & 0.508 & 0.522 & \sig{$+$0.013} & \ci{$+$0.006}{$+$0.022} & 0.0015 & 94\,/\,62 \\
TAB-U & 184 & 0.718 & 0.719 & $+$0.000 & \ci{$-$0.003}{$+$0.003} & 0.071 & 17\,/\,7 \\
TAB-M & 47 & 0.361 & 0.506 & \sig{$+$0.145} & \ci{$+$0.105}{$+$0.189} & $<$0.0001 & 40\,/\,1 \\
\bottomrule
\end{tabular}}
\end{table}

\subsection{New Data: PATH, CARE and MetroPT}
% Generated by `python -m tsad.paper.tables` from results/analysis/*.json; do not edit.
\begin{table}[H]
\centering\small
\setlength{\tabcolsep}{4pt}
\caption{PATH (99 test sequences, data seen for the first time, protocol fixed before the run): mean VUS-PR with its 95\% bootstrap interval, sorted by the same-cycle track. PATH-S: the prefix holds nominal sequences of the test's drive cycle; PATH-M: of any cycle. Time-RCD-M reads the test sequence alone. \shadedword{Shaded} rows: ours. \hib: higher is better.}
\label{tab:path}
\fitwidth{%
\begin{tabular}{l r I r I}
\toprule
\rowcolor{hdrbg}Method & \multicolumn{2}{c}{PATH-S\,\hib} & \multicolumn{2}{c}{PATH-M\,\hib} \\
\midrule
Time-RCD-C & 0.505 & \ci{0.460}{0.550} & 0.652 & \ci{0.600}{0.701} \\
CNN & 0.541 & \ci{0.501}{0.583} & 0.547 & \ci{0.503}{0.591} \\
MovVar & 0.544 & \ci{0.499}{0.590} & 0.545 & \ci{0.500}{0.590} \\
LSTMAD & 0.548 & \ci{0.507}{0.591} & 0.564 & \ci{0.523}{0.607} \\
OmniAnomaly & 0.548 & \ci{0.508}{0.590} & 0.569 & \ci{0.528}{0.612} \\
Constant & 0.550 & \ci{0.511}{0.592} & 0.550 & \ci{0.511}{0.592} \\
Random & 0.552 & \ci{0.512}{0.593} & 0.552 & \ci{0.513}{0.593} \\
PCA & 0.567 & \ci{0.521}{0.610} & 0.601 & \ci{0.554}{0.647} \\
Time-RCD-M & 0.572 & \ci{0.521}{0.619} & 0.572 & \ci{0.521}{0.619} \\
AxonAD & 0.600 & \ci{0.555}{0.646} & 0.597 & \ci{0.552}{0.643} \\
Syntropic-C & 0.620 & \ci{0.581}{0.659} & 0.575 & \ci{0.530}{0.621} \\
\rowcolor{oursbg}ICAD-1 & 0.462 & \ci{0.415}{0.509} & 0.496 & \ci{0.446}{0.548} \\
\rowcolor{oursbg}ICAD & 0.463 & \ci{0.415}{0.510} & 0.493 & \ci{0.443}{0.546} \\
\rowcolor{oursbg}ICAD-J (one model) & 0.603 & \ci{0.561}{0.646} & 0.590 & \ci{0.549}{0.630} \\
\rowcolor{oursbg}ICAD-J & 0.632 & \ci{0.590}{0.674} & 0.610 & \ci{0.564}{0.654} \\
\bottomrule
\end{tabular}}
\end{table}

% Generated by `python -m tsad.paper.tables` from results/analysis/*.json; do not edit.
\begin{table}[H]
\centering\small
\setlength{\tabcolsep}{4pt}
\caption{Paired differences in VUS-PR on PATH (ours minus the other method, per series). $p$: Wilcoxon signed-rank test; W/L: series won and lost by more than 0.01. \sig{Blue bold} (\signeg{red bold}): 95\% bootstrap interval above (below) zero.}
\label{tab:path-paired}
\fitwidth{%
\begin{tabular}{l r I r r r I r r}
\toprule
\rowcolor{hdrbg} & \multicolumn{4}{c}{PATH-S} & \multicolumn{4}{c}{PATH-M} \\
\rowcolor{hdrbg}Against & \multicolumn{2}{c}{Difference} & $p$ & W/L & \multicolumn{2}{c}{Difference} & $p$ & W/L \\
\midrule
\grouprow{7}{ICAD-J (one model) minus the other method}{}
ICAD-1 & \sig{$+$0.140} & \ci{$+$0.115}{$+$0.166} & $<$0.0001 & 87\,/\,11 & \sig{$+$0.093} & \ci{$+$0.057}{$+$0.128} & $<$0.0001 & 78\,/\,19 \\
Constant & \sig{$+$0.052} & \ci{$+$0.038}{$+$0.068} & $<$0.0001 & 63\,/\,27 & \sig{$+$0.040} & \ci{$+$0.023}{$+$0.055} & $<$0.0001 & 54\,/\,27 \\
PCA & \sig{$+$0.036} & \ci{$+$0.002}{$+$0.071} & 0.040 & 55\,/\,38 & $-$0.011 & \ci{$-$0.045}{$+$0.021} & 0.76 & 43\,/\,53 \\
Time-RCD-M & $+$0.031 & \ci{$-$0.005}{$+$0.065} & 0.074 & 53\,/\,40 & $+$0.018 & \ci{$-$0.013}{$+$0.048} & 0.14 & 61\,/\,37 \\
AxonAD & $+$0.003 & \ci{$-$0.026}{$+$0.032} & 0.94 & 47\,/\,48 & $-$0.007 & \ci{$-$0.035}{$+$0.018} & 0.74 & 47\,/\,49 \\
Syntropic-C & $-$0.017 & \ci{$-$0.051}{$+$0.015} & 0.49 & 45\,/\,46 & $+$0.014 & \ci{$-$0.022}{$+$0.048} & 0.26 & 50\,/\,44 \\
Time-RCD-C & \sig{$+$0.098} & \ci{$+$0.066}{$+$0.129} & $<$0.0001 & 74\,/\,20 & \signeg{$-$0.062} & \ci{$-$0.103}{$-$0.025} & 0.0077 & 36\,/\,58 \\
\midrule
\grouprow{7}{ICAD-J minus the other method}{}
ICAD & \sig{$+$0.169} & \ci{$+$0.140}{$+$0.198} & $<$0.0001 & 88\,/\,10 & \sig{$+$0.116} & \ci{$+$0.079}{$+$0.152} & $<$0.0001 & 78\,/\,18 \\
Constant & \sig{$+$0.082} & \ci{$+$0.061}{$+$0.104} & $<$0.0001 & 68\,/\,28 & \sig{$+$0.059} & \ci{$+$0.035}{$+$0.084} & 0.0004 & 54\,/\,37 \\
PCA & \sig{$+$0.065} & \ci{$+$0.031}{$+$0.099} & 0.0002 & 69\,/\,29 & $+$0.009 & \ci{$-$0.026}{$+$0.044} & 0.50 & 49\,/\,45 \\
Time-RCD-M & \sig{$+$0.060} & \ci{$+$0.027}{$+$0.093} & 0.0009 & 61\,/\,32 & \sig{$+$0.038} & \ci{$+$0.005}{$+$0.070} & 0.018 & 61\,/\,33 \\
AxonAD & $+$0.032 & \ci{$-$0.001}{$+$0.065} & 0.11 & 54\,/\,40 & $+$0.013 & \ci{$-$0.019}{$+$0.043} & 0.72 & 48\,/\,44 \\
Syntropic-C & $+$0.012 & \ci{$-$0.022}{$+$0.045} & 0.33 & 52\,/\,44 & \sig{$+$0.034} & \ci{$+$0.000}{$+$0.067} & 0.051 & 55\,/\,38 \\
Time-RCD-C & \sig{$+$0.127} & \ci{$+$0.093}{$+$0.160} & $<$0.0001 & 79\,/\,16 & \signeg{$-$0.042} & \ci{$-$0.081}{$-$0.008} & 0.039 & 38\,/\,55 \\
\bottomrule
\end{tabular}}
\end{table}

% Generated by `python -m tsad.paper.tables` from results/analysis/*.json; do not edit.
\begin{table}[H]
\centering\small
\setlength{\tabcolsep}{4pt}
\caption{PATH by anomaly type: mean VUS-PR\,\hib{} over the sequences of each type (regenerative braking: 33, external wind: 33, torque request: 32; the single pump-speed sequence is left out). \shadedword{Shaded} rows: ours. \hib: higher is better.}
\label{tab:path-kinds}
\fitwidth{%
\begin{tabular}{l r r r r r r}
\toprule
\rowcolor{hdrbg} & \multicolumn{3}{c}{PATH-S} & \multicolumn{3}{c}{PATH-M} \\
\rowcolor{hdrbg}Method & \makecell{Regenerative\\braking} & \makecell{External\\wind} & \makecell{Torque\\request} & \makecell{Regenerative\\braking} & \makecell{External\\wind} & \makecell{Torque\\request} \\
\midrule
Time-RCD-C & 0.552 & 0.486 & 0.468 & 0.671 & 0.660 & 0.619 \\
Constant & 0.580 & 0.522 & 0.538 & 0.580 & 0.522 & 0.538 \\
PCA & 0.518 & 0.579 & 0.596 & 0.552 & 0.626 & 0.617 \\
AxonAD & 0.680 & 0.540 & 0.568 & 0.651 & 0.569 & 0.560 \\
Syntropic-C & 0.682 & 0.627 & 0.544 & 0.597 & 0.604 & 0.510 \\
\rowcolor{oursbg}ICAD & 0.566 & 0.415 & 0.398 & 0.530 & 0.477 & 0.464 \\
\rowcolor{oursbg}ICAD-J & 0.693 & 0.618 & 0.573 & 0.646 & 0.584 & 0.588 \\
\bottomrule
\end{tabular}}
\end{table}

% Generated by `python -m tsad.paper.tables` from results/analysis/*.json; do not edit.
\begin{table}[H]
\centering\small
\setlength{\tabcolsep}{4pt}
\caption{CARE (45 labelled events of real wind turbines, seen for the first time, protocol fixed before the run): mean VUS-PR with its 95\% bootstrap interval and the mean per wind farm (A: 12 events, B: 6 events, C: 27 events). $n$: series covered; PCA and Time-RCD-M ran out of memory on the others, so their means are over fewer series. \shadedword{Shaded} rows: ours. \hib: higher is better.}
\label{tab:care}
\fitwidth{%
\begin{tabular}{l r r I r r r}
\toprule
\rowcolor{hdrbg}Method & $n$ & \multicolumn{2}{c}{VUS-PR\,\hib} & Farm A & Farm B & Farm C \\
\midrule
Time-RCD-M & 10 & 0.353 & \ci{0.255}{0.481} & 0.353 & -- & -- \\
Constant & 45 & 0.451 & \ci{0.395}{0.514} & 0.387 & 0.697 & 0.426 \\
Random & 45 & 0.454 & \ci{0.398}{0.516} & 0.391 & 0.699 & 0.428 \\
Time-RCD-C & 45 & 0.509 & \ci{0.436}{0.586} & 0.498 & 0.719 & 0.467 \\
PCA & 18 & 0.568 & \ci{0.477}{0.659} & 0.490 & 0.726 & -- \\
MovVar & 45 & 0.591 & \ci{0.539}{0.645} & 0.415 & 0.742 & 0.635 \\
OmniAnomaly & 45 & 0.611 & \ci{0.555}{0.672} & 0.456 & 0.719 & 0.656 \\
LSTMAD & 45 & 0.631 & \ci{0.573}{0.696} & 0.432 & 0.741 & 0.696 \\
CNN & 45 & 0.637 & \ci{0.580}{0.698} & 0.439 & 0.741 & 0.702 \\
Syntropic-C & 45 & 0.685 & \ci{0.616}{0.757} & 0.503 & 0.769 & 0.747 \\
AxonAD & 45 & 0.694 & \ci{0.631}{0.760} & 0.532 & 0.747 & 0.755 \\
\rowcolor{oursbg}ICAD-1 & 45 & 0.633 & \ci{0.560}{0.715} & 0.500 & 0.683 & 0.682 \\
\rowcolor{oursbg}ICAD & 45 & 0.629 & \ci{0.554}{0.710} & 0.482 & 0.672 & 0.684 \\
\rowcolor{oursbg}ICAD-J (one model) & 45 & 0.635 & \ci{0.575}{0.701} & 0.519 & 0.763 & 0.659 \\
\rowcolor{oursbg}ICAD-J & 45 & 0.645 & \ci{0.580}{0.712} & 0.545 & 0.744 & 0.667 \\
\bottomrule
\end{tabular}}
\end{table}

% Generated by `python -m tsad.paper.tables` from results/analysis/*.json; do not edit.
\begin{table}[H]
\centering\small
\setlength{\tabcolsep}{4pt}
\caption{Paired differences in VUS-PR on CARE: \oursJ{} minus the other method, per series. $n$: series both cover; $p$: Wilcoxon signed-rank test; W/L: series won and lost by more than 0.01. \sig{Blue bold} (\signeg{red bold}): 95\% bootstrap interval above (below) zero.}
\label{tab:care-paired}
\fitwidth{%
\begin{tabular}{l r r I r r}
\toprule
\rowcolor{hdrbg}Against & $n$ & \multicolumn{2}{c}{Difference} & $p$ & W/L \\
\midrule
AxonAD & 45 & \signeg{$-$0.050} & \ci{$-$0.095}{$-$0.004} & 0.030 & 14\,/\,29 \\
Syntropic-C & 45 & $-$0.040 & \ci{$-$0.099}{$+$0.016} & 0.31 & 22\,/\,22 \\
CNN & 45 & $+$0.007 & \ci{$-$0.027}{$+$0.046} & 0.76 & 23\,/\,22 \\
LSTMAD & 45 & $+$0.013 & \ci{$-$0.021}{$+$0.050} & 0.72 & 26\,/\,18 \\
ICAD & 45 & $+$0.016 & \ci{$-$0.023}{$+$0.064} & 0.61 & 19\,/\,16 \\
OmniAnomaly & 45 & \sig{$+$0.033} & \ci{$+$0.003}{$+$0.064} & 0.015 & 29\,/\,16 \\
PCA & 18 & \sig{$+$0.043} & \ci{$+$0.007}{$+$0.083} & 0.048 & 11\,/\,5 \\
Time-RCD-C & 45 & \sig{$+$0.136} & \ci{$+$0.085}{$+$0.193} & $<$0.0001 & 33\,/\,9 \\
Constant & 45 & \sig{$+$0.193} & \ci{$+$0.135}{$+$0.253} & $<$0.0001 & 38\,/\,7 \\
\bottomrule
\end{tabular}}
\end{table}

% Generated by `python -m tsad.paper.tables` from results/analysis/*.json; do not edit.
\begin{table}[H]
\centering\small
\setlength{\tabcolsep}{4pt}
\caption{MetroPT case study (6 reported compressor failures; too few for a test of significance): mean VUS-PR\,\hib{} over all failures and per dataset (MetroPT-3: 4, MetroPT2: 2). Time-RCD-M ran out of memory on five of the six and is left out. \shadedword{Shaded} rows: ours. \hib: higher is better.}
\label{tab:metropt}
\fitwidth{%
\begin{tabular}{l r r r}
\toprule
\rowcolor{hdrbg}Method & All & MetroPT-3 & MetroPT2 \\
\midrule
MovVar & 0.301 & 0.218 & 0.466 \\
Constant & 0.304 & 0.284 & 0.343 \\
Random & 0.305 & 0.285 & 0.345 \\
Time-RCD-C & 0.338 & 0.262 & 0.489 \\
Syntropic-C & 0.685 & 0.575 & 0.903 \\
AxonAD & 0.733 & 0.609 & 0.982 \\
LSTMAD & 0.740 & 0.698 & 0.824 \\
OmniAnomaly & 0.767 & 0.725 & 0.851 \\
CNN & 0.798 & 0.725 & 0.944 \\
PCA & 0.823 & 0.769 & 0.931 \\
\rowcolor{oursbg}ICAD-1 & 0.832 & 0.756 & 0.985 \\
\rowcolor{oursbg}ICAD & 0.785 & 0.680 & 0.994 \\
\rowcolor{oursbg}ICAD-J (one model) & 0.834 & 0.755 & 0.994 \\
\rowcolor{oursbg}ICAD-J & 0.803 & 0.707 & 0.995 \\
\bottomrule
\end{tabular}}
\end{table}

\subsection{Cost}
% Generated by `python -m tsad.paper.tables` from results/analysis/*.json; do not edit.
\begin{table}[H]
\centering\small
\setlength{\tabcolsep}{4pt}
\caption{Inference cost on one RTX 4090: seconds per series and points per second for the detector run (for methods trained per series, the training is included), and peak GPU memory. CPU methods (PCA) ran several series in parallel. Lower is better in every column except points per second.}
\label{tab:cost}
\fitwidth{%
\begin{tabular}{l l r r r}
\toprule
\rowcolor{hdrbg}Track & Method & s per series\,\lob & Points per s\,\hib & GPU GB\,\lob \\
\midrule
TSB-AD-U & ICAD-1 & 0.40 & 131,121 & 0.5 \\
TSB-AD-U & ICAD & 1.65 & 31,376 & 0.5 \\
TSB-AD-M & ICAD-1 & 8.23 & 13,217 & 2.5 \\
TSB-AD-M & ICAD & 33.07 & 3,290 & 2.5 \\
TAB-U & ICAD-1 & 0.29 & 34,115 & 0.1 \\
TAB-U & ICAD & 1.13 & 8,654 & 0.1 \\
TAB-U & Syntropic & 0.35 & 28,131 & 0.6 \\
TAB-U & Time-RCD & 0.54 & 18,099 & 0.6 \\
TAB-U & TSPulse & 2.62 & 3,726 & 0.2 \\
TAB-M & ICAD-1 & 3.72 & 4,190 & 1.3 \\
TAB-M & ICAD & 14.89 & 1,045 & 1.3 \\
TAB-M & PCA & 1.35 & 8,256 & -- \\
TAB-M & LSTMAD & 7.63 & 2,040 & 0.1 \\
TAB-M & AxonAD & 15.26 & 1,020 & 0.2 \\
TAB-M & OmniAnomaly & 21.84 & 713 & 0.1 \\
TAB-M & Time-RCD-M & 0.54 & 20,741 & 21.5 \\
\bottomrule
\end{tabular}}
\end{table}

% appendix/ablations.tex
\section{Ablations}\label{app:ablations}

These tables hold the values behind \cref{fig:ablation}, on the evaluation splits and on the selection splits.
Evaluation-split values of ablations were computed after the frozen run and were used for no decision.

% Generated by `python -m tsad.paper.tables` from results/analysis/*.json; do not edit.
\begin{table}[H]
\centering\small
\setlength{\tabcolsep}{4pt}
\caption{Ablation of the prior. Each row retrains \oursone{} with one change and scores it with the frozen pipeline. The 14M-parameter model has width 384 and 8 layers. Mean VUS-PR\,\hib{} per split of TSB-AD-U and TSB-AD-M, with the paired difference to \oursone{} in parentheses (series: U eval: 350, U tuning: 48, U spare: 472, M eval: 180, M tuning: 20). Evaluation-split values of ablations were obtained after the evaluation run. In parentheses, \sig{Blue bold} (\signeg{red bold}): 95\% bootstrap interval above (below) zero. \shadedword{Shaded} row: the reference entry. \hib: higher is better.}
\label{tab:abl-prior}
\fitwidth{%
\begin{tabular}{l r I r I r I r I r I}
\toprule
\rowcolor{hdrbg}Variant & \multicolumn{2}{c}{U eval} & \multicolumn{2}{c}{U tuning} & \multicolumn{2}{c}{U spare} & \multicolumn{2}{c}{M eval} & \multicolumn{2}{c}{M tuning} \\
\midrule
\rowcolor{oursbg}\oursone & 0.694 &  & 0.657 &  & 0.721 &  & 0.582 &  & 0.684 &  \\
No annotation model (no label margins, no frequent outliers) & 0.664 & {\scriptsize(\signeg{$-$0.030})} & 0.599 & {\scriptsize(\signeg{$-$0.058})} & 0.670 & {\scriptsize(\signeg{$-$0.052})} & 0.546 & {\scriptsize(\signeg{$-$0.037})} & 0.644 & {\scriptsize($-$0.040)} \\
Label margins, no frequent outliers & 0.707 & {\scriptsize($+$0.013)} & 0.684 & {\scriptsize($+$0.026)} & 0.648 & {\scriptsize(\signeg{$-$0.073})} & 0.572 & {\scriptsize($-$0.010)} & 0.633 & {\scriptsize($-$0.051)} \\
14M-parameter model, prior with intermittent activity & 0.682 & {\scriptsize($-$0.012)} & 0.643 & {\scriptsize($-$0.015)} & 0.730 & {\scriptsize($+$0.009)} & 0.605 & {\scriptsize($+$0.023)} & 0.656 & {\scriptsize($-$0.028)} \\
\bottomrule
\end{tabular}}
\end{table}

% Generated by `python -m tsad.paper.tables` from results/analysis/*.json; do not edit.
\begin{table}[H]
\centering\small
\setlength{\tabcolsep}{4pt}
\caption{Training seeds, model averaging and distillation, each compared with \oursone{} (seed 0). Mean VUS-PR\,\hib{} per split of TSB-AD-U and TSB-AD-M, with the paired difference to \oursone{} in parentheses (series: U eval: 350, U tuning: 48, U spare: 472, M eval: 180, M tuning: 20). Evaluation-split values of ablations were obtained after the evaluation run. In parentheses, \sig{Blue bold} (\signeg{red bold}): 95\% bootstrap interval above (below) zero. \shadedword{Shaded} row: the reference entry. \hib: higher is better.}
\label{tab:abl-ensemble}
\fitwidth{%
\begin{tabular}{l r I r I r I r I r I}
\toprule
\rowcolor{hdrbg}Variant & \multicolumn{2}{c}{U eval} & \multicolumn{2}{c}{U tuning} & \multicolumn{2}{c}{U spare} & \multicolumn{2}{c}{M eval} & \multicolumn{2}{c}{M tuning} \\
\midrule
\rowcolor{oursbg}\oursone & 0.694 &  & 0.657 &  & 0.721 &  & 0.582 &  & 0.684 &  \\
One model, seed 1 & 0.696 & {\scriptsize($+$0.002)} & 0.641 & {\scriptsize($-$0.017)} & 0.713 & {\scriptsize(\signeg{$-$0.008})} & 0.582 & {\scriptsize($-$0.001)} & 0.705 & {\scriptsize($+$0.021)} \\
One model, seed 2 & 0.712 & {\scriptsize(\sig{$+$0.018})} & 0.674 & {\scriptsize($+$0.016)} & 0.724 & {\scriptsize($+$0.003)} & 0.579 & {\scriptsize($-$0.004)} & 0.717 & {\scriptsize($+$0.032)} \\
One model, intermittent-activity prior & 0.690 & {\scriptsize($-$0.004)} & 0.651 & {\scriptsize($-$0.006)} & 0.713 & {\scriptsize($-$0.008)} & 0.590 & {\scriptsize($+$0.008)} & 0.635 & {\scriptsize($-$0.049)} \\
Mean of two (seeds 0, 1) & 0.699 & {\scriptsize($+$0.005)} & 0.656 & {\scriptsize($-$0.001)} & 0.722 & {\scriptsize($+$0.001)} & 0.587 & {\scriptsize(\sig{$+$0.005})} & 0.708 & {\scriptsize($+$0.023)} \\
Mean of three (seeds 0, 1, 2) & 0.705 & {\scriptsize(\sig{$+$0.011})} & 0.663 & {\scriptsize($+$0.005)} & 0.729 & {\scriptsize(\sig{$+$0.007})} & 0.587 & {\scriptsize(\sig{$+$0.005})} & 0.714 & {\scriptsize(\sig{$+$0.029})} \\
Mean of four (\ours) & 0.718 & {\scriptsize(\sig{$+$0.025})} & 0.685 & {\scriptsize(\sig{$+$0.028})} & 0.735 & {\scriptsize(\sig{$+$0.014})} & 0.598 & {\scriptsize(\sig{$+$0.015})} & 0.705 & {\scriptsize($+$0.021)} \\
Distilled into one model (\oursD) & 0.715 & {\scriptsize(\sig{$+$0.021})} & 0.666 & {\scriptsize($+$0.009)} & 0.738 & {\scriptsize(\sig{$+$0.016})} & 0.602 & {\scriptsize(\sig{$+$0.019})} & 0.678 & {\scriptsize($-$0.006)} \\
\oursD, second student seed & 0.722 & {\scriptsize(\sig{$+$0.028})} & 0.686 & {\scriptsize($+$0.028)} & 0.731 & {\scriptsize(\sig{$+$0.010})} & 0.602 & {\scriptsize(\sig{$+$0.020})} & 0.684 & {\scriptsize($-$0.000)} \\
\bottomrule
\end{tabular}}
\end{table}

% Generated by `python -m tsad.paper.tables` from results/analysis/*.json; do not edit.
\begin{table}[H]
\centering\small
\setlength{\tabcolsep}{4pt}
\caption{Ablation of the inference pipeline. Each row changes one rule of \oursone{} and keeps the model. $^\ddagger$: developed after the evaluation run. Mean VUS-PR\,\hib{} per split of TSB-AD-U and TSB-AD-M, with the paired difference to \oursone{} in parentheses (series: U eval: 350, U tuning: 48, U spare: 472, M eval: 180, M tuning: 20). Evaluation-split values of ablations were obtained after the evaluation run. In parentheses, \sig{Blue bold} (\signeg{red bold}): 95\% bootstrap interval above (below) zero. \shadedword{Shaded} row: the reference entry. \hib: higher is better.}
\label{tab:abl-inference}
\fitwidth{%
\begin{tabular}{l r I r I r I r I r I}
\toprule
\rowcolor{hdrbg}Variant & \multicolumn{2}{c}{U eval} & \multicolumn{2}{c}{U tuning} & \multicolumn{2}{c}{U spare} & \multicolumn{2}{c}{M eval} & \multicolumn{2}{c}{M tuning} \\
\midrule
\rowcolor{oursbg}\oursone & 0.694 &  & 0.657 &  & 0.721 &  & 0.582 &  & 0.684 &  \\
Native resolution only & 0.495 & {\scriptsize(\signeg{$-$0.199})} & 0.518 & {\scriptsize(\signeg{$-$0.139})} & 0.655 & {\scriptsize(\signeg{$-$0.066})} & 0.422 & {\scriptsize(\signeg{$-$0.161})} & 0.446 & {\scriptsize(\signeg{$-$0.239})} \\
Resolutions 1 to 8 only & 0.659 & {\scriptsize(\signeg{$-$0.035})} & 0.643 & {\scriptsize($-$0.015)} & 0.711 & {\scriptsize(\signeg{$-$0.010})} & 0.563 & {\scriptsize(\signeg{$-$0.020})} & 0.644 & {\scriptsize(\signeg{$-$0.040})} \\
Block means only & 0.685 & {\scriptsize($-$0.009)} & 0.650 & {\scriptsize($-$0.007)} & 0.698 & {\scriptsize(\signeg{$-$0.024})} & 0.587 & {\scriptsize($+$0.005)} & 0.683 & {\scriptsize($-$0.001)} \\
1 reference & 0.691 & {\scriptsize($-$0.003)} & 0.637 & {\scriptsize($-$0.020)} & 0.694 & {\scriptsize(\signeg{$-$0.027})} & 0.565 & {\scriptsize(\signeg{$-$0.017})} & 0.647 & {\scriptsize($-$0.037)} \\
4 references & 0.691 & {\scriptsize($-$0.003)} & 0.648 & {\scriptsize($-$0.010)} & 0.718 & {\scriptsize($-$0.004)} & 0.577 & {\scriptsize(\signeg{$-$0.006})} & 0.683 & {\scriptsize($-$0.001)} \\
References combined by mean & 0.691 & {\scriptsize($-$0.003)} & 0.654 & {\scriptsize($-$0.003)} & 0.713 & {\scriptsize(\signeg{$-$0.008})} & 0.581 & {\scriptsize($-$0.001)} & 0.685 & {\scriptsize($+$0.001)} \\
No prefix (references from the series itself) & 0.674 & {\scriptsize(\signeg{$-$0.020})} & 0.653 & {\scriptsize($-$0.004)} & 0.700 & {\scriptsize(\signeg{$-$0.021})} & 0.542 & {\scriptsize(\signeg{$-$0.040})} & 0.624 & {\scriptsize(\signeg{$-$0.061})} \\
Prefix not trusted & 0.683 & {\scriptsize(\signeg{$-$0.011})} & 0.655 & {\scriptsize(\signeg{$-$0.003})} & 0.711 & {\scriptsize(\signeg{$-$0.010})} & 0.565 & {\scriptsize(\signeg{$-$0.018})} & 0.676 & {\scriptsize(\signeg{$-$0.008})} \\
No calibration & -- &  & -- &  & -- &  & 0.578 & {\scriptsize(\signeg{$-$0.005})} & 0.676 & {\scriptsize($-$0.008)} \\
Mean over channels & -- &  & -- &  & -- &  & 0.572 & {\scriptsize(\signeg{$-$0.010})} & 0.675 & {\scriptsize($-$0.010)} \\
No calibration, mean over channels & 0.691 & {\scriptsize($-$0.003)} & 0.657 & {\scriptsize($-$0.000)} & 0.724 & {\scriptsize(\sig{$+$0.002})} & 0.565 & {\scriptsize(\signeg{$-$0.018})} & 0.659 & {\scriptsize(\signeg{$-$0.026})} \\
Two-valued channels scored & 0.694 & {\scriptsize($+$0.000)} & 0.657 & {\scriptsize($+$0.000)} & 0.721 & {\scriptsize($+$0.000)} & 0.497 & {\scriptsize(\signeg{$-$0.086})} & 0.607 & {\scriptsize(\signeg{$-$0.077})} \\
Few-level channels also left out$^\ddagger$ & -- &  & -- &  & -- &  & 0.599 & {\scriptsize(\sig{$+$0.016})} & 0.704 & {\scriptsize(\sig{$+$0.019})} \\
\bottomrule
\end{tabular}}
\end{table}

% Generated by `python -m tsad.paper.tables` from results/analysis/*.json; do not edit.
\begin{table}[H]
\centering\small
\setlength{\tabcolsep}{4pt}
\caption{Baselines inside the two steps of our pipeline that do not depend on the model, on TSB-AD-U (350 series; run after the evaluation). As is: our run of the baseline (\cref{tab:main} quotes the value its authors published, 0.522 for Time-RCD). Trusted prefix: its prefix scores set to the series minimum. Resolutions: in addition, scored at the six resolutions on block means and extremes, each resolution scaled to $[0,1]$ and averaged. In parentheses: paired difference to the baseline as is. Last columns: our frozen entries (ICAD-1: 0.694, ICAD: 0.718) minus the baseline with both steps, with its 95\% interval and Wilcoxon $p$. Mean VUS-PR\,\hib. \sig{Blue bold} (\signeg{red bold}): 95\% bootstrap interval above (below) zero. \hib: higher is better.}
\label{tab:abl-pipeline}
\fitwidth{%
\begin{tabular}{l r r I r I r I r r I r}
\toprule
\rowcolor{hdrbg}Baseline & As is & \multicolumn{2}{c}{Trusted prefix} & \multicolumn{2}{c}{Resolutions} & \multicolumn{2}{c}{ICAD-1 minus it} & $p$ & \multicolumn{2}{c}{ICAD minus it} & $p$ \\
\midrule
Time-RCD & 0.491 & 0.502 & {\scriptsize(\sig{$+$0.011})} & 0.555 & {\scriptsize(\sig{$+$0.065})} & \sig{$+$0.139} & \ci{$+$0.106}{$+$0.174} & $<$0.0001 & \sig{$+$0.163} & \ci{$+$0.133}{$+$0.196} & $<$0.0001 \\
Syntropic & 0.669 & 0.672 & {\scriptsize(\sig{$+$0.003})} & 0.666 & {\scriptsize($-$0.003)} & \sig{$+$0.028} & \ci{$+$0.000}{$+$0.056} & 0.25 & \sig{$+$0.053} & \ci{$+$0.027}{$+$0.080} & 0.0025 \\
\bottomrule
\end{tabular}}
\end{table}

\textbf{Reading.} The effect of the annotation model has the same sign on all five splits, between $-0.030$ and
$-0.058$, and its interval excludes zero on four of them; the fifth, the selection split of TSB-AD-M, has 20
series. The model without the annotation model was trained for the same 64{,}000 steps as \oursone{} (\cref{tab:training}), so the
difference is not one of training budget. On TSB-AD-M the interval excludes zero but the signed-rank test
does not reject ($p=0.33$): the drop is concentrated in a minority of series: without the annotation model, 73 series score higher and 70
lower by more than 0.01.
Frequent outliers, the second part of the annotation model, matter on the spare series ($-0.073$ without them),
which include a dataset with many labelled point outliers, and not significantly elsewhere. Seeds differ by up
to 0.018 on TSB-AD-U; the gain of averaging four models exceeds this spread, and \oursD{} reproduces it with
both student seeds. Two entries of \cref{tab:abl-inference} are marked as developed after the evaluation run
and are not part of \ours.

\textbf{The pipeline steps on baselines.} Two steps of the pipeline do not depend on the model: scoring at
several resolutions and trusting the prefix. \Cref{tab:abl-pipeline} gives them to Time-RCD, the nearest
pretrained model, and to Syntropic, the best baseline we can run on TSB-AD-U. Trusting the prefix adds 0.011
and 0.003. The six resolutions add a further 0.054 to Time-RCD and nothing to Syntropic. With both steps the
two baselines reach 0.555 and 0.666, below \oursone{} by 0.139 and 0.028 and below \ours{} by 0.163 and 0.053;
the interval of each difference excludes zero, and for \oursone{} against Syntropic the signed-rank test does
not reject ($p=0.25$). The resolutions are therefore not a gain that any detector collects. A baseline that cannot run at a coarse resolution of a short series
has that resolution left out.

% appendix/development.tex
\section{Development Studies behind \Split{} and \Align}\label{app:development}

Everything in this section was done after the TAB-M run, on development data only. None of it tests the
join-aware pipeline; \cref{sec:rq4} does.

\textbf{Injected changes of operating point.} Moving the data after the prefix by 4 to 64 prefix standard
deviations costs \oursone{} 0.07 to 0.22 VUS-PR (\cref{tab:shifted}). \Align{} recovers the loss for moves
above its gate of 3 standard deviations. Scoring the two sides apart, without any knowledge of the move,
recovers about half: that half is the join inside the window (\cref{thm:join}), the rest the compression of
\cref{lem:squash}.
% Generated by `python -m tsad.paper.tables` from results/analysis/*.json; do not edit.
\begin{table}[H]
\centering\small
\setlength{\tabcolsep}{4pt}
\caption{Injected changes of operating point (development data). The data after the prefix of TSB-AD tuning series is moved by a multiple of the prefix standard deviation (sd), in every channel of a univariate series and in half of the varying channels of a multivariate one; labels are unchanged. Mean VUS-PR\,\hib{} of the single model. Unmoved: \oursone{} on the original series; the other columns are on the moved series. \hib: higher is better.}
\label{tab:shifted}
\fitwidth{%
\begin{tabular}{l r r r r r}
\toprule
\rowcolor{hdrbg}Move & Unmoved & \oursone & Align & \makecell{Split, all\\resolutions} & \oursJone \\
\midrule
\grouprow{6}{Univariate (30 source series)}{}
2 sd & 0.616 & 0.539 & 0.540 & 0.576 & -- \\
4 sd & 0.616 & 0.504 & 0.603 & 0.555 & 0.614 \\
8 sd & 0.616 & 0.496 & 0.614 & 0.545 & -- \\
16 sd & 0.616 & 0.490 & 0.618 & 0.541 & 0.616 \\
64 sd & 0.616 & 0.392 & 0.599 & 0.431 & -- \\
16 sd, spread $\times$ 2 & 0.616 & 0.474 & 0.608 & 0.534 & 0.621 \\
16 sd, spread $\times$ 0.5 & 0.616 & 0.451 & 0.618 & 0.492 & -- \\
\midrule
\grouprow{6}{Multivariate (17 source series)}{}
2 sd & 0.656 & 0.596 & 0.596 & -- & -- \\
4 sd & 0.656 & 0.587 & 0.625 & 0.611 & 0.622 \\
8 sd & 0.656 & 0.581 & 0.637 & -- & -- \\
16 sd & 0.656 & 0.565 & 0.638 & 0.601 & 0.637 \\
64 sd & 0.656 & 0.558 & 0.632 & -- & -- \\
16 sd, spread $\times$ 2 & 0.656 & 0.558 & 0.623 & 0.585 & 0.619 \\
16 sd, spread $\times$ 0.5 & 0.656 & 0.552 & 0.624 & -- & -- \\
\bottomrule
\end{tabular}}
\end{table}

\textbf{A separate prefix and short tests.} \Cref{tab:hai} holds the values behind \cref{fig:join}b.
Removing crossing windows helps at every test length; leaving out the resolutions at which the test is shorter
than a window is what matters for short tests (0.585 to 0.838 at 1{,}024 points). Averaging four models does
not help the frozen pipeline here (0.533 against 0.541): the error is systematic.
% Generated by `python -m tsad.paper.tables` from results/analysis/*.json; do not edit.
\begin{table}[H]
\centering\small
\setlength{\tabcolsep}{4pt}
\caption{HAI development track (industrial-control testbed; the prefix is a separate attack-free recording): mean VUS-PR\,\hib, with the paired difference to \oursone{} in parentheses. Columns: the 13 whole recordings, 44 stretches of 4,096 points and 65 stretches of 1,024 points after the prefix. HAI was used to develop Split, so the values of the join-aware entries are optimistic. In parentheses, \sig{Blue bold} (\signeg{red bold}): 95\% bootstrap interval above (below) zero. \shadedword{Shaded} rows: ours. \hib: higher is better.}
\label{tab:hai}
\fitwidth{%
\begin{tabular}{l r I r I r I}
\toprule
\rowcolor{hdrbg}Method & \multicolumn{2}{c}{Whole} & \multicolumn{2}{c}{4,096 points} & \multicolumn{2}{c}{1,024 points} \\
\midrule
Constant & 0.035 & {\scriptsize(\signeg{$-$0.507})} & 0.088 & {\scriptsize(\signeg{$-$0.415})} & 0.114 & {\scriptsize(\signeg{$-$0.319})} \\
MovVar & 0.459 & {\scriptsize($-$0.082)} & 0.555 & {\scriptsize($+$0.053)} & 0.635 & {\scriptsize(\sig{$+$0.202})} \\
PCA & 0.367 & {\scriptsize(\signeg{$-$0.174})} & 0.511 & {\scriptsize($+$0.009)} & 0.611 & {\scriptsize(\sig{$+$0.178})} \\
AxonAD & 0.462 & {\scriptsize(\signeg{$-$0.079})} & 0.543 & {\scriptsize($+$0.041)} & 0.619 & {\scriptsize(\sig{$+$0.185})} \\
\rowcolor{oursbg}ICAD-1 & 0.541 &  & 0.502 &  & 0.433 &  \\
\rowcolor{oursbg}ICAD & 0.533 & {\scriptsize($-$0.008)} & 0.493 & {\scriptsize(\signeg{$-$0.010})} & 0.429 & {\scriptsize($-$0.004)} \\
\rowcolor{oursbg}Split, all resolutions & 0.666 & {\scriptsize(\sig{$+$0.125})} & 0.650 & {\scriptsize(\sig{$+$0.148})} & 0.585 & {\scriptsize(\sig{$+$0.151})} \\
\rowcolor{oursbg}Split & 0.670 & {\scriptsize(\sig{$+$0.129})} & 0.732 & {\scriptsize(\sig{$+$0.230})} & 0.838 & {\scriptsize(\sig{$+$0.404})} \\
\rowcolor{oursbg}ICAD-J (one model) & 0.676 & {\scriptsize(\sig{$+$0.135})} & 0.731 & {\scriptsize(\sig{$+$0.229})} & 0.845 & {\scriptsize(\sig{$+$0.411})} \\
\rowcolor{oursbg}ICAD-J & 0.682 & {\scriptsize(\sig{$+$0.141})} & 0.741 & {\scriptsize(\sig{$+$0.239})} & 0.851 & {\scriptsize(\sig{$+$0.418})} \\
\bottomrule
\end{tabular}}
\end{table}

\textbf{The excess after the join, measured.} \Cref{tab:join} holds the values behind \cref{fig:join}a. At
the four finest resolutions, normal points in the first quarter window after the join score 1.7 to 2.0 times
their later level; with \Split{} they do not.
% Generated by `python -m tsad.paper.tables` from results/analysis/*.json; do not edit.
\begin{table}[H]
\centering\small
\setlength{\tabcolsep}{4pt}
\caption{Score of normal points after the join, per resolution, on the whole HAI recordings (development data). Time is measured in query windows at that resolution. First: mean score in the first $1/4$ window after the join; Later: mean score between one and 4 windows; Excess: a series' mean over the first window minus its mean later, averaged over the $n$ series, with its 95\% bootstrap interval. \sig{Blue bold} (\signeg{red bold}): 95\% bootstrap interval above (below) zero.}
\label{tab:join}
\fitwidth{%
\begin{tabular}{r r r r r I r r r I}
\toprule
\rowcolor{hdrbg} &  & \multicolumn{4}{c}{\oursone{} (windows cross the join)} & \multicolumn{4}{c}{With Split} \\
\rowcolor{hdrbg}Resolution & $n$ & First & Later & \multicolumn{2}{c}{Excess} & First & Later & \multicolumn{2}{c}{Excess} \\
\midrule
1 & 13 & 0.143 & 0.077 & \sig{$+$0.013} & \ci{$+$0.002}{$+$0.023} & 0.057 & 0.077 & \signeg{$-$0.010} & \ci{$-$0.021}{$-$0.001} \\
2 & 13 & 0.135 & 0.069 & \sig{$+$0.018} & \ci{$+$0.006}{$+$0.030} & 0.057 & 0.069 & $-$0.003 & \ci{$-$0.012}{$+$0.005} \\
4 & 13 & 0.124 & 0.067 & $+$0.009 & \ci{$-$0.011}{$+$0.023} & 0.058 & 0.068 & $-$0.006 & \ci{$-$0.023}{$+$0.007} \\
8 & 13 & 0.110 & 0.063 & \sig{$+$0.017} & \ci{$+$0.008}{$+$0.027} & 0.070 & 0.064 & $+$0.006 & \ci{$-$0.003}{$+$0.015} \\
16 & 12 & 0.306 & 0.222 & \sig{$+$0.050} & \ci{$+$0.022}{$+$0.080} & 0.213 & 0.227 & $+$0.019 & \ci{$-$0.011}{$+$0.052} \\
32 & 9 & 0.280 & 0.234 & $+$0.006 & \ci{$-$0.040}{$+$0.049} & 0.278 & 0.234 & $+$0.006 & \ci{$-$0.038}{$+$0.048} \\
\bottomrule
\end{tabular}}
\end{table}

\textbf{A second source.} On TEP the direction is the same and the size much smaller (\cref{tab:tep}):
five sixths of each test are anomalous, so a constant score already reaches 0.849.
% Generated by `python -m tsad.paper.tables` from results/analysis/*.json; do not edit.
\begin{table}[H]
\centering\small
\setlength{\tabcolsep}{4pt}
\caption{Tennessee Eastman development track (60 simulated runs of 960 points after a prefix of fault-free runs): mean VUS-PR and the paired difference to \oursone. Five sixths of every test are anomalous, which compresses all differences. $p$: Wilcoxon signed-rank test; W/L: series won and lost by more than 0.01. \sig{Blue bold} (\signeg{red bold}): 95\% bootstrap interval above (below) zero. \shadedword{Shaded} rows: ours. \hib: higher is better.}
\label{tab:tep}
\fitwidth{%
\begin{tabular}{l r r I r r}
\toprule
\rowcolor{hdrbg}Method & VUS-PR\,\hib & \multicolumn{2}{c}{Difference to \oursone} & $p$ & W/L \\
\midrule
Constant & 0.849 & \signeg{$-$0.078} & \ci{$-$0.106}{$-$0.049} & 0.0001 & 9\,/\,47 \\
CNN & 0.934 & $+$0.007 & \ci{$-$0.010}{$+$0.025} & 0.96 & 22\,/\,22 \\
MovVar & 0.937 & $+$0.010 & \ci{$-$0.015}{$+$0.036} & 0.98 & 20\,/\,21 \\
AxonAD & 0.963 & \sig{$+$0.035} & \ci{$+$0.020}{$+$0.052} & 0.027 & 22\,/\,5 \\
PCA & 0.970 & \sig{$+$0.042} & \ci{$+$0.022}{$+$0.063} & 0.011 & 23\,/\,8 \\
\rowcolor{oursbg}ICAD-1 & 0.928 &  &  &  &  \\
\rowcolor{oursbg}ICAD & 0.928 & $+$0.000 & \ci{$-$0.002}{$+$0.002} & 0.96 & 4\,/\,2 \\
\rowcolor{oursbg}Split & 0.962 & \sig{$+$0.034} & \ci{$+$0.012}{$+$0.060} & 0.15 & 17\,/\,9 \\
\rowcolor{oursbg}ICAD-J (one model) & 0.962 & \sig{$+$0.034} & \ci{$+$0.012}{$+$0.060} & 0.13 & 17\,/\,9 \\
\rowcolor{oursbg}ICAD-J & 0.966 & \sig{$+$0.038} & \ci{$+$0.013}{$+$0.067} & 0.55 & 13\,/\,7 \\
\bottomrule
\end{tabular}}
\end{table}

\textbf{Where nothing is wrong.} When prefix and test are one recording, the two rules change little
(\cref{tab:natural}).
% Generated by `python -m tsad.paper.tables` from results/analysis/*.json; do not edit.
\begin{table}[H]
\centering\small
\setlength{\tabcolsep}{4pt}
\caption{The same rules where prefix and test are one recording (unmoved TSB-AD development splits, single model). Changed: series whose score differs at all; W/L: series won and lost by more than 0.01. \sig{Blue bold} (\signeg{red bold}): 95\% bootstrap interval above (below) zero. \hib: higher is better.}
\label{tab:natural}
\fitwidth{%
\begin{tabular}{l r l r r r I r r}
\toprule
\rowcolor{hdrbg}Split & $n$ & Variant & \oursone\,\hib & Variant\,\hib & \multicolumn{2}{c}{Difference} & Changed & W/L \\
\midrule
TSB-AD-U tuning & 48 & Align & 0.657 & 0.658 & $+$0.001 & \ci{$+$0.000}{$+$0.002} & 1 & 1\,/\,0 \\
TSB-AD-U tuning & 48 & Split & 0.657 & 0.654 & $-$0.004 & \ci{$-$0.012}{$+$0.002} & 26 & 7\,/\,8 \\
TSB-AD-U tuning & 48 & \oursJone & 0.657 & 0.654 & $-$0.003 & \ci{$-$0.011}{$+$0.002} & 26 & 7\,/\,7 \\
TSB-AD-U spare & 472 & Align & 0.721 & 0.721 & $+$0.000 & \ci{$+$0.000}{$+$0.000} & 0 & 0\,/\,0 \\
TSB-AD-M tuning & 20 & Align & 0.684 & 0.694 & $+$0.010 & \ci{$-$0.000}{$+$0.029} & 7 & 1\,/\,0 \\
TSB-AD-M tuning & 20 & Split & 0.684 & 0.675 & $-$0.010 & \ci{$-$0.028}{$+$0.005} & 17 & 5\,/\,3 \\
TSB-AD-M tuning & 20 & \oursJone & 0.684 & 0.685 & $+$0.001 & \ci{$-$0.024}{$+$0.031} & 17 & 5\,/\,3 \\
\bottomrule
\end{tabular}}
\end{table}

\textbf{Retraining instead.} We retrained the model with changes of operating point added to the prior as
normal, with a second view of the query scaled by its own statistics, or both (\cref{tab:retrain}). Inside the
prior the retrained models are robust to such changes; on real series they are not better than the frozen
model, and on HAI they are worse. The cause lies in the pipeline, not in the model.
% Generated by `python -m tsad.paper.tables` from results/analysis/*.json; do not edit.
\begin{table}[H]
\centering\small
\setlength{\tabcolsep}{4pt}
\caption{Retraining instead of changing the pipeline (development data, single models, mean VUS-PR\,\hib). Wider prior: queries at another operating point than their reference are added to the prior as normal; Self-scaled view: each query token also embeds the query scaled by its own median and spread. Shift columns: 16 prefix standard deviations; +Align: with Align at inference. \shadedword{Shaded} row: the frozen model. \hib: higher is better.}
\label{tab:retrain}
\fitwidth{%
\begin{tabular}{l r r r r r r r}
\toprule
\rowcolor{hdrbg} & \multicolumn{2}{c}{Shift-U} & Shift-M & \multicolumn{3}{c}{Unmoved} & HAI \\
\rowcolor{hdrbg}Model & Frozen rules & +Align & +Align & U tuning & U spare & M tuning & Whole \\
\midrule
\rowcolor{oursbg}\oursone{} (not retrained) & 0.490 & 0.618 & 0.638 & 0.657 & 0.721 & 0.684 & 0.541 \\
Wider prior & 0.497 & 0.598 & 0.624 & 0.628 & 0.724 & 0.701 & -- \\
Self-scaled view & 0.480 & 0.622 & 0.644 & 0.655 & 0.722 & 0.731 & 0.524 \\
Both & 0.487 & 0.631 & 0.645 & 0.637 & 0.720 & 0.723 & 0.480 \\
\bottomrule
\end{tabular}}
\end{table}

% appendix/llm_usage.tex
\section{LLM Usage}\label{app:llm}

\paragraph{LLMs as research assistance.} An AI assistant (Claude), following instructions prepared by the authors, helped draft and edit the text from the authors' experiment reports, wrote the scripts that regenerate all tables and figures from the result files, and checked every number against those files and every reference against its source. The authors reviewed and revised all of this output. The experiments, analysis code and conclusions are the authors'. The proofs were drafted by the authors and formalized with the assistant's help in Lean~4 with Mathlib, where every result is machine-checked, so their correctness does not depend on the assistant. The authors take full responsibility for the paper's content.

% appendix/licenses.tex
\section{Artifact Licenses}\label{app:licenses}
\Cref{tab:licenses} lists the benchmarks, datasets, baselines and software this work uses.
% tables/impl/licenses.tex: licenses as stated by each artifact's primary source (read 2026-12-05)
\begin{table}[H]
\centering\small
\caption{Artifacts used and their licenses, as stated by the primary source of each. Where two sources of one
artifact disagree, both statements are given.}
\label{tab:licenses}
\fitwidth{%
\begin{tabular}{l l p{6.4cm} l}
\toprule
\rowcolor{hdrbg}Artifact & Type & License as stated & Use \\
\midrule
\grouprow{4}{Benchmarks}{}
TSB-AD \citep{liu2024tsbad} & code, results & Apache 2.0; constituent datasets keep the licenses of their sources & evaluation, metrics, baselines \\
mTSBench \citep{mtsbench2025} & code, data & CC BY-NC 4.0 & evaluation \\
TAB \citep{qiu2025tab} & code, data & not stated & evaluation \\
\midrule
\grouprow{4}{Datasets}{}
GAIA \citep{cloudwisegaia} & data & Apache 2.0 according to its README; the license file is GPL v2 & TAB-U \\
SKAB \citep{katser2020skab} & data & GPL v3 (repository); AGPL v3 (mirror) & TAB-M \\
HAI \citep{shin2020hai} & data & CC BY-SA 4.0 & development \\
Tennessee Eastman \citep{rieth2017tep} & data & public-domain dedication (custom terms) & development \\
PATH \citep{correia2025path} & data & MIT & new data \\
CARE to Compare \citep{gueck2024care} & data & CC BY-SA 4.0 & new data \\
MetroPT-3 \citep{davari2021metropt3}, MetroPT2 \citep{veloso2022metropt} & data & CC BY 4.0 & new data \\
\midrule
\grouprow{4}{Baselines and software}{}
Time-RCD \citep{timercd2025} & code, weights & Apache 2.0 & baseline \\
TSPulse \citep{ekambaram2025tspulse} & weights & Apache 2.0 & baseline \\
AxonAD \citep{ozer2026axonad} & code & Apache 2.0 & baseline \\
PyTorch, NumPy, scikit-learn & code & BSD 3-Clause & implementation \\
Lean 4, Mathlib & code & Apache 2.0 & formalisation \\
\bottomrule
\end{tabular}}
\end{table}

Our code, the trained models and the synthetic prior will be released under a permissive license. The prior
contains no real data.

\end{document}